\documentclass[11pt]{article}
\usepackage[a4paper,margin=2.4cm]{geometry}
\usepackage[no-math]{fontspec}
\usepackage{amsmath,amssymb,bm}
\usepackage{graphicx}
\usepackage{booktabs,array,longtable,tabularx}
\usepackage{float,placeins,flafter}
\usepackage[font={small},labelfont={bf}]{caption}
\usepackage{xcolor}
\usepackage{xurl}
\usepackage[colorlinks=true,linkcolor=black,citecolor=black,urlcolor=blue]{hyperref}
\usepackage{url}
\newcommand{\best}[1]{\textbf{#1}}
\title{Pseudo-Label Reliability Is Not Supervision Value: Multi-Source Consistency and Decision-Boundary Effects in Graph Semi-Supervised Learning}
\author{Long Wang\\ {\small\href{mailto:alueas@126.com}{\texttt{alueas@126.com}}}\\ {\small\href{https://orcid.org/0009-0006-8371-1562}{ORCID: 0009-0006-8371-1562}}}
\date{\today}

\begin{document}
\maketitle
\begin{abstract}
In graph semi-supervised learning, multi-source consistency filters retain pseudo-labels on which several predictors agree, assuming that higher pseudo-label reliability implies greater supervision value. Using DiPat on PubMed, Cora, and CiteSeer across eight seeds, we test this assumption and find that it breaks down for difficult consensus nodes. Original DiPat improves test accuracy over train-only supervision by $2.44$--$3.39$ percentage points (pp), and removing $20\%$ of consensus nodes with a label-free neighborhood support gate fails to improve on it. An oracle filter removing confidently wrong consensus nodes instead gains $+2.91$, $+2.07$, and $+1.10$ pp. Correcting wrong labels is equally insufficient: on fixed subsets of confidently wrong nodes, training with either the pseudo-label $A$ or the ground-truth label $B$ degrades test accuracy in all eight seeds, whereas their symmetric mixture $0.5A+0.5B$ reverses the mean sign on Cora and CiteSeer. An exact loss decomposition traces this reversal to a pairwise log-ratio term that is pointwise identical to a zero-margin log-cosh objective. Matched-budget margin scans show that optimal target margins are group-specific: consensus-wrong nodes whose second candidate matches the true class prefer near-boundary margins, whereas confidently correct consensus nodes prefer large positive margins and lose heavily near zero. Label-free deployment bridges remain open: probe-based filtering and soft weighting do not beat matched random controls, and Dual Mixed and Top-2 margin-2 pilots yield negative or statistically inconclusive accuracy changes. Supervision value depends on a node's position relative to the current decision structure, not on pseudo-label correctness alone.
\end{abstract}

\section{Introduction}

Semi-supervised graph learning combines a small labeled set with a much larger set of unlabeled nodes whose features and graph neighborhood carry predictive structure \cite{zhu2003gaussian,sen2008collective,kipf2017gcn,yang2016planetoid}. A dominant paradigm is pseudo-labeling: a model assigns labels to unlabeled nodes and reuses those labels as if they were ground truth \cite{lee2013pseudo}. Because pseudo-labels are noisy, most methods try to improve the average quality of retained pseudo-labels—by thresholding confidence, averaging models over time, tempering predictions, or estimating label noise \cite{tarvainen2017mean,berthelot2019mixmatch,sohn2020fixmatch,northcutt2021confident}. Multi-source consistency methods take this logic further by keeping only nodes on which several branches or views agree \cite{liu2026dipat}.

The premise underlying these approaches is intuitive: more reliable pseudo-labels should provide more valuable supervision. Yet reliability, defined as the probability that a pseudo-label matches the ground truth, is a property of a label in isolation. Supervision value is instead a property of adding a sample with a given target to a learner that already has parameters, representations, and a partial decision boundary. A sample whose label is wrong may sit on a boundary where informative alternatives exist; conversely, a sample whose label is right—or corrected to the right label—may pull the model in a direction that harms generalization on the rest of the graph. This distinction motivates our central question:

\begin{quote}
\textbf{Research question.} Does the supervision value of a difficult sample depend only on whether its pseudo-label is correct, or also on where the sample lies relative to the current decision structure and how supervision changes pairwise class geometry?
\end{quote}

We study this question in DiPat \cite{wang2025dipat_orig,liu2026dipat}, a consensus-based graph self-training framework whose multi-branch classifier produces $K=6$ branch predictions per node and constructs a high-consensus candidate pool $S_1$ from nodes whose six branches predict the same Top-1 class $A$. Within $S_1$, nodes whose common prediction $A$ equals the ground-truth label $y$ form the consistently right group ($\mathrm{cright}$), and the remainder form the consistently wrong group ($\mathrm{cwrong}$); nodes outside $S_1$ whose branches disagree form the disagreement pool ($\mathrm{hard}$). Using this decomposition, we combine label-free baseline and removal experiments, a Top-2 candidate-class analysis, oracle supervision probes on fixed node subsets, and three label-free deployment interventions. Throughout, we separate three kinds of statements: experimental facts measured from completed runs, mechanistic interpretations supported by controlled probes, and unverified hypotheses that motivate future tests.

Our main findings are as follows:

\begin{itemize}
\item Consensus agreement is a coarse filter, not a measure of marginal supervision value. Original DiPat improves over train-only supervision, and an oracle filter that removes $20\%$ of consensus nodes from $\mathrm{cwrong}$ gains $+2.91$, $+2.07$, and $+1.10$ pp over Original DiPat, whereas label-free neighborhood support removal does not. Adding $\mathrm{cwrong}$ nodes with their true labels also lowers test accuracy relative to a supervised baseline, showing that label correctness alone does not determine benefit.
\item On $\mathrm{cwrong}$ nodes, neither pure pseudo-labels nor pure ground-truth targets transfer positively, whereas balanced pair targets do. One-hot $A$ and one-hot $B$ cause negative transfer in all eight seeds, while $0.5A+0.5B$ reverses the mean sign on Cora and CiteSeer. This benefit depends on the specific pair $\{A,B\}$: mixing with a random third class $C$, generic label smoothing, and loss down-weighting all remain negative. An exact decomposition $\mathrm{Mixed}=\mathrm{Set}+\mathrm{Balance}$ traces the improvement to the pairwise log-ratio term $\mathrm{Balance}$, which is identical to $\mathrm{Margin}_0$.
\item Optimal target margins are group-dependent. Equal-budget scans show that $\mathrm{cwrong}$ nodes whose second candidate matches the true class prefer near-boundary margins ($\delta\in[-1,1]$ in all eight seeds), whereas confidently correct consensus nodes prefer large positive margins and degrade sharply near $\delta=0$, with Holm-significant group-by-region interactions on the main $\mathrm{cright}$ contrasts across all three datasets.
\item Label-free deployment bridges remain open. Probe-based removal and soft weighting are statistically indistinguishable from matched random controls. Dual Mixed on $S_{12}$ and selective Top-2 $\mathrm{Margin}_2$ adjustment yield negative or statistically inconclusive accuracy changes; offline attribution shows that most prediction flips cancel and that cross-entropy gains arise mainly from already-wrong predictions that keep their argmax.
\end{itemize}

\section{Related Work}

\subsection{Graph Semi-Supervised Learning and Consensus Pseudo-Labels}

Classical graph semi-supervised learning propagates labels through neighborhood similarity or label smoothness \cite{zhu2003gaussian} and exploits collective classification over relational structure \cite{sen2008collective}. Graph neural networks (GNNs), notably graph convolutional networks (GCNs) \cite{kipf2017gcn} and graph attention networks \cite{velickovic2018gat}, learn node representations by message passing and are commonly benchmarked on the Planetoid citation graphs using public splits \cite{yang2016planetoid}. Self-training extends labeled supervision to unlabeled graph nodes by training a student on confident predictions. Graph convolution itself acts as a form of Laplacian smoothing on node features, and GCN self-training and co-training exploit neighborhood label correlation to reduce reliance on large labeled validation sets \cite{li2018deeper}. Along related lines, label-propagation hybrids such as Correct \& Smooth combine shallow predictors with residual-error and prediction propagation to match or exceed deep message-passing models on citation benchmarks \cite{huang2021correct}.

DiPat (Differentiated Information Mining), introduced in its original preprint under the framework name Differentiated Factor Consistency (DiFac) \cite{wang2025dipat_orig} and extended in a subsequent journal version \cite{liu2026dipat}, departs from a single-view confidence threshold by training a shared classifier backbone with $K$ differentiated branch inputs, aligning their outputs in a structured label space and retaining pseudo-labels on which branches agree. Agreement across branches reduces disagreement-induced errors, but agreement only constrains label correctness at the individual node level: it says nothing about how supervising on that node interacts with the current learner's decision geometry. Our study keeps DiPat's consensus machinery fixed and investigates that second, missing piece.

\subsection{Pseudo-Label Reliability, Filtering, and Confirmation Bias}

Pseudo-labeling was popularized by Lee \cite{lee2013pseudo} and later refined through teacher averaging \cite{tarvainen2017mean}, soft multi-component targets \cite{berthelot2019mixmatch}, consistency regularization combined with thresholding \cite{sohn2020fixmatch,zhang2022flexmatch,wang2023freematch}, and collaborative teaching \cite{zhang2018deep}. These methods consistently demonstrate that confidence and consistency are imperfect proxies for correctness; Arazo et al. \cite{arazo2020pseudo} analyze pseudo-label confirmation bias and study a mixup-based regularization to mitigate overconfident self-reinforcement. Complementarily, confident learning and related label-noise estimation methods identify likely label errors using predicted probabilities and joint class distributions \cite{northcutt2021confident}.

Our work builds on this reliability literature but asks a different question. Even if an oracle could identify $\mathrm{cwrong}$ exactly—perfect label-error detection—would adding, correcting, or down-weighting those nodes reliably help? Our oracle experiments show that correct label identification solves only half of the problem: knowing \emph{which} label is wrong does not by itself tell us \emph{which target distribution or margin geometry} will improve generalization on a fixed learner.

\subsection{Noisy Labels, Hard Examples, and Sample Weighting}

Curriculum learning and self-paced learning organize training examples from easy to difficult to guide non-convex optimization toward better local solutions \cite{bengio2009curriculum,kumar2010selfpaced}. A related line of work addresses label noise and difficult examples through sample selection and weighting. Co-teaching and its successors maintain two networks that exchange small-loss samples \cite{han2018coteaching,yu2019coteaching}; MentorNet learns a data-driven weighting function \cite{jiang2018mentornet}; meta-weighting and reweighting methods optimize sample importance on a clean validation signal \cite{ren2018reweight,shu2019metaweight}. Focal loss \cite{lin2017focal} down-weights easy examples, online hard example mining (OHEM) selects high-loss examples \cite{shrivastava2016ohem}, and studies of memorization and forgetting emphasize that hard or memorable examples are not uniformly benign \cite{toneva2019forgetting,arpit2017memorization}.

This literature supplies a useful contrast. OHEM and focal loss prioritize \emph{high-loss} or \emph{hard} examples on the premise that they carry gradient signal, while small-loss methods (Co-teaching, MentorNet-style curricula) filter them out on the premise that hard pseudo-labeled examples are noise-prone. Our group-matched margin experiments provide direct evidence for why neither universal rule suffices: within the same run, two subsets of nodes can prefer opposite target-margin regimes ($\delta\approx 0$ for $\mathrm{cwrong\text{-}Top2}$ versus $\delta>4$ for $\mathrm{cright}$). Difficulty or loss magnitude alone is not a coordinate of supervision value. The same limitation applies to fixed difficulty-based curricula: ordering samples by hardness still assumes that difficulty ranks transferability, whereas our probes show that two groups can require opposite target-margin directions.

\subsection{Label Smoothing, Target Mixing, Margin Surrogates, and Influence}

Soft targets are central to label smoothing \cite{szegedy2016rethinking}, knowledge distillation \cite{hinton2015distilling}, and input or hidden-state mixup \cite{zhang2018mixup,verma2019manifold}. Empirically, label smoothing improves calibration while tightening intra-class representation clusters and reducing class-similarity information in logits \cite{muller2019label}. Theory on convex surrogates shows that different margin-based losses induce different calibration and margin behavior, and that not every smooth convex proxy is a calibrated surrogate for $0$--$1$ loss under general distributions \cite{bartlett2006convexity}. Separately, influence functions \cite{koh2017influence} and gradient-based tracing \cite{pruthi2020tracin} formalize how individual training points affect parameters and test predictions.

Our algebraic analysis connects these threads in a specific and falsifiable way. We do not apply mixup between \emph{inputs} from different classes; rather, we mix \emph{supervision targets} on a fixed subset of consensus-wrong nodes, and we decompose the resulting cross-entropy into pairwise mass and pairwise ratio terms. The resulting $\mathrm{Margin}_\delta$ family is a pairwise log-cosh surrogate centered at $\delta$, which is smooth and convex in the pair margin $m=z_A-z_B$; consistent with surrogate theory, lowering $\mathrm{Margin}_\delta$ on a target subset (and lowering test cross-entropy in the deployment setting) does not guarantee crossing the $0$--$1$ decision boundary in a favorable direction.

\section{Problem Formulation}

\subsection{Graph, Partitions, and Ground-Truth Access}

Let $G=(V,E,X)$ be an undirected message-passing graph with $N=|V|$ nodes, feature matrix $X\in\mathbb{R}^{N\times F}$, and ground-truth labels $y\in\{0,\ldots,C-1\}^N$. We use the standard Planetoid public splits \cite{yang2016planetoid} as loaded through PyTorch Geometric \cite{fey2019pyg}: labeled training set $L$ with $20$ nodes per class ($|L|=60,140,120$ for PubMed, Cora, CiteSeer), validation set $U_{\mathrm{val}}$ with $|U_{\mathrm{val}}|=500$ nodes, and held-out test set $E_{\mathrm{test}}$ with $|E_{\mathrm{test}}|=1000$ nodes. Candidate pseudo-label pools are constructed from $U_{\mathrm{val}}$ using only features, graph structure, and model predictions. Because $U_{\mathrm{val}}$ is also the validation mask in the raw data files, we explicitly distinguish two uses of $y_i$ for $i\in U_{\mathrm{val}}$:

\begin{itemize}
\item Label-free (deployment-eligible) quantities never read $y_i$ for any $i\in U_{\mathrm{val}}$: consensus groups as model inputs, second-class candidates $B_i$, neighborhood support from labeled training nodes, removal scores, intervention losses, and pool-agreement checkpoint selection. Ground truth on $U_{\mathrm{val}}$ enters only to \emph{name} diagnostic subsets ($\mathrm{cright}$, $\mathrm{cwrong}$) when reporting composition and for the clearly marked oracle arms.
\item Oracle diagnostic quantities explicitly use $y_i$ on candidate nodes to select groups ($\mathrm{cwrong}$, $\mathrm{cwrong\text{-}Top2}$) or supervision targets ($B=y$). They measure upper-bound mechanisms, not deployable methods.
\end{itemize}

Two further protocol-specific caveats are verified directly from source code and must accompany any reading of absolute accuracies. First, in the group-addition oracle probe (Section 5.2), checkpoint selection compares predictions against ground-truth labels on $L\cup U_{\mathrm{val}}$, so that experiment uses validation truth both for grouping and model selection and is an oracle probe only. Second, the source DiPat model itself follows the DiPat checkpoint convention, selecting checkpoints by branch-target accuracy on $L\cup U_{\mathrm{val}}$; candidate pseudo-label assignment within $S_1$ depends only on model outputs, not $y_i$. Table 2 lists the ground-truth access and checkpoint-selection rule of every protocol family.

\subsection{Multi-Source Branch Predictions and Consensus Groups}

DiPat uses a shared graph classifier producing branch-specific log-softmax outputs for $K=6$ branches. Branch $k$ is associated with a target offset $k$ in an expanded label space, so branch predictions decode to category indices by integer division by $K$ (Section 4.1). Let $p^{(k)}_{i,c}$ denote branch $k$'s predicted probability of decoded category $c$ for node $i$, and $\hat{y}^{(k)}_{i}$ its predicted category, and $t^{(k,1)}_{i}$, $t^{(k,2)}_{i}$ its Top-1 and Top-2 category labels (branch argmax and second-largest probability).

Branch category probabilities are normalized over the $C$ decoded classes, and the source-aggregated probability is their arithmetic mean $\bar{p}_{i,c} = \frac{1}{K}\sum_{k} p^{(k)}_{i,c}$. We define the Top-1 unanimity indicator \[
U_i = \mathbf{1}\!\left[\hat{y}^{(1)}_i = \hat{y}^{(2)}_i = \cdots = \hat{y}^{(K)}_i\right].
\] The candidate sets on $U_{\mathrm{val}}$ are \[
S_1 = \{i\in U_{\mathrm{val}} : U_i = 1\}, \qquad \mathrm{hard} = \{i\in U_{\mathrm{val}} : U_i = 0\},
\] with common consensus Top-1 label $A_i = \hat{y}^{(1)}_i$ on $S_1$. The subset with additionally unanimous Top-2 category is \[
S_{12} = \{i\in S_1 : t^{(k,2)}_i = t^{(1,2)}_i \text{ for all } k=1,\ldots,K\}.
\] Using ground truth $y_i$ strictly for diagnostic labeling, we partition $S_1$ into \[
\mathrm{cright} = \{i\in S_1 : A_i = y_i\}, \qquad \mathrm{cwrong} = \{i\in S_1 : A_i \neq y_i\}.
\] Nodes in $\mathrm{hard}$ are called the \emph{disagreement pool}. Disagreement is not synonymous with an incorrect Top-1 consensus because no single Top-1 label is shared. Within $\mathrm{cwrong}$, we distinguish \emph{cwrong-hit} nodes for which candidate $B_i$ equals $y_i$ from \emph{cwrong-miss} nodes for which $B_i\neq y_i$. For the group-matched scan we also split $\mathrm{cright}$ by median of the label-free mean branch confidence $\mathrm{conf}_i = \frac{1}{K}\sum_k \max_c p^{(k)}_{i,c}$ into $\mathrm{cright\text{-}high}$ and $\mathrm{cright\text{-}low}$ (here high/low refer to source confidence, not $p_B$).

\subsection{Three Second-Class Operators and Top-2 Definitions}

A crucial subtlety is that the phrase second class can mean three different deterministic functions of model outputs. Conflating them creates inconsistent subgroup definitions. We use three explicit operators:

\begin{enumerate}
\item Vote-based operator $B_{\mathrm{vote}}$: majority vote among the $K$ branch Top-2 labels $t^{(k,2)}_i$, $k=1,\ldots,K$. Ties in vote count are broken by the largest source-aggregated probability $\bar{p}_{i,c}$ among tied classes (remaining exact ties broken by ascending class index). This defines the main Top-2 hit-rate statistics and the hit/miss labels in Table 5.
\item Aggregate operator $B_{\mathrm{agg}}$: second-highest class of the mean branch probability $\bar{p}$ excluding $A_i$, i.e.\ $B_{\mathrm{agg},i} = \arg\max_{c\neq A_i} \bar{p}_{i,c}$. This operator selects the intervention set in selective margin-2 deployment and defines $p_B=\bar{p}_{i,B}$ in Table 6.
\item Base student operator $B_{\mathrm{base}}$: in the group-margin scan code, classes are ranked by the local score $u_{i,c} = (\text{Top-1 vote count of } c)/K + 10^{-6}\,p^{\mathrm{base}}_{i,c}$, where $p^{\mathrm{base}}$ is the frozen train-only base student's softmax distribution, and $B_{\mathrm{base}}$ is the second-ranked class. On $S_1$ every non-$A_i$ class has zero Top-1 votes, so on $S_1$ this reduces exactly to $B_{\mathrm{base},i} = \arg\max_{c\neq A_i} p^{\mathrm{base}}_{i,c}$. Because $B_{\mathrm{vote}}$ aggregates branch Top-2 votes (which are non-zero for non-$A$ classes on $S_1$) and $B_{\mathrm{base}}$ is driven by the base student's probabilities, the two operators diverge substantially on multi-class datasets: their agreement on $S_1$ is only $59.69\%$ on Cora and $60.03\%$ on CiteSeer, versus $93.20\%$ on PubMed (Table 5).
\end{enumerate}

Accordingly, we use the qualified term:

\begin{itemize}
\item cwrong-hit (vote) for $\{i\in\mathrm{cwrong} : B_{\mathrm{vote},i}=y_i\}$ (and $B_{\mathrm{vote}}$ hit rate in Table 5);
\item cwrong-Top2 (base) for $\{i\in\mathrm{cwrong} : B_{\mathrm{base},i}=y_i\}$ (Panel A of the separability analysis in Table 6 and the group-matched scan $\mathrm{cwrong\text{-}Top2}$ group in Section 5.4).
\end{itemize}

Everywhere in tables and figures the symbol used for $B$ in a specific row is stated in the caption or row label.

\subsection{Supervision Value and Pair Geometry}

Let $\mathcal{M}_{\mathrm{ref}}$ be a reference student model (either trained from scratch on $L\cup S_1$ under Original DiPat or continued from a shared initial checkpoint $\theta_0$ on train cross-entropy only) and $\theta_{\mathrm{init}}$ its initial parameters. Given an intervention $g$ (choice of target subset $T$, target distribution $q_{i}$ or target margin $\delta$, loss weighting, and training budget) producing parameters $\theta(g)$, we define paired supervision value on the held-out test set in percentage points as \[
\Delta_{\mathrm{test}}(g) = 100\,\Big[\mathrm{Acc}_{\mathrm{test}}\big(\theta(g)\big) - \mathrm{Acc}_{\mathrm{test}}\big(\theta(\mathrm{ref})\big)\Big],
\] computed per seed with shared initialization and (for continuation probes) identical fixed subset $T$, then averaged across seeds with $95\%$ Student-t confidence intervals. Because training objectives, epochs, and checkpoint rules differ across protocol families, we compare $\Delta_{\mathrm{test}}(g)$ only against the reference arm of the same protocol family; absolute accuracies from different families are never directly equated.

To describe pair geometry on a target subset $T$ with per-node labels $A_i$ and $B_i$, write student probabilities $p_i = \mathrm{softmax}(z_i)$ and define \[
m_i = z_{A_i} - z_{B_i} = \log p_{A_i} - \log p_{B_i}, \quad s_i = p_{A_i} + p_{B_i}, \quad q_{A_i} = \frac{p_{A_i}}{s_i},\quad q_{B_i} = \frac{p_{B_i}}{s_i},
\] where $m_i$ is the pair log-margin, $s_i\in(0,1]$ the pair probability mass, and $(q_{A_i}, q_{B_i})$ the conditional class ratio inside the pair. For $\mathrm{cwrong}$ nodes, $A_i$ is the consensus pseudo-label and $B_i$ is a candidate alternative (often, but not always, the true label). Positive $m_i$ favors the consensus label $A_i$; negative $m_i$ favors $B_i$.

\begin{figure}[!htbp]
\centering
\includegraphics[width=\textwidth]{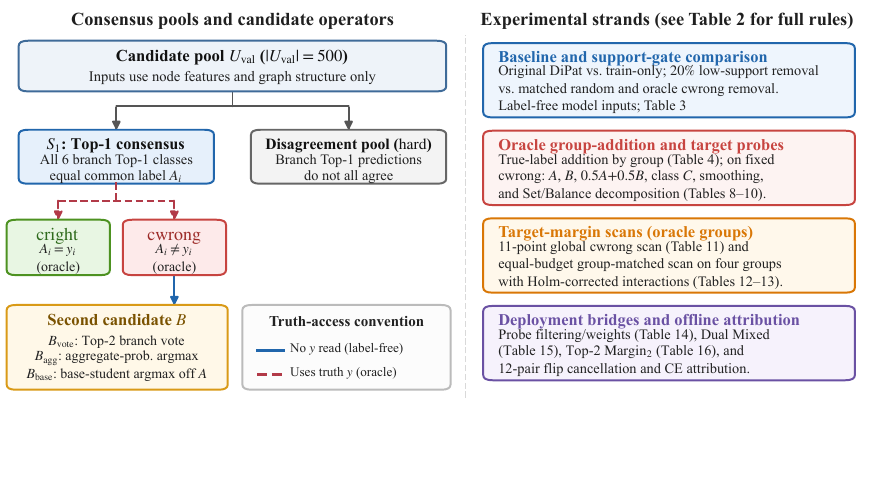}
\caption{Overview of candidate pools, candidate second-class operators, and the four experimental strands. Left: nodes on the 500-node candidate pool $U_{\mathrm{val}}$ whose six DiPat branches agree on Top-1 form $S_1$ with common label $A_i$; the complement is the disagreement pool (hard). Ground-truth labels $y_i$ partition $S_1$ into $\mathrm{cright}$ and $\mathrm{cwrong}$ strictly for oracle diagnostics and evaluation (red dashed lines). Three label-free operators define a second candidate $B$ from model outputs. Right: four thematic strands of experiments; Table 2 lists the exact ground-truth access, checkpoint-selection rule, and seed budget of each underlying protocol family.}
\label{fig:fig1_protocol_overview}
\end{figure}
\FloatBarrier

\section{Methodology}

\subsection{DiPat Multi-Source Consistency Mechanism}

We summarize the DiPat source architecture and training loop used in our experiments \cite{wang2025dipat_orig,liu2026dipat} (300 pretraining epochs, 8 consensus turns, and 15 epochs per turn). Rather than training $K$ independent neural networks, DiPat uses one shared GCN backbone $\mathcal{N}$ with hidden width $86$, dropout $0.39$, and input dimension $F+K$ and output dimension $K(C+1)$. Branch $k\in\{0,\ldots,K-1\}$ receives the feature matrix augmented by a constant one-hot branch indicator (plus feature dropout with rate $0.0$ on PubMed and $0.3$ on Cora and CiteSeer), denoted $x^{(k)}_i = [x_i;\, \mathbf{e}_k]$, and is trained to predict branch-specific pattern target $t^{(k)}_i = K y_i + k$. Branch category predictions are decoded by integer floor division by $K$, $c^{(k)}_i = \lfloor \hat{j}^{(k)}_i / K \rfloor$ where $\hat{j}^{(k)}_i = \arg\max_j \mathrm{logit}^{(k)}_{i,j}$ over the $K(C+1)$ pattern logits.

Pretraining runs for $300$ epochs indexed by $e\in\{0,\ldots,299\}$ in round-robin fashion, optimizing branch $k = e \bmod K$ with negative log-likelihood on $L$; checkpoints are tracked by average branch-pattern accuracy on $L\cup U_{\mathrm{val}}$. Self-training then runs for $8$ turns of $15$ epochs each. At the start of each turn, all branch pattern predictions are frozen into pseudo-targets (ground-truth targets enforced on $L$). A node is candidate-unanimous when its predicted pattern index $\hat{j}^{(k)}_i$ satisfies $\hat{j}^{(k)}_i = \hat{j}^{(0)}_i + k$ for every branch $k$ (aligned branch pattern indices before category decoding); candidate nodes are ranked by minimum branch log-probability confidence, and a quota growing from $0.45N$ to $0.45N + 0.045\cdot 7N$ (capped within the candidate pool) together with labeled training nodes forms the self-training mask. Within each turn, training again cycles round-robin over branches minimizing negative log-likelihood on the branch pattern targets, tracking the best pattern checkpoint. After training, branch outputs are converted to decoded category probabilities $p^{(k)}_{i,c}$ and aggregated into source probabilities $\bar{p}_{i,c}$ for downstream analyses.

The downstream student model is a separate two-layer GCN with hidden width $32$, dropout $0.39$ \cite{srivastava2014dropout}, and $C+1$ output columns of which the first $C$ carry class logits, trained with Adam \cite{kingma2015adam} (learning rate $0.0121$, weight decay $5\times 10^{-4}$). Original DiPat student training minimizes cross-entropy with ground-truth labels on $L$ and consensus pseudo-labels $A_i$ on $S_1$, using label-free pool-agreement checkpoint selection in deployment protocols (300 epochs for support-gate removal, 500 epochs for deployment probes). This student is the unit whose decision boundary we perturb in all subsequent experiments.

\subsection{Oracle Supervision Probes}

To isolate supervision value from errors in group selection, we first give oracle probes access to ground-truth group memberships and targets.

\begin{itemize}
\item Group-addition probe (Table 4). From the same training pipeline, a two-layer GCN is trained from scratch for $300$ epochs on $L$ alone (baseline) or on $L\cup T_g$ where $T_g$ is drawn from a target group ($\mathrm{cwrong}$, $\mathrm{cright}$, $\mathrm{hard}$, or random candidates) with size $T = \min(60, |\mathrm{cwrong}|, |\mathrm{hard}|)$ on each seed and all labels in $L\cup T_g$ are ground-truth labels. Checkpoint selection uses ground-truth accuracy on $L\cup U_{\mathrm{val}}$ (oracle model selection). This tests whether cwrong nodes are intrinsically harmful \emph{even with perfect labels}.
\item Fixed-subset target replacement (Tables 8 and 9). A shared supervised starting checkpoint $\theta_0$ is trained on $L$ for $200$ epochs. From $\theta_0$ we continue training for $100$ epochs on the joint loss
\end{itemize}

\[
\mathcal{L}_{\mathrm{cont}} = \mathrm{NLL}_{L}(y) + \lambda\,\ell_T,
\] where the base term is unweighted and $\lambda=1$ unless reduced-weight controls are stated ($\lambda=0.5$). On a fixed subset $T\subseteq\mathrm{cwrong}$ (size $\min(60,|\mathrm{cwrong}|)$, identical across conditions within a seed), we compare one-hot pseudo target $A$, one-hot true target $B=y$, starting-student soft targets, convex mixtures $\mathrm{Mix}_\alpha = (1-\alpha)\mathrm{NLL}(A) + \alpha\,\mathrm{NLL}(B)$ for $\alpha\in\{0.25,0.5,0.75\}$ (and endpoint $\alpha=1$ for True $B$), category-combination controls $0.5A+0.5C$ and $0.5B+0.5C$ where $C$ is drawn uniformly at random from classes other than $A$ and $B$, label-smoothing controls $\mathrm{LS\text{-}}A$ and $\mathrm{LS\text{-}}B$, and reduced-weight $\lambda=0.5$ controls. Reference None continues from $\theta_0$ on $\mathrm{NLL}_{L}(y)$ only. Partial-parameter ablations update only the classifier head or only the encoder while keeping $\ell_T$ fixed. All continuation probes evaluate the last epoch on $E_{\mathrm{test}}$ with no checkpoint selection using validation or test truth; None is included so that ordinary continuation on $L$ is subtracted out.

\subsection{Loss Decomposition: Pair Mass, Pair Ratio, and Target Margin}

On pair $(A,B)$ with probabilities $p_A, p_B$, pair mass $s = p_A + p_B$, and conditional pair ratio $q_A = p_A/s$, $q_B = p_B/s$, consider two elementary losses: $\mathrm{Set} = -\log s$ and $\mathrm{Balance} = -\frac12 \log q_A - \frac12 \log q_B$. Their sum equals the mixed cross-entropy target loss $\mathrm{Mixed} = \frac12\mathrm{NLL}(A) + \frac12\mathrm{NLL}(B)$: \[
\mathrm{Mixed} = -\tfrac12 \log p_A - \tfrac12 \log p_B = \underbrace{\big[-\log s\big]}_{\text{pair mass}} \;+\; \underbrace{\big[-\tfrac12\log q_A - \tfrac12\log q_B\big]}_{\text{pair ratio}}.
\] Since $-\frac12\log q_A - \frac12\log q_B = -\frac12\log p_A - \frac12\log p_B + \log s$, the two terms sum exactly to $\mathrm{Mixed}$ with no additive constant and no approximation. We apply $\mathrm{Set}$ and $\mathrm{Balance}$ separately in place of $\ell_T$ with weight $\lambda=1$ on the fixed subset $T$. $\mathrm{Set}$ raises the total probability mass on the pair $\{A,B\}$ without altering its internal split; $\mathrm{Balance}$ adjusts only the conditional ratio $q_A/q_B$, leaving pair mass unchanged.

Now define the target-margin loss used in margin scans for margin $m = z_A - z_B = \ell_A - \ell_B$ and target $\delta$: \[
\mathrm{Margin}_{\delta}(m) = \log\!\Big(2\cosh\frac{m-\delta}{2}\Big) = \log\!\big(e^{(m-\delta)/2} + e^{-(m-\delta)/2}\big) = \operatorname{logaddexp}\!\Big(\frac{m-\delta}{2},\,-\frac{m-\delta}{2}\Big).
\] Setting $\delta=0$ gives \[
\mathrm{Margin}_0(m) = \log\frac{p_A+p_B}{\sqrt{p_A p_B}} = \log(p_A+p_B) - \tfrac12(\log p_A + \log p_B) = \mathrm{Balance},
\] which is an exact pointwise identity (numerical check on unit forward pass: maximum difference $4.44\times 10^{-16}$; gradient difference $6.94\times 10^{-18}$). This identity explains why the loss-decomposition probe and the margin scan agree at $\delta=0$ (Table 10: $\mathrm{Balance}$ gains $+1.14, +0.92, +0.33$ pp; Table 11: $\delta=0$ gains $+1.14, +0.92, +0.33$ pp), and provides a unified geometric interpretation: $\delta$ is a desired log-ratio between classes $A$ and $B$. Pushing $m$ toward $\delta=0$ reduces overconfidence of $A$ over $B$ without enforcing an argmax flip to $B$; pushing $m$ to a large positive $\delta$ enforces a wide positive margin for $A$; pushing $m$ to a negative $\delta$ moves the margin into $B$'s favor, with far negative values favoring extreme $B$ dominance.

\begin{figure}[!htbp]
\centering
\includegraphics[width=\textwidth]{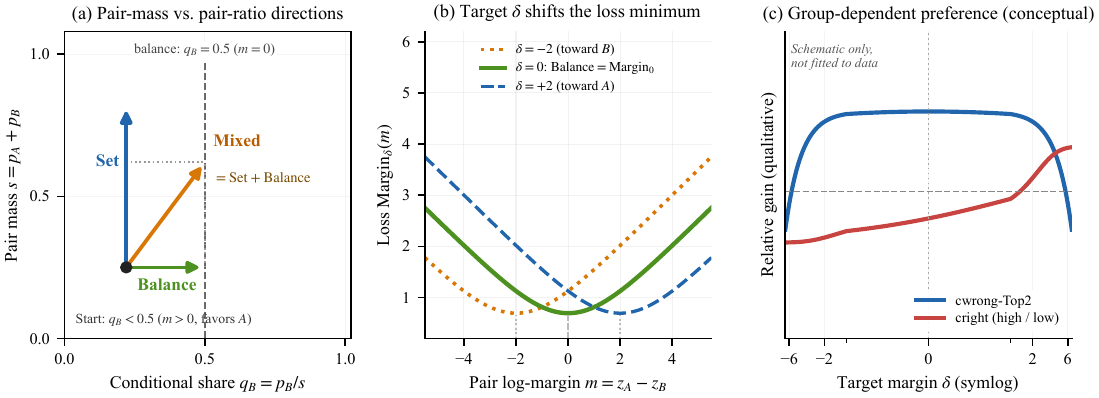}
\caption{Conceptual schematic of pair-space geometry and target-margin responses (illustrative curves, not fitted to experimental measurements). (a) In the $(q_B, s)$ plane, where $s=p_A+p_B$ is pair mass and $q_B=p_B/s$ is the conditional share of $B$ within the pair, the Set gradient raises $s$ while keeping $q_B$ fixed, whereas the Balance gradient moves $q_B$ toward $0.5$ (the balance line $m=0$); Mixed combines both directions. Consistent with this geometry, Set alone yields small gains on fixed cwrong subsets ($-0.55$, $-1.59$, and $+0.08$ pp on PubMed, Cora, and CiteSeer), whereas Balance alone accounts for most of the Mixed gain (Table 10). (b) The surrogate $\mathrm{Margin}_\delta(m)=\log(2\cosh((m-\delta)/2))$ is minimized at pair margin $m=\delta$; Balance equals $\mathrm{Margin}_0$, and nonzero $\delta$ shifts the target minimum toward $A$ ($\delta>0$) or $B$ ($\delta<0$). (c) Illustration of group-dependent margin response: nodes in $\mathrm{cwrong\text{-}Top2}$ benefit from near-zero target margins, whereas $\mathrm{cright}$ nodes prefer large positive margins (empirical curves and 95\% intervals are reported in Figure~\ref{fig:fig4_cwrong_oracle_targets}e--f and Figure~\ref{fig:fig5_group_margin_responses}).}
\label{fig:fig_mechanism_pair_geometry}
\end{figure}
\FloatBarrier

\subsection{Global and Group-Matched Margin Scans}

In the global scan, the fixed cwrong subset $T$ (same construction as Table 8) receives loss $\ell_T = \mathrm{Margin}_\delta(m)$ for $\delta\in\{-6,-4,-2,-1,-0.5,0,0.5,1,2,4,6\}$. In the group-matched scan, we select four disjoint groups per seed: \[
\mathrm{cwrong\text{-}Top2}\ (\text{under } B_{\mathrm{base}}=y),\quad \mathrm{cright\text{-}high},\quad \mathrm{cright\text{-}low},\quad \mathrm{hard}.
\] To prevent sample-count confounding (raw group sizes differ by a factor of $3$--$5$; Table 12 Panel A), each group's per-seed training subset is subsampled to a common equalized budget equal to the size of the smallest group (here $|T_{\mathrm{cwrong\text{-}Top2}}|$, mean $50.0$, $32.1$, and $31.6$ across datasets), and each intervention continues from the shared $\theta_0$ for $100$ epochs under $\mathrm{NLL}_{L}(y) + \mathrm{Margin}_\delta$ evaluated against a shared None control.

We summarize three region preferences per group $g$ (where $\Delta_{g,\delta}$ is the paired test gain of $\mathrm{Margin}_\delta$ versus None), with $\bar{\Delta}_g(R) = \frac{1}{|R|}\sum_{\delta\in R}\Delta_{g,\delta}$ and near $N_0=\{-0.5,0,0.5\}$, positive-far $R_+=\{1,2\}$, negative-far $R_-=\{-1,-2\}$: \[
V_{\mathrm{near}}(g) = \bar{\Delta}_g(N_0),\quad P_+(g) = \bar{\Delta}_g(N_0) - \bar{\Delta}_g(R_+),\quad P_-(g) = \bar{\Delta}_g(N_0) - \bar{\Delta}_g(R_-).
\] Four pre-specified interaction contrasts compare $\mathrm{cwrong\text{-}Top2}$ against other groups, combining elements of $P_+$ and $P_-$: \[
\begin{aligned} I_{\mathrm{high}} &= P_+(\mathrm{cwrong\text{-}Top2}) - P_+(\mathrm{cright\text{-}high}),\\ I_{\mathrm{low}} &= P_+(\mathrm{cwrong\text{-}Top2}) - P_+(\mathrm{cright\text{-}low}),\\ I_{\mathrm{hard}} &= P_+(\mathrm{cwrong\text{-}Top2}) - P_+(\mathrm{hard}),\\ I_{\mathrm{true}} &= P_-(\mathrm{cwrong\text{-}Top2}) - P_+(\mathrm{cright\text{-}high}). \end{aligned}
\] The four interactions are tested as one Holm-Bonferroni family per dataset ($I_{\mathrm{hard}}$ belongs to the pre-specified confirmatory family on all three datasets, not an auxiliary exploratory comparison). The per-seed optimal target $\delta^*$ is selected diagnostically as the grid value maximizing that seed's test accuracy; when grid values tie within $10^{-12}$ accuracy, their median is taken for that seed, and Table 12 reports the median and mean of these per-seed values across seeds. Because $\delta^*$ uses test labels for selection, it summarizes group-specific margin response geometry rather than defining a label-free target-selection rule.

\subsection{Label-Free Deployment Strategies}

We evaluate three families of label-free interventions that attempt to translate the oracle mechanisms into deployable supervision rules.

\begin{itemize}
\item Score-based filtering and soft weighting on $S_1$ (Table 14). Candidates are removed (top $5\%$, $10\%$, or $20\%$ by score) or soft-weighted with affine fractional-rank weights (exact rank-to-weight formulas and the permuted-weight null control are specified below) using label-free scores: source confidence, combined confidence-plus-support static score, gradient-norm score computed on the pool, or a learning-probe score measuring estimated learning destruction on $\mathrm{cwrong}$-like candidates. Soft weights are computed by mapping probe scores to fractional ranks $r_i=(\mathrm{rank}_i-1)/(n_u-1)\in[0,1]$ over the $n_u=|S_1|$ consensus nodes, setting $\tilde{w}_i = 1 - \beta r_i$ with $\beta=0.75$, renormalizing $w_i = n_u \tilde{w}_i / \sum_j \tilde{w}_j$ so weights sum to $n_u$, and keeping $w_i=1$ on $L$; permuting these weights randomly over $S_1$ provides the matched null control. Pool-agreement checkpoint selection follows Original DiPat (pool agreement with labels $A$ on $L\cup S_1$).
\item Dual Mixed on $S_{12}$ (Table 15). On $S_{12}$ (where branch Top-1 classes all equal $A$ and branch Top-2 classes all equal a common $B$), we replace $NLL(A)$ with $0.5\,NLL(A) + 0.5\,NLL(B)$, keeping $NLL(A)$ on the remaining pool nodes, averaged once over the pool. Source-derived labels $A,B$ and $S_{12}$ are completely label-free; checkpoint selection uses pool agreement with the original labels $A$ (plus train truth on $L$), never $y_i$ on $U_{\mathrm{val}}$. We ran seeds $700$ and $701$ only and report it as a two-seed negative pilot.
\item Selective Top-2 margin-2 adjustment (Table 16). Let $S\subset S_1$ be the top $10\%$ of consensus nodes ranked by source-aggregated probability $p_{B_{\mathrm{agg}}}$ (rounded half up, so $|S|\approx 0.1|S_1|$). We compare two from-scratch $500$-epoch runs sharing the exact same initial student parameters and identical training pool $L\cup S_1$: Original DiPat minimizes mean $-\log p_A$ over the pool, whereas selective margin-2 replaces $-\log p_A$ on $S$ by $\mathrm{Margin}_{2}(m)$ (leaving $-\log p_A$ elsewhere). Checkpoint selection uses pool agreement with label $A$ on $L\cup S_1$ (and truth on $L$), reading neither validation nor test ground truth. Test accuracy, test cross-entropy, pairwise margins on $S$, and prediction flips are scored after selecting that checkpoint.
\end{itemize}

Finally, for each of the $4\times 3=12$ paired runs (4 seeds $\times$ 3 datasets) we perform an offline prediction-flip attribution from saved final log-probabilities. Test nodes fall into five mutually exclusive classes relative to ground truth: correct-to-correct (CC), correct-to-wrong (CW), wrong-to-correct (WC), wrong-to-wrong with unchanged argmax (WW-Same), and wrong-to-wrong with changed argmax (WW-Flip). The net change in correctly classified nodes is $N_{\mathrm{WC}} - N_{\mathrm{CW}}$. We define the pooled flip cancellation rate as $2\min(N_{\mathrm{WC}},N_{\mathrm{CW}})/(N_{\mathrm{WC}}+N_{\mathrm{CW}})$ computed on counts summed across the four seeds (the fraction of all directional argmax flips that are offset by an equal number of opposite-direction flips). An alternative per-seed mean of that ratio is reported alongside it because averaging ratios across seeds and taking ratios of summed counts differ on small counts. To explain cross-entropy movement separately from argmax changes, we decompose mean test cross-entropy reduction $\mathrm{CE}_{\mathrm{orig}}-\mathrm{CE}_{\mathrm{m2}}$ into the sum of per-class mean contributions, where each node's contribution is $(-\log p^{\mathrm{orig}}_{i,y_i}) - (-\log p^{\mathrm{m2}}_{i,y_i})$ averaged over all $1000$ test nodes and grouped by flip class; these five contributions sum exactly to the total CE reduction.

\section{Experiments}

We organize experiments around four questions that move from consensus baselines to mechanisms and then back to label-free deployment:

\begin{itemize}
\item RQ1. Does higher consensus-label reliability imply higher supervision value for removal and addition?
\item RQ2. Do alternative (second-choice) classes carry recoverable ground-truth information on wrong-consensus nodes, and can label-free scores isolate it?
\item RQ3. On difficult ($\mathrm{cwrong}$) nodes, what supervision targets and pairwise margin geometries help or hurt, and does the response depend on which group of nodes is supervised?
\item RQ4. Can label-free deployment strategies based on Top-2 candidates, probing scores, or dual consistency convert these mechanisms into reliable test-accuracy gains?
\end{itemize}

\subsection{Datasets, Implementation, and Protocol Hygiene}

We evaluate on PubMed, Cora, and CiteSeer with the public splits summarized in Table 1. Candidate consensus pools $S_1$ cover $63.9\%$, $77.1\%$, and $87.0\%$ of the $500$ candidate nodes on average ($319.25$, $385.62$, and $434.62$ nodes, respectively), with Top-1 pseudo-label accuracy on $S_1$ of $79.60\%$, $86.03\%$, and $83.41\%$. Thus $\mathrm{cwrong}$ contains on average $65.12$, $53.88$, and $72.25$ nodes per seed—large enough for controlled continuation studies, yet small relative to labeled class semantics and the 1000-node test set. Requiring six-way Top-2 unanimity shrinks $S_{12}$ dramatically on Cora ($103.00$ nodes on average, $79.34\%$ Top-1 accuracy) and CiteSeer ($81.25$ nodes, $73.55\%$ Top-1 accuracy), and notably does not increase Top-1 accuracy relative to $S_1$ on those two datasets (Cora $86.03\%\to79.34\%$, CiteSeer $79.60\%\to73.55\%$). This early observation already warns against assuming that stricter multi-source Top-2 agreement purifies a pool.

\FloatBarrier
\begin{table}[H]
\centering
\small
\setlength{\tabcolsep}{4pt}
\caption{Dataset statistics and candidate-pool composition. Seed-dependent quantities are mean $\pm$ SD over seeds 700--707 ($n=8$). $S_1$ is the Top1-unanimous subset of the 500 candidate validation nodes; $S_{12}\subset S_1$ additionally requires all six sources to agree on Top2. These use the standard Planetoid public splits (20 labeled nodes per class, 500 validation nodes, 1000 test nodes).}
\label{tab:datasets}
\begin{tabular}{>{\raggedright\arraybackslash}p{5.4cm} >{\centering\arraybackslash}p{3.2cm} >{\centering\arraybackslash}p{3.2cm} >{\centering\arraybackslash}p{3.2cm}}
\toprule
Metric / condition & PubMed & Cora & CiteSeer \\
\midrule
\multicolumn{4}{@{}l}{\emph{Panel A: fixed dataset statistics (Planetoid public splits (20 labels/class))}} \\*
Number of nodes $N$ & 19717 & 2708 & 3327 \\
Feature dimension $F$ & 500 & 1433 & 3703 \\
Number of classes $C$ & 3 & 7 & 6 \\
Directed edges & 88648 & 10556 & 9104 \\
Labeled training nodes $|L|$ & 60 & 140 & 120 \\
Candidate validation nodes $|U_{\mathrm{val}}|$ & 500 & 500 & 500 \\
Test nodes $|E_{\mathrm{test}}|$ & 1000 & 1000 & 1000 \\
Feature dropout & 0.00 & 0.30 & 0.30 \\
\multicolumn{4}{@{}l}{\emph{Panel B: candidate pools (mean $\pm$ SD over 8 seeds)}} \\*
Mean $|S_1|$ & 434.62 $\pm$ 21.98 & 385.62 $\pm$ 7.65 & 319.25 $\pm$ 14.27 \\
Mean $|S_{12}|$ & 379.62 $\pm$ 28.72 & 103.00 $\pm$ 17.62 & 81.25 $\pm$ 11.51 \\
Mean number of $\mathrm{cwrong}$ nodes in $S_1$ & 72.25 $\pm$ 7.50 & 53.88 $\pm$ 3.31 & 65.12 $\pm$ 4.09 \\
Top1 accuracy on $S_1$ (\%) & 83.41 $\pm$ 0.92 & 86.03 $\pm$ 0.84 & 79.60 $\pm$ 1.04 \\
Top1 accuracy on $S_{12}$ (\%) & 83.71 $\pm$ 1.10 & 79.34 $\pm$ 3.81 & 73.55 $\pm$ 3.48 \\
\bottomrule
\end{tabular}
\end{table}
\FloatBarrier

\FloatBarrier
\begin{table}[H]
\centering
\footnotesize
\setlength{\tabcolsep}{4pt}
\caption{Experimental protocols, ground-truth access boundaries, checkpoint-selection rules, and seed budgets. Numerical comparisons are made only within a protocol family.}
\label{tab:protocols}
\begin{tabular}{>{\raggedright\arraybackslash}p{2.8cm} >{\raggedright\arraybackslash}p{4.1cm} >{\raggedright\arraybackslash}p{5.4cm} >{\raggedright\arraybackslash}p{2.5cm}}
\toprule
Protocol family & Ground-truth access & Optimization and checkpoint selection & Seeds / pairing \\
\midrule
Support-gate removal & Label-free model and support score; candidate truth used only for oracle arm and evaluation. & From-scratch student on $L \cup \text{pool}$ (300 epochs, $NLL(A)$); checkpoint chosen by agreement with accepted labels on that pool. & 700--707 (8); all contrasts paired within protocol. \\
Group-addition oracle probe & Oracle: group membership uses candidate truth $y_i$; checkpoint selection uses train and validation ground-truth labels. & From-scratch supervised student on $L \cup T_{\mathrm{group}}$ with true labels (300 epochs); $T=\min(60, |\mathrm{cwrong}|, |\mathrm{hard}|)$. & 700--707 (8); compare arms only to same-protocol baseline and random. \\
Target replacement / category / loss decomposition & Oracle: fixed random subset $T$ drawn from $\mathrm{cwrong}$ using $y_i$ and target labels use $y_i$. & Continues 100 epochs from a shared train-only supervised checkpoint: $NLL_{\mathrm{train}}(y)+\lambda\ell_T$ ($\lambda=1$, or $0.5$ for Reduced); last epoch evaluated. & 700--707 (8); identical start checkpoint and $T$ per seed. \\
Global and group-matched margin scans & Oracle: group membership uses $y_i$ ($\mathrm{cwrong\text{-}Top2}$ also uses $B_{\mathrm{base}}=y$); $cright$ confidence split is label-free. & Continues 100 epochs with $\mathrm{CE}_{\mathrm{train}} + \mathrm{Margin}_\delta$ on group $T$; group-matched budgets equalized per seed; shared None reference. & 700--707 (8); shared $None$; Holm adjustment on pre-specified interactions. \\
Deployment probe filtering / soft weighting & Label-free deployment: filter/weight scores use model and source outputs (oracle removal arm included as ceiling). & From-scratch joint training on $L \cup S_1$ (500 epochs); weighted or subset-averaged $NLL(A)$; checkpoint by agreement with label $A$ on pool. & 700--707 (8); paired against Original DiPat and matched random. \\
Dual-consistency Mixed deployment & Label-free deployment: $S_{12}$ and labels $A,B$ derived solely from source predictions. & From-scratch joint training (500 epochs) on $L \cup S_1$: $0.5 NLL(A)+0.5 NLL(B)$ on $S_{12}$, $NLL(A)$ elsewhere, averaged over pool. & 700--701 (2 seeds only; low power); paired against Original DiPat. \\
Selective Top2 margin intervention \& offline flips & Label-free deployment: $S$ chosen by top-10\% source-aggregate $p_{B_{\mathrm{agg}}}$ in $S_1$; test truth used only for offline scoring. & From-scratch training (500 epochs): Original DiPat $NLL(A)$ vs. replacing loss on $S$ by $\mathrm{Margin}_{2}$; checkpoint by pool agreement with $A$. & 700--703 (4 seeds $\times$ 3 datasets = 12 paired runs for flip attribution). \\
\bottomrule
\end{tabular}
\end{table}
\FloatBarrier

Unless explicitly noted, experiments use seeds $700$--$707$ ($n=8$ paired seeds), with fixed initialization and paired comparisons per seed. Where $95\%$ confidence intervals are reported, they are two-sided Student-t intervals across seeds. Two exceptions use smaller seed budgets: Dual Mixed uses $2$ seeds ($700$--$701$), and selective margin-2 plus offline flip attribution uses $4$ seeds ($700$--$703$, giving $12$ dataset–seed paired runs). Throughout the paper, boldface in tables marks only the numerically largest mean among comparable rows in that panel for that dataset and never by itself implies statistical significance; statistical support is judged from the reported confidence intervals (or Holm-adjusted $p$-values for the interaction family).

Table 2 summarizes ground-truth access. The separation between oracle probes and label-free deployment is fundamental to our argument. For example, the from-scratch train-only baseline in the group-addition probe (Table 4) reaches $78.65\%$, $80.79\%$, and $68.56\%$, whereas Original DiPat in the support-gate protocol (Table 3) reaches $79.66\%$, $81.77\%$, and $69.98\%$. The difference comes from training epochs and checkpoint-selection rules (ground-truth $L\cup U_{\mathrm{val}}$ agreement vs.\ pool pseudo-label agreement), not from a data change. Comparing intervention deltas across these two tables is invalid; each delta is meaningful only against its own reference row.

\subsection{RQ1: Reliability Versus Supervision Value in Removal and Addition}

\subsubsection{Consensus gain and label-free support-gate removal}

\begin{figure}[!htbp]
\centering
\includegraphics[width=\textwidth]{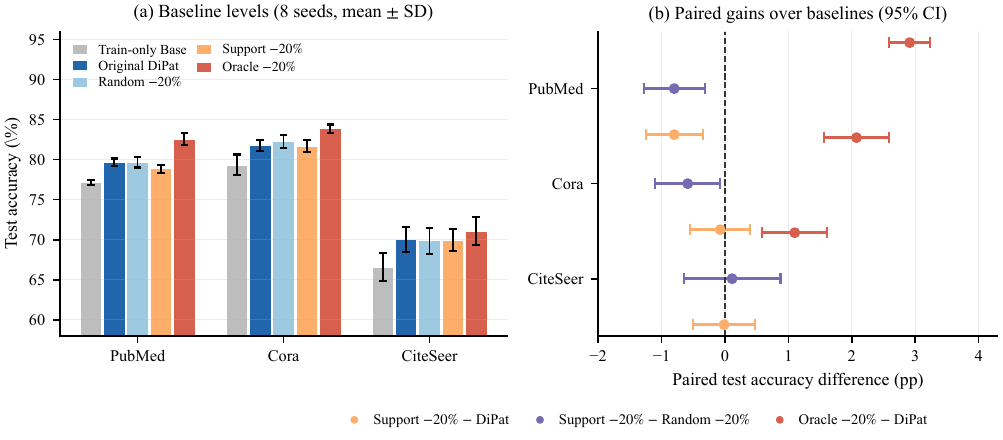}
\caption{Consensus baseline and $20\%$ removal interventions on seeds 700–707. (a) Mean test accuracy ($\pm$SD) of train-only supervision, Original DiPat, random removal, lowest-support removal, and oracle cwrong removal. (b) Paired accuracy differences with $95\%$ Student-t confidence intervals: support removal minus Original DiPat, support removal minus random removal, and oracle cwrong removal minus Original DiPat. Oracle removal improves over Original DiPat on all three datasets, whereas support-gate removal underperforms even random removal on PubMed and Cora.}
\label{fig:fig2_baseline_and_removal}
\end{figure}

Figure~\ref{fig:fig2_baseline_and_removal} and Table 3 show that Original DiPat consensus supervision works well on average: relative to training on $L$ alone, test accuracy rises from $77.13\%$, $79.34\%$, and $66.59\%$ to $79.66\%$, $81.77\%$, and $69.98\%$ (paired differences $-2.54$, $-2.44$, and $-3.39$ pp for train-only minus DiPat, all $95\%$ CIs strictly below zero).

However, filtering the $20\%$ of $S_1$ nodes with the lowest label-free neighborhood support score does not improve upon Original DiPat: the paired change relative to Original DiPat is $-0.80$ pp on PubMed ($95\%$ CI $[-1.25,-0.35]$), $-0.07$ pp on Cora ($[-0.55,+0.40]$), and $-0.01$ pp on CiteSeer ($[-0.50,+0.48]$). More tellingly, relative to random $20\%$ removal (Table 3 Panel C), support-gate removal is significantly worse on PubMed ($-0.80$ pp, CI $[-1.28,-0.32]$) and Cora ($-0.59$ pp, CI $[-1.10,-0.08]$), and indistinguishable from random on CiteSeer ($+0.11$ pp, CI $[-0.65,+0.88]$).

Why does a support score with cwrong-versus-cright AUC of $0.653$, $0.611$, and $0.639$ fail to beat random removal? Two numbers in Table 3 Panel D point to the explanation. First, the score does enrich cwrong in its removals: it removes on average $23.25$, $14.38$, and $19.88$ cwrong nodes per seed compared with random expectations of $14.45$, $10.78$, and $13.03$. Second, because it removes $20\%$ of $S_1$—roughly $86.9$, $77.1$, and $63.9$ nodes per seed—the majority of its removed nodes are still cright (approximately $73\%$ on PubMed and $81\%$ on Cora using ratios of mean counts). Removing mostly cright nodes to reach a small enrichment in cwrong destroys more useful consensus supervision than it saves. By contrast, the matched-budget oracle filter targeting cwrong removes a similar number of nodes yet improves Original DiPat by $+2.91$, $+2.07$, and $+1.10$ pp (CIs $[+2.59,+3.24]$, $[+1.56,+2.59]$, $[+0.59,+1.61]$; per-seed differences in Appendix Table A2). Random $20\%$ removal itself is essentially harmless relative to Original DiPat ($-0.00$, $+0.51$, $-0.13$ pp), suggesting the pool is somewhat redundant on average at the $20\%$ budget, while low-support prioritization is counterproductive.

\FloatBarrier

\FloatBarrier
\begin{table}[H]
\centering
\small
\setlength{\tabcolsep}{4pt}
\caption{Support-gate removal protocol ($n=8$ seeds 700--707). Panel A gives test accuracy levels (\%); Panels B--C give paired accuracy differences relative to Original DiPat and to random 20\% removal. Original DiPat and removal arms train a student from scratch on $L\cup\mathrm{pool}$ for 300 epochs with pseudo-label $A$; checkpoints are selected by agreement with accepted labels on that pool (no validation ground truth).}
\label{tab:baseline_removal}
\begin{tabular}{>{\raggedright\arraybackslash}p{5.4cm} >{\centering\arraybackslash}p{3.2cm} >{\centering\arraybackslash}p{3.2cm} >{\centering\arraybackslash}p{3.2cm}}
\toprule
Metric / condition & PubMed & Cora & CiteSeer \\
\midrule
\multicolumn{4}{@{}l}{\emph{Panel A: test accuracy level (\%, mean $\pm$ SD)}} \\*
Labeled training only (no pseudo-labels) & 77.13 $\pm$ 0.34 & 79.34 $\pm$ 1.31 & 66.59 $\pm$ 1.70 \\
Original DiPat & 79.66 $\pm$ 0.48 & 81.77 $\pm$ 0.73 & 69.98 $\pm$ 1.57 \\
Random 20\% removal from $S_1$ & 79.66 $\pm$ 0.65 & 82.29 $\pm$ 0.83 & 69.85 $\pm$ 1.66 \\
Lowest-support 20\% removal from $S_1$ & 78.86 $\pm$ 0.50 & 81.70 $\pm$ 0.72 & 69.96 $\pm$ 1.33 \\
Oracle $\mathrm{cwrong}$ removal (20\% budget) & 82.57 $\pm$ 0.72 & 83.85 $\pm$ 0.55 & 71.07 $\pm$ 1.71 \\
\multicolumn{4}{@{}l}{\emph{Panel B: paired $\Delta$ accuracy vs.\ Original DiPat (pp [95\% CI])}} \\*
Labeled training only & -2.54 [-2.91, -2.16] & -2.44 [-3.58, -1.29] & -3.39 [-4.51, -2.26] \\
Random 20\% removal & -0.00 [-0.41, +0.41] & +0.51 [+0.07, +0.96] & -0.13 [-0.49, +0.24] \\
Lowest-support 20\% removal & -0.80 [-1.25, -0.35] & -0.07 [-0.55, +0.40] & -0.01 [-0.50, +0.48] \\
Oracle $\mathrm{cwrong}$ removal & \best{+2.91 [+2.59, +3.24]} & \best{+2.07 [+1.56, +2.59]} & \best{+1.10 [+0.59, +1.61]} \\
\multicolumn{4}{@{}l}{\emph{Panel C: support removal minus random removal (pp [95\% CI])}} \\*
Support removal $-$ random removal & -0.80 [-1.28, -0.32] & -0.59 [-1.10, -0.08] & +0.11 [-0.65, +0.88] \\
\multicolumn{4}{@{}l}{\emph{Panel D: candidate-pool score diagnostics}} \\*
Support-score AUC for $\mathrm{cwrong}$ vs.\ $\mathrm{cright}$ & 0.653 [0.649, 0.657] & 0.611 [0.593, 0.628] & 0.639 [0.629, 0.650] \\
Confidence-score AUC for $\mathrm{cwrong}$ vs.\ $\mathrm{cright}$ & 0.655 [0.641, 0.669] & 0.709 [0.689, 0.729] & 0.603 [0.585, 0.621] \\
Mean $\mathrm{cwrong}$ nodes removed by support filter & 23.25 $\pm$ 2.55 & 14.38 $\pm$ 1.19 & 19.88 $\pm$ 3.00 \\
Random expectation for removed $\mathrm{cwrong}$ count & 14.45 & 10.78 & 13.03 \\
\bottomrule
\end{tabular}
\par\vspace{3pt}{\footnotesize Bold marks the numerically largest mean among comparable intervention rows of that panel for a dataset; bold does not itself imply statistical significance (95\% confidence intervals are shown relative to the stated reference). Accuracy-change entries are paired mean differences in percentage points (pp) with 95\% Student-t confidence intervals across seeds.}
\end{table}
\FloatBarrier

\subsubsection{Even true labels on cwrong nodes are harmful on average}

Table 4 tests whether the negative value of cwrong disappears once ground-truth labels are supplied. Starting from the same from-scratch supervised recipe on $L$ (oracle baseline $78.65\%$, $80.79\%$, $68.56\%$), we add equally budgeted subsets of candidate nodes labeled with their true labels (budget $T=\min(60,|\mathrm{cwrong}|,|\mathrm{hard}|)$ per seed). Adding cwrong nodes lowers test accuracy relative to the train-only baseline by $-5.90$ pp on PubMed (CI $[-8.73,-3.07]$), $-1.48$ pp on Cora ($[-2.87,-0.08]$), and $-2.74$ pp on CiteSeer ($[-4.27,-1.21]$). Relative to adding random candidate nodes, adding cwrong is worse by $-8.39$, $-3.54$, and $-4.40$ pp, with all confidence intervals below zero. By contrast, adding cright nodes with true labels improves over the baseline by $+1.92$, $+2.31$, and $+2.62$ pp, and adding random nodes improves it by $+2.49$, $+2.06$, and $+1.66$ pp.

The disagreement pool $\mathrm{hard}$ behaves differently from cwrong and heterogeneously across datasets: adding hard nodes with true labels gives $+0.24$ pp on PubMed (CI $[-1.29,+1.77]$, crossing zero) and $+1.64$ and $+2.31$ pp on Cora and CiteSeer. Hard-minus-random differences are $-2.25$ pp on PubMed (CI $[-4.02,-0.48]$), $-0.42$ on Cora, and $+0.65$ on CiteSeer. Therefore, $\mathrm{hard}$ is not a uniformly toxic group; the consistently wrong consensus subgroup $\mathrm{cwrong}$ is the group with consistently negative average supervision value even under oracle labels.

Panel D of Table 4 provides a structural correlate of this behavior. Using cosine 10-nearest neighbors among train and validation nodes (excluding self and never touching test labels) and ground-truth labels of those neighbors, we measure the fraction of neighbors sharing a node's own true label—its local true-label compatibility. On PubMed, Cora, and CiteSeer, this fraction is $37.26\%$, $25.47\%$, and $24.14\%$ for cwrong, compared with $54.70\%$, $32.65\%$, and $32.42\%$ for hard and $68.12\%$, $51.15\%$, and $51.37\%$ for cright. The ordering $\mathrm{cright} > \mathrm{hard} > \mathrm{cwrong}$ is strict on all three datasets. Cwrong nodes are not merely mislabeled by the consensus model; their own true class tends to be a local minority among their feature-space neighbors (Figure~\ref{fig:fig7_local_structure_and_synthetic}a illustrates this contrast alongside the synthetic experiment in Section 6.4).

\FloatBarrier
\begin{table}[H]
\centering
\small
\setlength{\tabcolsep}{4pt}
\caption{Group-addition oracle probe ($n=8$ seeds 700--707). A group $T$ sampled from candidate validation nodes is added to $L$ and trained with ground-truth labels from scratch for 300 epochs. Ground truth defines groups and selects checkpoints on $L\cup U_{\mathrm{val}}$ ($\mathrm{Student}$ pool $= \mathrm{train}\cup \mathrm{val}$); hence this is an oracle mechanism diagnostic, not a deployment method. Equal budget $T=\min(60,|\mathrm{cwrong}|,|\mathrm{hard}|)$ applies across the three groups within a seed (mean $T=50.12/56.12/56.88$ for PubMed/Cora/CiteSeer).}
\label{tab:group_addition}
\begin{tabular}{>{\raggedright\arraybackslash}p{5.4cm} >{\centering\arraybackslash}p{3.2cm} >{\centering\arraybackslash}p{3.2cm} >{\centering\arraybackslash}p{3.2cm}}
\toprule
Metric / condition & PubMed & Cora & CiteSeer \\
\midrule
\multicolumn{4}{@{}l}{\emph{Panel A: test accuracy level (\%, mean $\pm$ SD)}} \\*
Train-only supervised baseline & 78.65 $\pm$ 0.53 & 80.79 $\pm$ 0.54 & 68.56 $\pm$ 0.48 \\
Add $\mathrm{cwrong}$ (true labels) & 72.75 $\pm$ 3.76 & 79.31 $\pm$ 1.29 & 65.83 $\pm$ 1.80 \\
Add $\mathrm{cright}$ (true labels) & 80.57 $\pm$ 0.96 & 83.10 $\pm$ 0.62 & 71.19 $\pm$ 0.80 \\
Add $\mathrm{hard}$ (true labels) & 78.89 $\pm$ 1.82 & 82.42 $\pm$ 0.96 & 70.88 $\pm$ 1.27 \\
Add random candidate nodes (true labels) & 81.14 $\pm$ 0.80 & 82.85 $\pm$ 0.97 & 70.22 $\pm$ 0.73 \\
\multicolumn{4}{@{}l}{\emph{Panel B: paired $\Delta$ accuracy vs.\ protocol baseline (pp [95\% CI])}} \\*
Add $\mathrm{cwrong}$ & -5.90 [-8.73, -3.07] & -1.48 [-2.87, -0.08] & -2.74 [-4.27, -1.21] \\
Add $\mathrm{cright}$ & +1.92 [+0.90, +2.95] & \best{+2.31 [+1.74, +2.88]} & \best{+2.62 [+1.72, +3.53]} \\
Add $\mathrm{hard}$ & +0.24 [-1.29, +1.77] & +1.64 [+0.59, +2.69] & +2.31 [+1.25, +3.37] \\
Add random nodes & \best{+2.49 [+1.56, +3.42]} & +2.06 [+1.24, +2.89] & +1.66 [+0.82, +2.51] \\
\multicolumn{4}{@{}l}{\emph{Panel C: group-specific paired contrasts (pp [95\% CI])}} \\*
Add $\mathrm{cwrong}$ $-$ add random nodes & -8.39 [-12.00, -4.78] & -3.54 [-4.93, -2.15] & -4.40 [-6.07, -2.73] \\
Add $\mathrm{hard}$ $-$ add random nodes & -2.25 [-4.02, -0.48] & -0.42 [-1.69, +0.84] & +0.65 [-0.63, +1.93] \\
Add $\mathrm{cwrong}$ $-$ add $\mathrm{cright}$ & -7.82 [-11.52, -4.13] & -3.79 [-5.09, -2.49] & -5.36 [-6.66, -4.06] \\
\multicolumn{4}{@{}l}{\emph{Panel D: local true-label neighborhood agreement (cosine 10-NN in L2-normalized input features)}} \\*
$\mathrm{cwrong}$: neighbors sharing the node's true label & 37.26\% & 25.47\% & 24.14\% \\
$\mathrm{hard}$: neighbors sharing the node's true label & 54.70\% & 32.65\% & 32.42\% \\
$\mathrm{cright}$: neighbors sharing the node's true label & 68.12\% & 51.15\% & 51.37\% \\
\bottomrule
\end{tabular}
\par\vspace{3pt}{\footnotesize Bold marks the numerically largest mean among comparable intervention rows of that panel for a dataset; bold does not itself imply statistical significance (95\% confidence intervals are shown relative to the stated reference). Accuracy-change entries are paired mean differences in percentage points (pp) with 95\% Student-t confidence intervals across seeds. Neighbor agreement searches the 10 nearest nodes in train+validation (excluding self) using cosine similarity of L2-normalized features and ground-truth labels; test labels never enter the neighbor pool. It measures how locally supported a node's own true label is, not pseudo-label agreement.}
\end{table}
\FloatBarrier

\subsection{RQ2: Second-Class Information Content and Label-Free Separability}

\subsubsection{Wrong-consensus nodes contain substantial alternative-class information}

If cwrong nodes were simply uninformative noise, their second-choice class $B$ would be nearly random given that $A\neq y$. Table 5 Panel A provides strong evidence against this picture. Across eight seeds, the probability that $B_{\mathrm{vote}}$ hits the true class given cwrong in $S_1$ is $81.15\%$, $58.73\%$, and $53.73\%$ on PubMed ($C=3$), Cora ($C=7$), and CiteSeer ($C=6$), against uniform random expectations of $50.00\%$, $16.67\%$, and $20.00\%$—absolute lifts of roughly $31$, $42$, and $34$ pp. Inside the stricter Top-1/Top-2 unanimous subset $S_{12}$, the conditional $B_{\mathrm{vote}}$ hit rate given cwrong rises to $86.45\%$, $74.02\%$, and $65.86\%$ (Table 5 Panel A). This parallels, at the consensus level, the classic observation that a classifier's runner-up class is much better than chance when its top prediction is wrong \cite{hinton2015distilling}.

Two caveats qualify that information advantage. First, stricter agreement is not free of trade-offs in pool purity: although the conditional hit rate given cwrong inside $S_{12}$ is higher than inside $S_1$, $S_{12}$ contains a smaller share of cwrong overall, and its overall Top-1 accuracy is actually lower on Cora and CiteSeer (Table 1). Second, alternative-class information is not equivalent to a single canonical $B$. Panel B shows that $B_{\mathrm{vote}}$ and $B_{\mathrm{base}}$ agree on $93.20\%$ of $S_1$ on PubMed, but only on $59.69\%$ and $60.03\%$ on Cora and CiteSeer. On Cora and CiteSeer, which alternative class a method treats as $B$ therefore selects materially different node-label pairings and can supervise towards different target classes on more than $40\%$ of $S_1$ nodes.

\begin{figure}[!htbp]
\centering
\includegraphics[width=\textwidth]{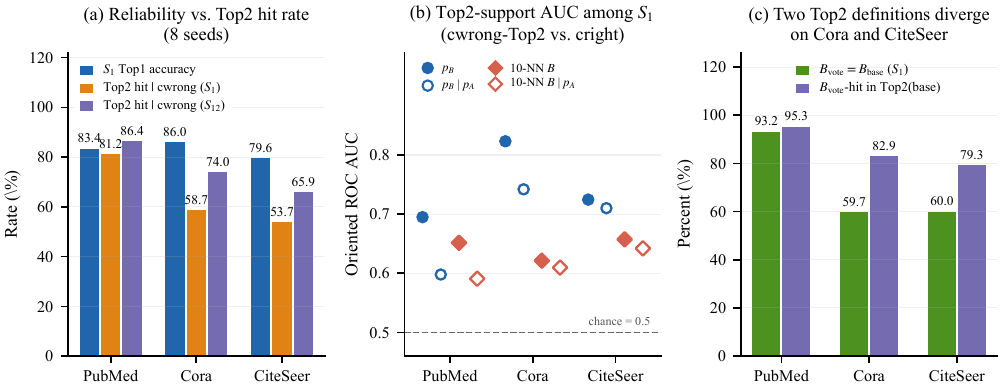}
\caption{Second-class information and Top-2 ambiguity. (a) Top-1 pseudo-label accuracy on $S_1$ compared with the conditional Top-2 hit rate given cwrong on $S_1$ and $S_{12}$. (b) Oriented ROC AUC on $S_1$ for separating $B_{\mathrm{base}}$-defined cwrong-Top2 from cright using four scores from Table 6 Panel A: global source-aggregated $p_B$, $p_A$-stratified $p_B$, global 10-NN training-label $B$ support, and $p_A$-stratified 10-NN $B$ support. (c) Green bars: agreement between $B_{\mathrm{vote}}$ and $B_{\mathrm{base}}$ on $S_1$; purple bars: fraction of $B_{\mathrm{base}}$-defined cwrong-Top2 nodes that are also hit by $B_{\mathrm{vote}}$. On Cora and CiteSeer $B_{\mathrm{vote}}$ and $B_{\mathrm{base}}$ agree on only ${\approx}60\%$ of $S_1$, yet among $B_{\mathrm{base}}$-defined cwrong-Top2 nodes $B_{\mathrm{vote}}$ still hits the true class on ${\approx}80$–$83\%$.}
\label{fig:fig3_top2_information_and_ambiguity}
\end{figure}

Panels C and D of Table 5 use two-seed reconstructed sources ($700$–$701$; separately retrained source checkpoints rather than the historical frozen caches of Panels A–B) and give complementary views. On cwrong, the true class sits at aggregate rank $2$ ($B_{\mathrm{agg}}$) in $80.00\%$, $60.71\%$, and $54.48\%$ of pooled cases (mean rank over all $C$ classes $2.200$, $2.821$, $2.918$, where rank $1$ is $A$). Requiring exact $6/6$ per-source Top-2 vote agreement inside cwrong covers $85.93\%$ of cwrong on PubMed but only $37.50\%$ and $33.58\%$ on Cora and CiteSeer; within that covered subset, vote-based conditional hit rates are $85.34\%$, $71.43\%$, and $68.89\%$. Multiplying coverage and conditional hit rate yields a joint yield of $73.33\%$, $26.79\%$, and $23.13\%$ of cwrong that is simultaneously covered by $6/6$ Top-2 unanimity and Top-2-vote-correct. Thus, Top-2 agreement is much more concentrated on PubMed than on Cora and CiteSeer, where two-thirds of cwrong nodes never reach a $6/6$ Top-2 vote consensus. Figure~\ref{fig:fig3_top2_information_and_ambiguity} summarizes both the Top-2 signal and this definitional ambiguity.

\FloatBarrier

\FloatBarrier
\begin{table}[H]
\centering
\small
\setlength{\tabcolsep}{4pt}
\caption{Second-candidate-class information content and definition ambiguity. Panel A reports per-seed means and SDs over seeds 700--707 ($n=8$). Panels C--D are offline analyses of separately retrained (reconstructed) source outputs on two seeds (700--701, pooled counts across seeds), not the historical frozen source checkpoints of Panels A--B, and must not be read as eight-seed estimates. Three second-class operators appear in this paper: $B_{\mathrm{vote}}$ (majority vote of per-source second choices, ties broken by aggregated source probability), $B_{\mathrm{agg}}$ (maximum mean branch probability after excluding $A$), and $B_{\mathrm{base}}$ (in the group-margin scan, on $S_1$ the maximum frozen base-student probability after excluding $A$). Panel C rank-2 refers to rank in mean branch probabilities ($B_{\mathrm{agg}}$), not $B_{\mathrm{vote}}$.}
\label{tab:top2_information}
\begin{tabular}{>{\raggedright\arraybackslash}p{5.4cm} >{\centering\arraybackslash}p{3.2cm} >{\centering\arraybackslash}p{3.2cm} >{\centering\arraybackslash}p{3.2cm}}
\toprule
Metric / condition & PubMed & Cora & CiteSeer \\
\midrule
\multicolumn{4}{@{}l}{\emph{Panel A: $B_{\mathrm{vote}}$ hit rate among $\mathrm{cwrong}$ nodes (seeds 700--707, \%)}} \\*
Given $\mathrm{cwrong}$ in $S_1$ & 81.15 $\pm$ 2.58 & 58.73 $\pm$ 5.09 & 53.73 $\pm$ 3.28 \\
Given $\mathrm{cwrong}$ in $S_{12}$ & 86.45 $\pm$ 1.10 & 74.02 $\pm$ 6.79 & 65.86 $\pm$ 5.01 \\
Random expectation $100/(C-1)$ & 50.00 & 16.67 & 20.00 \\
\multicolumn{4}{@{}l}{\emph{Panel B: agreement between second-class operators in $S_1$ (seeds 700--707, \%)}} \\*
Agreement $B_{\mathrm{vote}} = B_{\mathrm{base}}$ & 93.20 $\pm$ 1.61 & 59.69 $\pm$ 4.97 & 60.03 $\pm$ 4.36 \\
\multicolumn{4}{@{}l}{\emph{Panel C: rank of true class in mean branch probabilities on $\mathrm{cwrong}$ (reconstructed sources, seeds 700--701)}} \\*
True class at rank 2 (= $B_{\mathrm{agg}}$ hit, pooled \%) & 80.00 & 60.71 & 54.48 \\
Uniform random rank-2 expectation (\%) & 50.00 & 16.67 & 20.00 \\
Absolute lift over uniform rank 2 (pp) & +30.00 & +44.05 & +34.48 \\
Mean true-class rank over all $C$ classes (rank 1 is $A$) & 2.200 & 2.821 & 2.918 \\
\multicolumn{4}{@{}l}{\emph{Panel D: 6/6 exact per-source Top-2 unanimity among $\mathrm{cwrong}$ (seeds 700--701)}} \\*
Coverage: share of $\mathrm{cwrong}$ with 6/6 Top-2 agreement (\%) & 85.93 & 37.50 & 33.58 \\
Conditional hit rate given 6/6 Top-2 agreement (\%) & 85.34 & 71.43 & 68.89 \\
Joint yield: covered and Top-2-correct share of $\mathrm{cwrong}$ (\%) & 73.33 & 26.79 & 23.13 \\
\bottomrule
\end{tabular}
\end{table}
\FloatBarrier

\subsubsection{Can label-free scores separate beneficial difficult nodes?}

Table 6 evaluates offline separability across eight seeds for two positive/negative tasks: Panel A separates $B_{\mathrm{base}}$-defined $\mathrm{cwrong\text{-}Top2}$ (positive) from $\mathrm{cright}$ (negative), and Panel B separates $B_{\mathrm{vote}}$-defined cwrong-hit (positive) from $\mathrm{cright}$ (negative). Source-aggregated $p_B$ and log-probability margin separate the positive group from cright moderately well: global AUCs for $B_{\mathrm{base}}$-defined cwrong-Top2 are $0.695$, $0.823$, and $0.725$ for $p_B$, and $0.691$, $0.818$, and $0.710$ for the margin. Mean $p_B$ in the positive group ($0.278$, $0.170$, $0.160$) exceeds that in cright ($0.206$, $0.082$, $0.100$). The 10-NN training-label $B$-support feature—defined strictly as the fraction of a node's 10 nearest labeled training nodes (cosine similarity on L2-normalized input features) whose ground-truth training label equals $B$—also exceeds chance ($0.652$, $0.621$, $0.657$), and conditioning on five quintiles of $p_A$ leaves residual AUCs of $0.591$, $0.610$, and $0.642$.

Crucially, these AUCs do not measure the deployment-relevant discrimination \emph{within} cwrong (separating cwrong-Top2 from cwrong-miss). Comparing cwrong-Top2 against cright is comparatively easy because cright nodes already have high model confidence on their pseudo-label ($p_A$-only reference AUC $0.671$–$0.752$) and low $p_B$. The deployment problem is to tell, among consensus-wrong nodes that all have low $p_A$, which ones have a true and geometrically beneficial alternative $B$. The modest $p_A$-controlled AUCs ($0.598$–$0.744$) reinforce this distinction and help explain the limited deployment performance of the label-free filters tested in Section 5.5.

\FloatBarrier
\begin{table}[H]
\centering
\small
\setlength{\tabcolsep}{4pt}
\caption{Offline separability of Top-2-positive hard candidates from $\mathrm{cright}$ by second-class support metrics ($n=8$ seeds 700--707, observations pooled across seeds). AUCs are oriented so that $>0.5$ favors the positive group; `dir' gives the pre-specified raw score direction and `aligned' counts seeds sharing the pre-specified direction. In Panel A the positive group is $\mathrm{cwrong}$ satisfying $B_{\mathrm{base}}=y$ (pair mode of the group-matched margin scan) versus $\mathrm{cright}$. In Panel B the positive group is $\mathrm{cwrong}$ satisfying $B_{\mathrm{vote}}=y$ (main pair mode) versus $\mathrm{cright}$. Confidence-controlled AUC is weighted AUC across 5 quintile strata of $p_A$.}
\label{tab:top2_auc}
\begin{tabular}{>{\raggedright\arraybackslash}p{5.4cm} >{\centering\arraybackslash}p{3.2cm} >{\centering\arraybackslash}p{3.2cm} >{\centering\arraybackslash}p{3.2cm}}
\toprule
Metric / condition & PubMed & Cora & CiteSeer \\
\midrule
\multicolumn{4}{@{}l}{\emph{Panel A: $B_{\mathrm{base}}$-defined $\mathrm{cwrong}$-Top2 vs.\ $\mathrm{cright}$}} \\*
Global AUC: $p_B$ & 0.695 (dir +1, 8/8) & 0.823 (dir +1, 8/8) & 0.725 (dir +1, 8/8) \\
Global AUC: log-probability margin & 0.691 (dir -1, 8/8) & 0.818 (dir -1, 8/8) & 0.710 (dir -1, 8/8) \\
Global AUC: 10-NN training-label $B$ support & 0.652 (dir +1, 8/8) & 0.621 (dir +1, 8/8) & 0.657 (dir +1, 8/8) \\
Global AUC: $p_A$ (reference confidence) & 0.671 (dir -1) & 0.752 (dir -1) & 0.625 (dir -1) \\
$p_A$-controlled AUC (5 quintiles): $p_B$ & 0.598 & 0.742 & 0.710 \\
$p_A$-controlled AUC (5 quintiles): log-probability margin & 0.598 & 0.744 & 0.709 \\
$p_A$-controlled AUC (5 quintiles): 10-NN training-label $B$ support & 0.591 & 0.610 & 0.642 \\
\multicolumn{4}{@{}l}{\emph{Panel B: $B_{\mathrm{vote}}$-defined $\mathrm{cwrong}$-hit vs.\ $\mathrm{cright}$}} \\*
Global AUC: $p_B$ & 0.699 (dir +1, 8/8) & 0.804 (dir +1, 8/8) & 0.656 (dir +1, 8/8) \\
Global AUC: log-probability margin & 0.696 (dir -1, 8/8) & 0.793 (dir -1, 8/8) & 0.642 (dir -1, 8/8) \\
Global AUC: 10-NN training-label $B$ support & 0.642 (dir +1, 8/8) & 0.655 (dir +1, 8/8) & 0.648 (dir +1, 8/8) \\
Global AUC: $p_A$ (reference confidence) & 0.678 (dir -1) & 0.738 (dir -1) & 0.593 (dir -1) \\
$p_A$-controlled AUC (5 quintiles): $p_B$ & 0.599 & 0.738 & 0.661 \\
$p_A$-controlled AUC (5 quintiles): log-probability margin & 0.602 & 0.728 & 0.655 \\
$p_A$-controlled AUC (5 quintiles): 10-NN training-label $B$ support & 0.581 & 0.646 & 0.639 \\
\multicolumn{4}{@{}l}{\emph{Panel C: positive / negative group mean $p_B$}} \\*
Panel A task: pos ($\mathrm{cwrong}$-$\mathrm{Top2}$) / neg ($\mathrm{cright}$) & 0.278 / 0.206 & 0.170 / 0.082 & 0.160 / 0.100 \\
Panel B task: pos ($\mathrm{cwrong}$-hit) / neg ($\mathrm{cright}$) & 0.280 / 0.208 & 0.174 / 0.093 & 0.157 / 0.115 \\
\bottomrule
\end{tabular}
\par\vspace{3pt}{\footnotesize $p_B$ is the source-aggregated probability of candidate class $B$; logit margin is $\log(p_A+\epsilon)-\log(p_B+\epsilon)$; $p_A$ is source-aggregated probability of $A$. The $10$-NN $B$ support metric ($\mathrm{raw\_knn10\_B}$) is the fraction of the node's 10 nearest labeled training nodes (cosine similarity on raw L2-normalized features) whose ground-truth training label equals $B$; it uses only labeled training data, not candidate validation or test labels.}
\end{table}
\FloatBarrier

Table 7 provides an exploratory look inside $S_{12}$ on two seeds comparing $B_{\mathrm{vote}}$-defined cwrong-hit (positive) with cright (negative). Global AUCs for $p_B$ are $0.667$, $0.755$, and $0.668$, and conditioning 10-NN $B$ support on confidence strata (8–10 strata) leaves AUCs of $0.579$–$0.649$. Mean $p_B$ on cwrong-hit inside $S_{12}$ ($0.273$, $0.206$, $0.193$) is only modestly above cright ($0.213$, $0.132$, $0.150$) and comparable to cwrong-miss ($0.233$, $0.182$, $0.178$) on Cora and CiteSeer. Because these statistics rest on two seeds and descriptive AUCs without per-seed interval estimates, we treat them as exploratory motivation for probing strategies rather than evidence of a working filter.

\FloatBarrier
\begin{table}[H]
\centering
\small
\setlength{\tabcolsep}{4pt}
\caption{Exploratory separability within the dual-unanimous pool $S_{12}$ using offline analyses of two seeds (700--701). Positive group = $\mathrm{cwrong}$ in $S_{12}$ whose common Top-2 equals ground truth ($\mathrm{cwrong}$-hit); negative group = $\mathrm{cright}$ in $S_{12}$. Conditioned AUC for 10-NN $B$ support is weighted over strata of $p_B$ or logit margin (number of non-empty strata shown). Since $S_{12}$ is dominated by $\mathrm{cright}$ (74--85\%), this analysis concerns a small residual $\mathrm{cwrong}$ subset.}
\label{tab:top2_auc_s12}
\begin{tabular}{>{\raggedright\arraybackslash}p{5.4cm} >{\centering\arraybackslash}p{3.2cm} >{\centering\arraybackslash}p{3.2cm} >{\centering\arraybackslash}p{3.2cm}}
\toprule
Metric / condition & PubMed & Cora & CiteSeer \\
\midrule
\multicolumn{4}{@{}l}{\emph{Panel A: global AUC (positive = $\mathrm{cwrong}$-hit, negative = $\mathrm{cright}$)}} \\*
$p_B$ & 0.667 & 0.755 & 0.668 \\
log-probability margin & 0.662 & 0.737 & 0.655 \\
10-NN training-label $B$ support & 0.636 & 0.658 & 0.608 \\
\multicolumn{4}{@{}l}{\emph{Panel B: mean $p_B$ by group inside $S_{12}$}} \\*
$\mathrm{cwrong}$-hit mean $p_B$ & 0.273 & 0.206 & 0.193 \\
$\mathrm{cright}$ mean $p_B$ & 0.213 & 0.132 & 0.150 \\
$\mathrm{cwrong}$-miss mean $p_B$ & 0.233 & 0.182 & 0.178 \\
\multicolumn{4}{@{}l}{\emph{Panel C: 10-NN $B$ support AUC conditioned on confidence strata}} \\*
stratified by $p_B$ & 0.579 (10 strata) & 0.638 (8 strata) & 0.610 (9 strata) \\
stratified by log-probability margin & 0.586 (10 strata) & 0.649 (8 strata) & 0.615 (8 strata) \\
\bottomrule
\end{tabular}
\par\vspace{3pt}{\footnotesize Two seeds only; descriptive exploratory evidence. $p_B$ here is aggregated probability of $B_{\mathrm{vote}}$.}
\end{table}
\FloatBarrier

\subsection{RQ3: Supervision Targets, Pair Geometry, and Group-Dependent Margin Responses}

\subsubsection{Target replacement on fixed cwrong subsets}

We now turn to oracle mechanism probes in which $T$ is a fixed random subset of cwrong (mean size $60.00$, $53.88$, and $59.75$), shared identically across conditions within each seed, and all models continue from the same train-only supervised starting checkpoint $\theta_0$ under the same reference budget (100 epochs of continuation on train cross-entropy plus the candidate term; None continues on train cross-entropy alone, achieving $78.37\%$, $80.58\%$, and $67.95\%$ test accuracy).

\begin{figure}[!htbp]
\centering
\includegraphics[width=\textwidth]{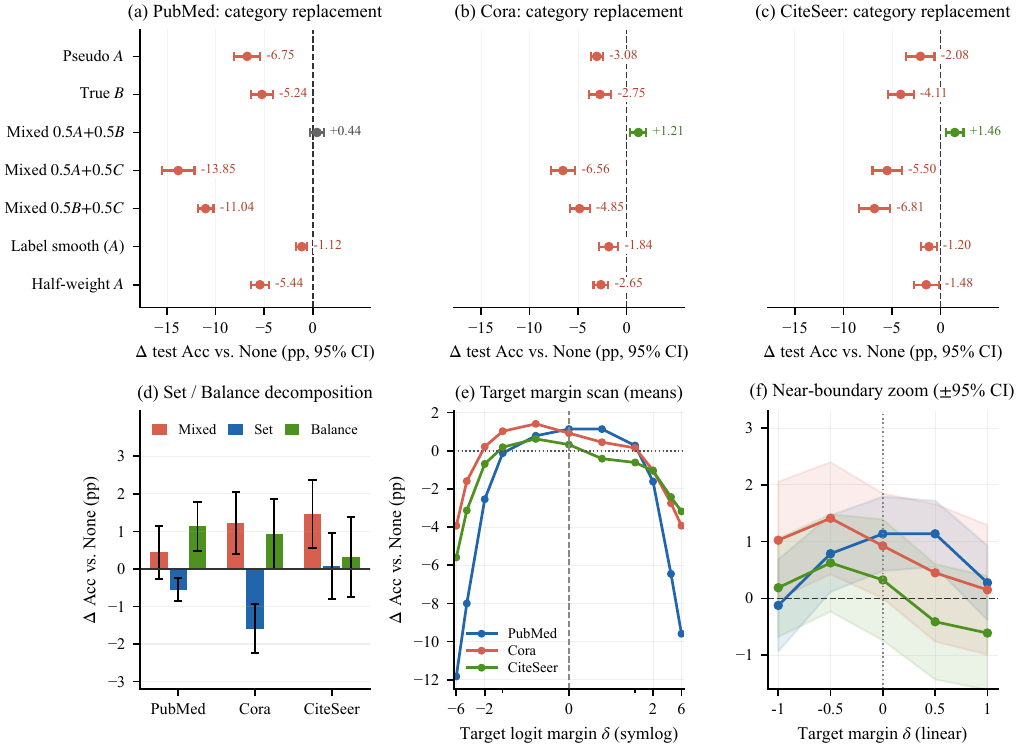}
\caption{Oracle supervision probes on fixed cwrong subsets (seeds 700–707). (a–c) Category-replacement effects on PubMed, Cora, and CiteSeer: pure one-hot $A$ and true $B$ both hurt, symmetric $0.5A+0.5B$ is positive or near zero, and third-class mixtures $0.5A+0.5C$ and $0.5B+0.5C$ cause large losses. (d) Exact Set/Balance decomposition of Mixed supervision. (e) Global target-margin scan mean accuracy change vs.\ None. (f) Zoom of the near-boundary margin region ($\delta\in[-1,1]$) with $95\%$ confidence intervals.}
\label{fig:fig4_cwrong_oracle_targets}
\end{figure}

Table 8 Panel A and Figure~\ref{fig:fig4_cwrong_oracle_targets} present the target-replacement curve. Both pure targets cause clear negative transfer:

\begin{itemize}
\item Pseudo-label $A$ alone degrades accuracy by $-6.75$ (CI $[-8.08,-5.42]$), $-3.08$ ($[-3.72,-2.43]$), and $-2.08$ pp ($[-3.52,-0.63]$).
\item True label $B=y$ alone also degrades accuracy by $-5.24$ (CI $[-6.37,-4.10]$), $-2.75$ ($[-3.91,-1.59]$), and $-4.11$ pp ($[-5.45,-2.78]$).
\end{itemize}

Both pure targets are negative in $8/8$ seeds on every dataset (Table 8 Panel C; per-seed values in Appendix Table A2). Using starting-student soft probabilities as targets (soft targets) yields smaller losses that are not uniformly distinguishable from zero ($-0.69$ pp with CI $[-1.32,-0.05]$ on PubMed, $-0.68$ on Cora, $+0.34$ on CiteSeer). In contrast, symmetric mixing $0.5A+0.5B$ reverses the sign of mean transfer to $+0.44$ (CI $[-0.26,+1.14]$), $+1.21$ ($[+0.39,+2.04]$), and $+1.46$ pp ($[+0.57,+2.36]$), with positive changes in $6/8$, $7/8$, and $7/8$ seeds. The PubMed mean for $0.5A+0.5B$ crosses zero in its $95\%$ interval, so we state the gain as statistically clear on Cora and CiteSeer and positive-but-inconclusive as an absolute gain on PubMed; what is strong on PubMed is the paired advantage of $0.5A+0.5B$ over both pure targets (Table 9 Panel B: $+5.67$ and $+7.19$ pp, CIs far above zero).

\FloatBarrier

Table 8 Panel D probes parameter-space localization by restricting parameter updates. Updating only the classifier head on true label $B$ worsens the damage on PubMed and Cora ($-7.71$ and $-7.41$ pp versus $-5.24$ and $-2.75$ pp for all-parameter updates), while updating only the encoder on true $B$ tracks the full-model loss closely ($-5.01$, $-2.68$, $-4.01$ pp). Conversely, updating only the head on pseudo-label $A$ reduces PubMed loss ($-0.85$ vs.\ $-6.75$ pp). This rules out a simple story in which only the final linear readout needs re-calibration: harm from hard labels on these nodes propagates into representation geometry, and head-only updates can damage existing class decision boundaries even further.

\FloatBarrier
\begingroup
\footnotesize
\setlength{\tabcolsep}{3.5pt}
\begin{longtable}{ >{\raggedright\arraybackslash}p{5.4cm} >{\centering\arraybackslash}p{3.25cm} >{\centering\arraybackslash}p{3.25cm} >{\centering\arraybackslash}p{3.25cm} }
\caption{Target-replacement probe on a fixed random $\mathrm{cwrong}$ subset $T$ ($n=8$ seeds 700--707). Every condition starts from the same train-only supervised checkpoint per seed and continues 100 epochs with loss $\mathrm{CE}_{L}(y)+\lambda\ell_T$ ($\lambda=1$ here), where $T$ has $T=\min(60,|\mathrm{cwrong}\cap U_{\mathrm{val}}|)$ nodes selected once per seed. Continuation uses no pseudo-label loss on the rest of $S_1$ and evaluates the last epoch directly without validation-label checkpoint selection. Panel D compares updating all parameters with updating only the classifier head or only the encoder.}
\label{tab:cwrong_targets} \\
\toprule
Metric / condition & PubMed & Cora & CiteSeer \\
\midrule
\endfirsthead
\multicolumn{4}{@{}l}{\footnotesize\emph{(Continued)}} \\
\toprule
Metric / condition & PubMed & Cora & CiteSeer \\
\midrule
\endhead
\bottomrule
\endlastfoot
\multicolumn{4}{@{}l}{\emph{Panel A: paired $\Delta$ accuracy vs.\ None (continued on train CE only) [pp, 95\% CI]}} \\*
True label $B=y$ (one-hot) & -5.24 [-6.37, -4.10] & -2.75 [-3.91, -1.59] & -4.11 [-5.45, -2.78] \\
Pseudo label $A$ (one-hot) & -6.75 [-8.08, -5.42] & -3.08 [-3.72, -2.43] & -2.08 [-3.52, -0.63] \\
Soft label: starting student softmax on $T$ & -0.69 [-1.32, -0.05] & -0.68 [-1.49, +0.14] & +0.34 [-0.46, +1.13] \\
Mix $\alpha=0.25$ ($0.25$ true $B$, $0.75$ pseudo $A$) & +0.03 [-0.92, +0.97] & +0.59 [-0.20, +1.37] & +0.59 [-0.43, +1.60] \\
Mix $\alpha=0.5$ ($0.5$ true $B$, $0.5$ pseudo $A$) & \best{+0.44 [-0.26, +1.14]} & \best{+1.21 [+0.39, +2.04]} & +1.46 [+0.57, +2.36] \\
Mix $\alpha=0.75$ ($0.75$ true $B$, $0.25$ pseudo $A$) & -0.69 [-1.43, +0.05] & +0.57 [-0.37, +1.52] & \best{+1.47 [+0.64, +2.31]} \\
\multicolumn{4}{@{}l}{\emph{Panel B: number of seeds with positive change (out of 8)}} \\*
True label $B=y$ (one-hot) & 0 / 8 & 0 / 8 & 0 / 8 \\
Pseudo label $A$ (one-hot) & 0 / 8 & 0 / 8 & 0 / 8 \\
Soft label: starting student softmax on $T$ & 1 / 8 & 2 / 8 & 5 / 8 \\
Mix $\alpha=0.25$ ($0.25$ true $B$, $0.75$ pseudo $A$) & 4 / 8 & 6 / 8 & 6 / 8 \\
Mix $\alpha=0.5$ ($0.5$ true $B$, $0.5$ pseudo $A$) & 6 / 8 & 7 / 8 & 7 / 8 \\
Mix $\alpha=0.75$ ($0.75$ true $B$, $0.25$ pseudo $A$) & 2 / 8 & 5 / 8 & 7 / 8 \\
\multicolumn{4}{@{}l}{\emph{Panel C: subset size and reference level}} \\*
Subset size $T$ (mean $\pm$ SD) & 60.00 $\pm$ 0.00 & 53.88 $\pm$ 3.31 & 59.75 $\pm$ 0.71 \\
None (train-CE continuation) test accuracy (\%) & 78.37 $\pm$ 0.36 & 80.58 $\pm$ 0.82 & 67.95 $\pm$ 0.62 \\
Seeds where both True and Pseudo hurt & 8 / 8 & 8 / 8 & 8 / 8 \\
\multicolumn{4}{@{}l}{\emph{Panel D: partial-parameter updates (mean $\Delta$ [95\% CI] vs.\ None)}} \\*
All parameters — True $B$ & -5.24 [-6.37, -4.10] & -2.75 [-3.91, -1.59] & -4.11 [-5.45, -2.78] \\
All parameters — Pseudo $A$ & -6.75 [-8.08, -5.42] & -3.08 [-3.72, -2.43] & -2.08 [-3.52, -0.63] \\
Classifier head only — True $B$ & -7.71 [-10.15, -5.27] & -7.41 [-8.23, -6.59] & -2.04 [-2.96, -1.12] \\
Classifier head only — Pseudo $A$ & -0.85 [-1.22, -0.48] & -2.90 [-3.81, -1.99] & -1.56 [-2.76, -0.37] \\
Encoder only — True $B$ & -5.01 [-5.66, -4.37] & -2.68 [-3.65, -1.70] & -4.01 [-5.21, -2.81] \\
Encoder only — Pseudo $A$ & -6.30 [-7.59, -5.01] & -2.89 [-3.80, -1.98] & -1.64 [-2.78, -0.50] \\
\end{longtable}
\vspace{-2pt}{\footnotesize Bold marks the numerically largest mean among comparable intervention rows of that panel for a dataset; bold does not itself imply statistical significance (95\% confidence intervals are shown relative to the stated reference). Accuracy-change entries are paired mean differences in percentage points (pp) with 95\% Student-t confidence intervals across seeds.\par}
\endgroup
\FloatBarrier

\subsubsection{Specificity to the \{A, B\} class pair}

If $0.5A+0.5B$ helped merely because it softens labels, reduces loss scale, or distributes probability mass away from hard one-hot targets, then generic smoothing, label down-weighting, or mixing with an unrelated class should work equally well. Table 9 is inconsistent with these generic accounts.

Replacing $B$ with a random third class $C$ (sampled once per candidate per seed uniformly from classes other than $A$ and $B$) produces drastic losses: $0.5A+0.5C$ yields $-13.85$ (CI $[-15.52,-12.18]$), $-6.56$ ($[-7.83,-5.29]$), and $-5.50$ pp ($[-7.01,-3.99]$), and $0.5B+0.5C$ yields $-11.04$, $-4.85$, and $-6.81$ pp. The paired difference $(0.5A+0.5B) - (0.5A+0.5C)$ is $+14.29$, $+7.77$, and $+6.96$ pp with confidence intervals well above zero on all three datasets (Table 9 Panel B). Label smoothing centered on $A$ or $B$—implemented as $0.5$ mass on the focal class and $0.5$ distributed uniformly over the other $C-1$ real classes, with zero mass on the unused $(C+1)$-th output column—remains negative on average everywhere ($\mathrm{LS\text{-}}A$: $-1.12$, $-1.84$, $-1.20$ pp; $\mathrm{LS\text{-}}B$: $-0.79$, $-0.98$, $-0.91$ pp). This parallels the observation that label smoothing alters representation geometry and calibration rather than simply scaling down loss \cite{muller2019label}. Reducing supervision weight to $\lambda=0.5$ on pure $A$ or pure $B$ likewise remains negative ($\lambda=0.5$ on $A$: $-5.44$, $-2.65$, $-1.48$ pp). Thus softening and down-weighting mitigate but do not reverse the negative value of hard single-class supervision on cwrong. Two boundaries must be kept in view: $C$ was drawn only once per candidate per seed, so repeated-$C$ variance is unestimated; and $0.5A+0.5B$'s own mean gain vs.\ None is not significantly above zero on PubMed. The strongest supported statement is therefore the contrast between the $\{A,B\}$ pair and alternatives, rather than a claim that symmetric mixing universally raises accuracy.

\FloatBarrier
\begin{table}[H]
\centering
\small
\setlength{\tabcolsep}{4pt}
\caption{Category-combination and smoothing probe on the same fixed $\mathrm{cwrong}$ subsets and shared starting checkpoints as Table 8 ($n=8$ seeds 700--707). $A$ is the unanimous wrong pseudo-label, $B=y$ the true class, and $C$ is drawn once per candidate uniformly from $\{0,\dots,C-1\}\setminus\{A,B\}$ using a fixed generator seeded with $\mathrm{seed}+6100$ (variance from alternative draws of $C$ is not separately estimated). Label smoothing around $A$ ($\mathrm{LS\text{-}A}$) places mass $0.5$ on $A$ and $0.5/(C-1)$ on each of the other $C-1$ true classes (including $B$ and $C$; the $(C+1)$-th unused output logit receives zero target mass). Reduced conditions use $\lambda=0.5$.}
\label{tab:category_replacement}
\begin{tabular}{>{\raggedright\arraybackslash}p{5.4cm} >{\centering\arraybackslash}p{3.2cm} >{\centering\arraybackslash}p{3.2cm} >{\centering\arraybackslash}p{3.2cm}}
\toprule
Metric / condition & PubMed & Cora & CiteSeer \\
\midrule
\multicolumn{4}{@{}l}{\emph{Panel A: paired $\Delta$ accuracy vs.\ None (pp [95\% CI])}} \\*
True $B$ only & -5.24 [-6.37, -4.10] & -2.75 [-3.91, -1.59] & -4.11 [-5.45, -2.78] \\
Pseudo $A$ only & -6.75 [-8.08, -5.42] & -3.08 [-3.72, -2.43] & -2.08 [-3.52, -0.63] \\
Mixture $0.5A+0.5B$ & \best{+0.44 [-0.26, +1.14]} & \best{+1.21 [+0.39, +2.04]} & \best{+1.46 [+0.57, +2.36]} \\
Mixture $0.5A+0.5C$ & -13.85 [-15.52, -12.18] & -6.56 [-7.83, -5.29] & -5.50 [-7.01, -3.99] \\
Mixture $0.5B+0.5C$ & -11.04 [-11.86, -10.22] & -4.85 [-5.88, -3.82] & -6.81 [-8.41, -5.22] \\
Label smoothing $\mathrm{LS\text{-}A}$ & -1.12 [-1.69, -0.56] & -1.84 [-2.80, -0.87] & -1.20 [-1.99, -0.41] \\
Label smoothing $\mathrm{LS\text{-}B}$ & -0.79 [-1.09, -0.48] & -0.98 [-1.91, -0.04] & -0.91 [-1.56, -0.27] \\
Reduced-weight pseudo $A$ ($\lambda=0.5$) & -5.44 [-6.35, -4.53] & -2.65 [-3.41, -1.89] & -1.48 [-2.75, -0.20] \\
Reduced-weight true $B$ ($\lambda=0.5$) & -3.73 [-4.62, -2.83] & -1.90 [-2.90, -0.90] & -2.29 [-3.63, -0.95] \\
\multicolumn{4}{@{}l}{\emph{Panel B: paired contrasts against $0.5A+0.5B$ (pp [95\% CI])}} \\*
$(0.5A+0.5B) - B$ & +5.67 [+4.31, +7.04] & +3.96 [+2.73, +5.19] & +5.58 [+4.51, +6.64] \\
$(0.5A+0.5B) - A$ & +7.19 [+5.94, +8.43] & +4.29 [+3.58, +4.99] & +3.54 [+2.79, +4.29] \\
$(0.5A+0.5B) - (0.5A+0.5C)$ & +14.29 [+12.73, +15.85] & +7.77 [+6.63, +8.92] & +6.96 [+5.98, +7.94] \\
$(0.5A+0.5B) - \mathrm{LS\text{-}A}$ & +1.56 [+0.72, +2.41] & +3.05 [+2.33, +3.77] & +2.66 [+2.29, +3.04] \\
\multicolumn{4}{@{}l}{\emph{Panel C: test accuracy levels (\%, mean $\pm$ SD)}} \\*
None & 78.37 $\pm$ 0.36 & 80.58 $\pm$ 0.82 & 67.95 $\pm$ 0.62 \\
$A$ & 71.62 $\pm$ 1.39 & 77.50 $\pm$ 0.73 & 65.87 $\pm$ 1.43 \\
$B$ & 73.14 $\pm$ 1.55 & 77.83 $\pm$ 1.37 & 63.84 $\pm$ 1.29 \\
$0.5A+0.5B$ & 78.81 $\pm$ 0.81 & 81.79 $\pm$ 0.46 & 69.41 $\pm$ 0.70 \\
$0.5A+0.5C$ & 64.52 $\pm$ 1.76 & 74.01 $\pm$ 1.29 & 62.45 $\pm$ 1.44 \\
\bottomrule
\end{tabular}
\par\vspace{3pt}{\footnotesize Bold marks the numerically largest mean among comparable intervention rows of that panel for a dataset; bold does not itself imply statistical significance (95\% confidence intervals are shown relative to the stated reference). Accuracy-change entries are paired mean differences in percentage points (pp) with 95\% Student-t confidence intervals across seeds.}
\end{table}
\FloatBarrier

\subsubsection{Exact decomposition: Set versus Balance}

To pinpoint what $0.5A+0.5B$ does differently from sharpening $A$, Table 10 uses the exact algebraic decomposition $\mathrm{Mixed} = \mathrm{Set} + \mathrm{Balance}$ defined in Section 4.3.

On random fixed cwrong subsets $T$, $\mathrm{Set}$ (driving pair mass $s=p_A+p_B$ toward $1$ while leaving the ratio free) gives $-0.55$ (CI $[-0.85,-0.25]$) on PubMed, $-1.59$ ($[-2.25,-0.93]$) on Cora, and $+0.07$ ($[-0.80,+0.95]$) on CiteSeer. $\mathrm{Balance}$ (adjusting only $q_A$ vs.\ $q_B$, equivalently $\mathrm{Margin}_0$) gives $+1.14$ ($[+0.48,+1.79]$), $+0.92$ ($[-0.00,+1.85]$), and $+0.33$ ($[-0.74,+1.39]$) pp. The paired contrast $\mathrm{Balance}-\mathrm{Set}$ is significant on PubMed ($+1.69$, CI $[+1.05,+2.33]$) and Cora ($+2.51$, CI $[+1.72,+3.30]$), and near zero on CiteSeer ($+0.25$, CI $[-0.83,+1.33]$). However, Set's incremental contribution on top of Balance ($\mathrm{Mixed}-\mathrm{Balance}$) is positive and significant on CiteSeer ($+1.14$, CI $[+0.53,+1.74]$), slightly negative on PubMed ($-0.70$, CI $[-1.23,-0.17]$), and indistinguishable from zero on Cora ($+0.29$). So Set is not universally useless—it complements Balance on CiteSeer—but Balance is the component whose effect is consistently positive across datasets.

Panel C of Table 10 shows what these two losses physically do on $T$. At the shared starting point, mean $(p_A, p_B, s)$ is $(0.757, 0.171, 0.928)$ on PubMed, $(0.774, 0.102, 0.876)$ on Cora, and $(0.821, 0.077, 0.898)$ on CiteSeer. After training with Set alone, pair mass rises to $0.992$–$0.999$ while $p_A$ stays dominant and grows further ($0.842$, $0.917$, $0.943$)—the model becomes \emph{more} certain of the wrong consensus label $A$. After training with Balance alone, $(p_A, p_B)$ equalizes near $(0.47, 0.43)$, $(0.38, 0.37)$, and $(0.37, 0.36)$ while pair mass drops to $0.904$, $0.755$, and $0.730$. Full Mixed reaches both near-equal probabilities ($\approx 0.50$ vs.\ $0.49$) and high pair mass ($0.981$–$0.995$). In other words, Set concentrates belief onto the pair and sharpens the wrong winner; Balance removes the winner's margin dominance, and only the latter consistently aligns with improved test generalization on random cwrong subsets.

\FloatBarrier
\begin{table}[H]
\centering
\small
\setlength{\tabcolsep}{4pt}
\caption{Exact loss decomposition on fixed $\mathrm{cwrong}$ subsets (same shared starts, $T$ and 100-epoch schedule; $n=8$ seeds). With $s=p_A+p_B$ and $m=z_A-z_B=\log p_A-\log p_B$, $\mathrm{Set}=-\log s$ maximizes pair probability mass, $\mathrm{Balance}=\log s-\tfrac12(\log p_A+\log p_B)=-\tfrac12\log(q_A q_B)$ (with $q_A=p_A/s$, $q_B=p_B/s$) depends only on the within-pair conditional ratio and is invariant to $s$, and $\mathrm{Mixed}=\tfrac12\mathrm{NLL}(A)+\tfrac12\mathrm{NLL}(B)=\mathrm{Set}+\mathrm{Balance}$. Also $\mathrm{Margin}_{\delta=0}(m)=\log(2\cosh(m/2))=\mathrm{Balance}$ analytically (unit-test forward difference $4.44\times10^{-16}$, gradient difference $6.94\times10^{-18}$).}
\label{tab:loss_decomposition}
\begin{tabular}{>{\raggedright\arraybackslash}p{5.4cm} >{\centering\arraybackslash}p{3.2cm} >{\centering\arraybackslash}p{3.2cm} >{\centering\arraybackslash}p{3.2cm}}
\toprule
Metric / condition & PubMed & Cora & CiteSeer \\
\midrule
\multicolumn{4}{@{}l}{\emph{Panel A: paired $\Delta$ accuracy vs.\ None (pp [95\% CI])}} \\*
$\mathrm{Mixed}=\mathrm{Set}+\mathrm{Balance}$ & +0.44 [-0.26, +1.14] & +1.21 [+0.39, +2.04] & \best{+1.46 [+0.57, +2.36]} \\
$\mathrm{Set}$ (pair mass only) & -0.55 [-0.85, -0.25] & -1.59 [-2.25, -0.93] & \best{+0.07 [-0.80, +0.95]} \\
$\mathrm{Balance}$ (pair ratio only) & \best{+1.14 [+0.48, +1.79]} & +0.92 [-0.00, +1.85] & +0.33 [-0.74, +1.39] \\
\multicolumn{4}{@{}l}{\emph{Panel B: paired contrasts between components (pp [95\% CI])}} \\*
$\mathrm{Balance}-\mathrm{Set}$ & +1.69 [+1.05, +2.33] & +2.51 [+1.72, +3.30] & +0.25 [-0.83, +1.33] \\
$\mathrm{Mixed}-\mathrm{Balance}$ (Set increment) & -0.70 [-1.23, -0.17] & +0.29 [-0.11, +0.69] & +1.14 [+0.53, +1.74] \\
\multicolumn{4}{@{}l}{\emph{Panel C: mean probabilities on $T$ (format $p_A\,/\,p_B\,/\,p_A+p_B$)}} \\*
Initial at shared start & 0.757 / 0.171 / 0.928 & 0.774 / 0.102 / 0.876 & 0.821 / 0.077 / 0.898 \\
$\mathrm{Mixed}$ final & 0.511 / 0.470 / 0.981 & 0.498 / 0.492 / 0.990 & 0.509 / 0.486 / 0.995 \\
$\mathrm{Set}$ final & 0.842 / 0.150 / 0.992 & 0.917 / 0.081 / 0.998 & 0.943 / 0.057 / 0.999 \\
$\mathrm{Balance}$ final & 0.471 / 0.433 / 0.904 & 0.383 / 0.372 / 0.755 & 0.374 / 0.355 / 0.730 \\
\bottomrule
\end{tabular}
\par\vspace{3pt}{\footnotesize Bold marks the numerically largest mean among comparable intervention rows of that panel for a dataset; bold does not itself imply statistical significance (95\% confidence intervals are shown relative to the stated reference). Accuracy-change entries are paired mean differences in percentage points (pp) with 95\% Student-t confidence intervals across seeds.}
\end{table}
\FloatBarrier

\subsubsection{Global target-margin scan}

Table 11 and Figure~\ref{fig:fig4_cwrong_oracle_targets}e--f scan $\mathrm{Margin}_\delta$ on the same fixed random cwrong subsets over $\delta\in[-6,6]$. The response is sharply inverted-U shaped and asymmetric around zero. At far negative margins ($\delta=-6$), gains are $-11.82$, $-3.93$, and $-5.59$ pp—pushing cwrong nodes all the way toward extreme $B$ dominance ($m\to -6$) hurts badly even though $B$ is correct for a large fraction of these nodes. At far positive margins ($\delta=4,6$), gains are $-6.45$ and $-9.59$ pp on PubMed—reinforcing the wrong pseudo-label $A$ is likewise destructive. Gains concentrate in the near-boundary region $\delta\in\{-0.5,0,0.5\}$: PubMed peaks at $+1.14$ at both $\delta=0$ and $\delta=0.5$ ($\delta=-0.5$: $+0.79$), Cora peaks at $+1.41$ at $\delta=-0.5$ ($\delta=0$: $+0.92$), and CiteSeer peaks at $+0.63$ at $\delta=-0.5$ (CI $[-0.23,+1.48]$, crossing zero).

The region contrast of near ($\{-0.5,0,0.5\}$) minus positive-far ($\{1,2\}$) is $+7.02$, $+3.49$, and $+2.54$ pp (all CIs strictly positive), and near minus negative-far ($\{-1,-2\}$) is $+8.59$, $+2.69$, and $+3.46$ pp (all CIs strictly positive). Per-seed best margins (tie-averaged) have medians $0.25$, $-0.5$, and $-0.5$, and $8/8$, $8/8$, and $7/8$ per-seed optima lie inside $[-1,1]$. This establishes that for random cwrong subsets the productive geometric regime is margin softening toward balance, not pushing the decision boundary across to $B$.

\FloatBarrier
\begin{table}[H]
\centering
\small
\setlength{\tabcolsep}{4pt}
\caption{Global target-margin scan on fixed random $\mathrm{cwrong}$ subsets ($n=8$ seeds 700--707). Each run minimizes $\mathrm{Margin}_\delta(m)=\log(2\cosh((m-\delta)/2))$ on $T$ in addition to training-set cross-entropy for 100 epochs from the shared start. Panel A reports paired differences relative to None; Panel C contrasts the near-boundary window $\delta\in\{-0.5,0,0.5\}$ with positive-far ($\delta\in\{1,2\}$) and negative-far ($\delta\in\{-1,-2\}$) windows.}
\label{tab:margin_scan}
\begin{tabular}{>{\raggedright\arraybackslash}p{5.4cm} >{\centering\arraybackslash}p{3.2cm} >{\centering\arraybackslash}p{3.2cm} >{\centering\arraybackslash}p{3.2cm}}
\toprule
Metric / condition & PubMed & Cora & CiteSeer \\
\midrule
\multicolumn{4}{@{}l}{\emph{Panel A: paired $\Delta$ accuracy vs.\ None by target margin $\delta$ (pp [95\% CI])}} \\*
$\delta=-6$ & -11.82 [-13.07, -10.58] & -3.93 [-5.25, -2.60] & -5.59 [-7.09, -4.08] \\
$\delta=-4$ & -8.00 [-9.19, -6.81] & -1.59 [-2.52, -0.65] & -3.12 [-4.27, -1.98] \\
$\delta=-2$ & -2.54 [-3.47, -1.61] & +0.21 [-0.92, +1.34] & -0.69 [-1.79, +0.41] \\
$\delta=-1$ & -0.13 [-0.94, +0.69] & +1.02 [-0.01, +2.06] & +0.19 [-0.68, +1.06] \\
$\delta=-0.5$ & +0.79 [+0.11, +1.46] & \best{+1.41 [+0.42, +2.40]} & \best{+0.63 [-0.23, +1.48]} \\
$\delta=0$ ($=\mathrm{Balance}$) & \best{+1.14 [+0.48, +1.79]} & +0.92 [-0.00, +1.85] & +0.33 [-0.74, +1.39] \\
$\delta=0.5$ & \best{+1.14 [+0.55, +1.72]} & +0.45 [-0.76, +1.66] & -0.41 [-1.43, +0.61] \\
$\delta=1$ & +0.27 [-0.38, +0.93] & +0.15 [-0.99, +1.29] & -0.61 [-1.62, +0.39] \\
$\delta=2$ & -1.61 [-2.55, -0.68] & -1.03 [-2.29, +0.24] & -1.05 [-2.03, -0.07] \\
$\delta=4$ & -6.45 [-7.89, -5.01] & -2.75 [-4.08, -1.42] & -2.43 [-3.58, -1.27] \\
$\delta=6$ & -9.59 [-11.58, -7.59] & -3.93 [-5.31, -2.54] & -3.18 [-4.46, -1.89] \\
\multicolumn{4}{@{}l}{\emph{Panel B: positive / negative seed counts at selected $\delta$}} \\*
Pos / neg seeds at $\delta=-2$ & 0 / 8 & 6 / 2 & 1 / 7 \\
Pos / neg seeds at $\delta=0$ & 8 / 0 & 6 / 2 & 5 / 3 \\
Pos / neg seeds at $\delta=1$ & 5 / 3 & 4 / 4 & 3 / 5 \\
Pos / neg seeds at $\delta=4$ & 0 / 8 & 0 / 8 & 1 / 7 \\
\multicolumn{4}{@{}l}{\emph{Panel C: region contrasts and per-seed optimum summary}} \\*
Near ($\{-0.5,0,0.5\}$) minus pos-far ($\{1,2\}$) & +7.02 [+5.75, +8.30] & +3.49 [+2.64, +4.35] & +2.54 [+1.66, +3.42] \\
Near ($\{-0.5,0,0.5\}$) minus neg-far ($\{-1,-2\}$) & +8.59 [+7.48, +9.70] & +2.69 [+2.18, +3.21] & +3.46 [+2.40, +4.52] \\
Median per-seed best $\delta$ (ties at median) & 0.25 & -0.5 & -0.5 \\
Seeds with best $\delta\in[-1,1]$ (out of 8) & 8 / 8 & 8 / 8 & 7 / 8 \\
\bottomrule
\end{tabular}
\par\vspace{3pt}{\footnotesize Bold marks the numerically largest mean among comparable intervention rows of that panel for a dataset; bold does not itself imply statistical significance (95\% confidence intervals are shown relative to the stated reference). Accuracy-change entries are paired mean differences in percentage points (pp) with 95\% Student-t confidence intervals across seeds.}
\end{table}
\FloatBarrier

\subsubsection{Group-matched scan: supervision geometry is not universal}

A global optimum averaged over random cwrong subsets could hide opposing responses of subgroups, and a single target margin $\delta^*$ applied to every hard or pseudo-labeled node could therefore backfire. Table 12 (with complete curves in Appendix Table A1 and Figure~\ref{fig:fig5_group_margin_responses}) tests this using four groups under equal per-seed budgets.

\begin{figure}[!htbp]
\centering
\includegraphics[width=\textwidth]{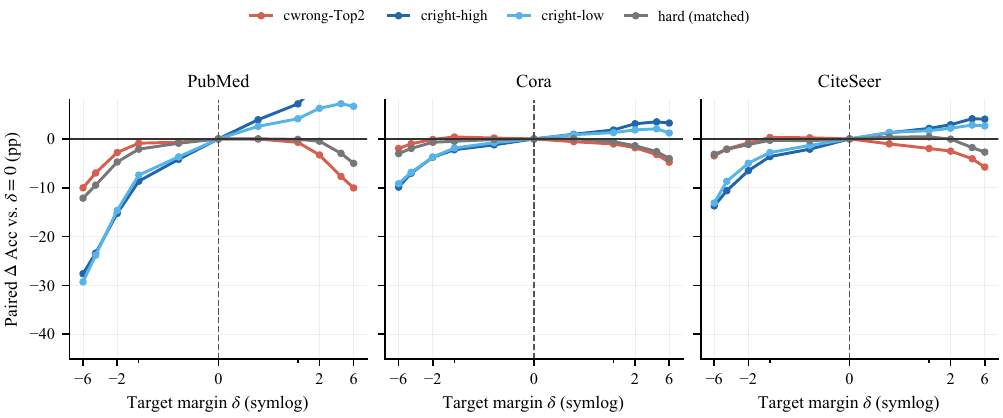}
\caption{Group-matched target-margin response curves (seeds 700–707), plotted as the paired accuracy difference between $\mathrm{Margin}_\delta$ and the reference $\mathrm{Margin}_0$ ($\delta=0$), so all four curves pass through $0$ at $\delta=0$. Complete paired gains relative to the None continuation baseline are given in Table 12 and Appendix Table A1 (the two references differ by the constant shift $\Delta_0(\text{vs.\ None})$ per group). The horizontal axis uses symmetric log scaling. Cwrong-Top2 peaks near $\delta\approx0$, whereas cright-high and cright-low prefer large positive $\delta$ and degrade steeply near zero or negative margins.}
\label{fig:fig5_group_margin_responses}
\end{figure}
\FloatBarrier

The four groups exhibit fundamentally different response functions:

\begin{itemize}
\item cwrong-Top2 (under $B_{\mathrm{base}}$) peaks near the boundary: every seed's optimal $\delta^*$ lies in $[-1,1]$ ($8/8$ on all three datasets, median $\delta^* = 0.25, -1.0, -0.625$). Its near-boundary gain vs.\ None $V_{\mathrm{near}}$ is $+0.96$ (CI $[+0.55,+1.37]$), $+0.51$ ($[-0.28,+1.31]$), and $+1.13$ pp ($[+0.49,+1.77]$). Its positive-far preference contrast $P_+ = V_{\mathrm{near}} - \bar{\Delta}(R_+)$ is positive and significant on all three datasets ($+1.76$, $+1.29$, $+1.96$ pp), whereas its $P_-$ contrast is significant only on PubMed ($+1.60$), slightly negative on Cora ($-0.28$), and near zero on CiteSeer ($-0.01$). Even for nodes whose alternative $B$ is the true label, going all the way to far positive (pseudo-label-confirming) margins is worse than near-boundary balance; moving toward far negative margins is dataset-dependent.
\item cright-high and cright-low show the mirror-image preference. All $8/8$ seeds in both groups on all three datasets have $\delta^* > 1$, with median $\delta^*$ of $6$ (PubMed) and $4$ (Cora, CiteSeer) for cright-high and $4$ across all three datasets for cright-low. Their near-boundary gain $V_{\mathrm{near}}$ is strongly negative for cright-high ($-15.28$, $-3.58$, $-3.92$ pp) and negative for cright-low ($-5.49$, $-2.41$, $-1.72$ pp). At $\delta=-2$, cright-high loses $-30.45$ pp on PubMed. The geometry is intuitive: for a correctly predicted consensus node, $A$ is already the true label and the model's positive margin $m$ is a correct margin; dragging $m$ toward zero destroys a true margin, whereas preserving or reinforcing positive $m$ ($\delta\ge 4$) keeps accuracy at or near the None baseline (Appendix Table A1 shows cright-high at $\delta=4$ or $6$ recovering to $-0.75$, $0.00$, $+0.23$ on PubMed).
\item hard (disagreement pool) responds much more weakly. $V_{\mathrm{near}}$ is $-0.55$ (CI $[-1.11,+0.01]$), $-0.04$ ($[-1.04,+0.96]$), and $-0.62$ pp ($[-1.19,-0.04]$); median $\delta^*$ is near zero ($0.5$, $-0.375$, $0.5$). Its far-region contrasts are mixed in sign: $P_+$ is near zero on PubMed ($-0.01$) and CiteSeer ($-0.19$) and positive on Cora ($+0.95$, CI $[+0.59,+1.31]$, indicating preference of near over far positive margins on Cora), while $P_-$ is positive on PubMed ($+3.12$, CI $[+2.24,+4.00]$) and CiteSeer ($+0.72$, CI $[+0.18,+1.26]$) and not significant on Cora ($+0.56$). Overall, hard's response is smaller and less consistent across datasets than the large opposing shifts between cwrong-Top2 and cright.
\end{itemize}

The pre-specified interaction contrasts in Table 13 quantify these differences formally. $I_{\mathrm{high}}$ ($+11.17$, $+3.85$, $+4.78$ pp), $I_{\mathrm{low}}$ ($+7.33$, $+2.83$, $+3.90$ pp), and $I_{\mathrm{true}}$ ($+11.01$, $+2.28$, $+2.81$ pp) are all positive with Holm-adjusted $p$-values $<0.0001$ on all three datasets. For $I_{\mathrm{hard}}$—which belongs to the pre-specified Holm family on all three datasets—we find a significant positive interaction on PubMed ($+1.77$, Holm $p=0.0093$) and CiteSeer ($+2.15$, Holm $p=0.0005$), but not on Cora ($+0.34$, CI $[-0.13,+0.82]$, Holm $p=0.1315$). We therefore do not claim that hard-vs-cwrong-Top2 margin response heterogeneity is established across all datasets: it is established on PubMed and CiteSeer and unresolved on Cora.

The central conclusion of RQ3 is that there is no single target-margin knob $\delta$ that simultaneously helps all difficult or consensus groups. A global smoothing rule that pulls high-consensus margins toward zero (or toward any global Top-2 class) will inevitably attack the margins of the large cright majority.

\FloatBarrier
\begingroup
\footnotesize
\setlength{\tabcolsep}{3.5pt}
\begin{longtable}{ >{\raggedright\arraybackslash}p{5.4cm} >{\centering\arraybackslash}p{3.25cm} >{\centering\arraybackslash}p{3.25cm} >{\centering\arraybackslash}p{3.25cm} }
\caption{Group-matched target-margin scan ($n=8$ seeds 700--707). Within each seed all groups receive equal-size budgets (capped by group support; $hard$ auxiliary when scarce), stratified by predicted class $A$ and $(A,B_{\mathrm{base}})$ pairs. $cright$-high/low split at the median source confidence among $cright$ (so $cright$-high means high source confidence, not high $p_B$). $V_{\mathrm{near}}$ is mean paired gain over $None$ for $\delta\in\{-0.5,0,0.5\}$; $P_+$ ($P_-$) is $V_{\mathrm{near}}$ minus mean gain at $\delta\in\{1,2\}$ ($\{-1,-2\}$). Panel D reports gains relative to $None$; Figure 6 plots the same responses shifted by the $None-\delta=0$ constant so that $\delta=0$ is zero.}
\label{tab:group_margin} \\
\toprule
Metric / condition & PubMed & Cora & CiteSeer \\
\midrule
\endfirsthead
\multicolumn{4}{@{}l}{\footnotesize\emph{(Continued)}} \\
\toprule
Metric / condition & PubMed & Cora & CiteSeer \\
\midrule
\endhead
\bottomrule
\endlastfoot
\multicolumn{4}{@{}l}{\emph{Panel A: group sizes and equalized budget}} \\*
Raw size — cwrong-Top2 & 58.5 [49,69] & 32.1 [27,35] & 31.6 [29,35] \\
Raw size — cright-high & 181.1 [167,189] & 165.6 [160,170] & 126.8 [118,134] \\
Raw size — cright-low & 181.4 [167,189] & 166.1 [161,171] & 127.4 [118,135] \\
Raw size — hard & 65.2 [39,105] & 114.4 [105,122] & 180.8 [165,206] \\
Equalized per-seed budget (mean for cwrong-Top2) & 50.00 [39,58] & 32.12 [27,35] & 31.62 [29,35] \\
\multicolumn{4}{@{}l}{\emph{Panel B: preference indices (pp [95\% CI] relative to None)}} \\*
$V_{\mathrm{near}}$ — cwrong-Top2 & +0.96 [+0.55, +1.37] & +0.51 [-0.28, +1.31] & +1.13 [+0.49, +1.77] \\
$V_{\mathrm{near}}$ — cright-high & -15.28 [-17.61, -12.95] & -3.58 [-4.71, -2.46] & -3.92 [-4.73, -3.11] \\
$V_{\mathrm{near}}$ — cright-low & -5.49 [-6.46, -4.52] & -2.41 [-3.65, -1.17] & -1.72 [-2.57, -0.87] \\
$V_{\mathrm{near}}$ — hard & -0.55 [-1.11, +0.01] & -0.04 [-1.04, +0.96] & -0.62 [-1.19, -0.04] \\
$P_+$ — cwrong-Top2 & +1.76 [+0.92, +2.59] & +1.29 [+0.94, +1.65] & +1.96 [+1.48, +2.44] \\
$P_+$ — cright-high & -9.41 [-10.85, -7.97] & -2.56 [-3.13, -1.98] & -2.82 [-3.55, -2.08] \\
$P_+$ — cright-low & -5.57 [-6.64, -4.49] & -1.54 [-2.08, -0.99] & -1.94 [-2.53, -1.35] \\
$P_+$ — hard & -0.01 [-1.18, +1.15] & +0.95 [+0.59, +1.31] & -0.19 [-0.71, +0.34] \\
$P_-$ — cwrong-Top2 & +1.60 [+0.99, +2.20] & -0.28 [-0.49, -0.07] & -0.01 [-0.55, +0.54] \\
$P_-$ — cright-high & +11.87 [+10.65, +13.10] & +2.89 [+2.23, +3.54] & +4.78 [+3.87, +5.68] \\
$P_-$ — cright-low & +10.66 [+9.41, +11.91] & +2.83 [+1.83, +3.82] & +3.89 [+3.23, +4.54] \\
$P_-$ — hard & +3.12 [+2.24, +4.00] & +0.56 [-0.03, +1.14] & +0.72 [+0.18, +1.26] \\
\multicolumn{4}{@{}l}{\emph{Panel C: per-seed best $\delta$ distribution (ties at median)}} \\*
Median best $\delta$ — cwrong-Top2 & 0.25 & -1 & -0.625 \\
Seeds with $|\delta^*|\le 1$ — cwrong-Top2 & 8 / 8 & 8 / 8 & 8 / 8 \\
Seeds with $\delta^*>1$ — cwrong-Top2 & 0 / 8 & 0 / 8 & 0 / 8 \\
Median best $\delta$ — cright-high & 6 & 4 & 4 \\
Seeds with $|\delta^*|\le 1$ — cright-high & 0 / 8 & 0 / 8 & 0 / 8 \\
Seeds with $\delta^*>1$ — cright-high & 8 / 8 & 8 / 8 & 8 / 8 \\
Median best $\delta$ — cright-low & 4 & 4 & 4 \\
Seeds with $|\delta^*|\le 1$ — cright-low & 0 / 8 & 2 / 8 & 0 / 8 \\
Seeds with $\delta^*>1$ — cright-low & 8 / 8 & 8 / 8 & 8 / 8 \\
Median best $\delta$ — hard & 0.5 & -0.375 & 0.5 \\
Seeds with $|\delta^*|\le 1$ — hard & 6 / 8 & 8 / 8 & 7 / 8 \\
Seeds with $\delta^*>1$ — hard & 2 / 8 & 0 / 8 & 1 / 8 \\
\multicolumn{4}{@{}l}{\emph{Panel D: paired $\Delta$ accuracy vs.\ None at selected $\delta$ (pp [95\% CI])}} \\*
cwrong-Top2, $\delta=-2$ & -1.59 [-2.25, -0.92] & +0.54 [-0.23, +1.31] & +0.59 [-0.03, +1.21] \\
cright-high, $\delta=-2$ & -30.45 [-32.80, -28.10] & -7.24 [-8.86, -5.61] & -10.14 [-11.78, -8.50] \\
cright-low, $\delta=-2$ & -19.76 [-21.85, -17.67] & -6.16 [-8.39, -3.94] & -6.70 [-8.32, -5.08] \\
hard, $\delta=-2$ & -4.99 [-6.48, -3.49] & -0.70 [-2.00, +0.60] & -1.76 [-2.33, -1.20] \\
cwrong-Top2, $\delta=0$ & +1.19 [+0.64, +1.73] & +0.64 [-0.08, +1.35] & +1.39 [+0.66, +2.11] \\
cright-high, $\delta=0$ & -15.20 [-17.52, -12.88] & -3.50 [-4.58, -2.42] & -3.64 [-4.59, -2.69] \\
cright-low, $\delta=0$ & -5.13 [-6.05, -4.20] & -2.45 [-3.69, -1.21] & -1.72 [-2.57, -0.88] \\
hard, $\delta=0$ & -0.26 [-0.80, +0.28] & -0.01 [-0.98, +0.95] & -0.63 [-1.15, -0.10] \\
cwrong-Top2, $\delta=0.5$ & +1.16 [+0.56, +1.77] & +0.07 [-0.79, +0.94] & +0.37 [-0.39, +1.14] \\
cright-high, $\delta=0.5$ & -11.26 [-13.30, -9.22] & -2.54 [-3.50, -1.57] & -2.38 [-2.91, -1.84] \\
cright-low, $\delta=0.5$ & -2.54 [-3.14, -1.94] & -1.58 [-2.67, -0.48] & -0.39 [-1.07, +0.29] \\
hard, $\delta=0.5$ & -0.24 [-0.63, +0.16] & +0.04 [-1.07, +1.14] & -0.24 [-1.16, +0.68] \\
cwrong-Top2, $\delta=1$ & +0.49 [-0.51, +1.48] & -0.40 [-1.28, +0.48] & -0.56 [-1.40, +0.27] \\
cright-high, $\delta=1$ & -8.02 [-9.45, -6.60] & -1.66 [-2.47, -0.85] & -1.48 [-2.36, -0.59] \\
cright-low, $\delta=1$ & -0.99 [-1.33, -0.65] & -1.15 [-2.27, -0.03] & -0.04 [-0.77, +0.69] \\
hard, $\delta=1$ & -0.35 [-0.94, +0.24] & -0.58 [-1.66, +0.51] & -0.20 [-1.05, +0.65] \\
cwrong-Top2, $\delta=2$ & -2.09 [-3.34, -0.84] & -1.16 [-2.18, -0.15] & -1.10 [-1.96, -0.24] \\
cright-high, $\delta=2$ & -3.71 [-4.38, -3.04] & -0.39 [-0.94, +0.16] & -0.72 [-1.40, -0.05] \\
cright-low, $\delta=2$ & +1.15 [+0.50, +1.80] & -0.60 [-1.46, +0.26] & +0.47 [-0.14, +1.09] \\
hard, $\delta=2$ & -0.72 [-1.90, +0.45] & -1.40 [-2.48, -0.32] & -0.66 [-1.66, +0.34] \\
cwrong-Top2, $\delta=4$ & -6.49 [-8.48, -4.49] & -2.56 [-3.60, -1.52] & -2.68 [-3.57, -1.78] \\
cright-high, $\delta=4$ & -0.75 [-1.25, -0.25] & -0.00 [-0.60, +0.60] & +0.50 [-0.13, +1.13] \\
cright-low, $\delta=4$ & +2.09 [+1.30, +2.88] & -0.38 [-0.99, +0.24] & +1.11 [+0.46, +1.76] \\
hard, $\delta=4$ & -3.21 [-5.36, -1.07] & -2.60 [-3.70, -1.50] & -2.39 [-4.19, -0.58] \\
\end{longtable}
\vspace{-2pt}{\footnotesize Accuracy-change entries are paired mean differences in percentage points (pp) with 95\% Student-t confidence intervals across seeds.\par}
\endgroup
\FloatBarrier

\FloatBarrier
\begin{table}[H]
\centering
\small
\setlength{\tabcolsep}{4pt}
\caption{Group-by-region interaction contrasts from the group-matched margin scan ($n=8$ seeds). Let $R_g(\delta)=\mathrm{Acc}_{g,\delta}-\mathrm{Acc}_{None}$ and define $\mathrm{near}_g$, $\mathrm{pos}_g$, $\mathrm{neg}_g$ as mean $R_g$ over $\delta\in\{-0.5,0,0.5\}$, $\{1,2\}$ and $\{-1,-2\}$. Then $I_{\mathrm{high}}=(\mathrm{near}-\mathrm{pos})_{\mathrm{cwrong\text{-}Top2}}-(\mathrm{near}-\mathrm{pos})_{\mathrm{cright\text{-}high}}$, analogously $I_{\mathrm{low}}$ for $cright$-low and $I_{\mathrm{hard}}$ for $hard$, and $I_{\mathrm{true}}=(\mathrm{near}-\mathrm{neg})_{\mathrm{cwrong\text{-}Top2}}-(\mathrm{near}-\mathrm{pos})_{\mathrm{cright\text{-}high}}$. $p_{\mathrm{Holm}}$ adjusts the four interactions jointly.}
\label{tab:group_interactions}
\begin{tabular}{>{\raggedright\arraybackslash}p{5.4cm} >{\centering\arraybackslash}p{3.2cm} >{\centering\arraybackslash}p{3.2cm} >{\centering\arraybackslash}p{3.2cm}}
\toprule
Metric / condition & PubMed & Cora & CiteSeer \\
\midrule
\multicolumn{4}{@{}l}{\emph{Panel A: interaction magnitude (mean [95\% CI], pp)}} \\*
$I_{\mathrm{high}}$ & +11.17 [+9.59, +12.75] & +3.85 [+3.26, +4.44] & +4.78 [+3.85, +5.70] \\
$I_{\mathrm{low}}$ & +7.33 [+6.33, +8.32] & +2.83 [+2.38, +3.28] & +3.90 [+3.02, +4.78] \\
$I_{\mathrm{hard}}$ & +1.77 [+0.59, +2.95] & +0.34 [-0.13, +0.82] & +2.15 [+1.31, +2.98] \\
$I_{\mathrm{true}}$ & +11.01 [+9.41, +12.61] & +2.28 [+1.76, +2.79] & +2.81 [+2.08, +3.53] \\
\multicolumn{4}{@{}l}{\emph{Panel B: Holm-adjusted p-values and confirmatory status}} \\*
Holm $p$ for $I_{\mathrm{high}}$ & <0.0001 & <0.0001 & <0.0001 \\
Holm $p$ for $I_{\mathrm{low}}$ & <0.0001 & <0.0001 & <0.0001 \\
Holm $p$ for $I_{\mathrm{hard}}$ & 0.0093 & 0.1315 & 0.0005 \\
Holm $p$ for $I_{\mathrm{true}}$ & <0.0001 & <0.0001 & <0.0001 \\
Included in pre-specified confirmatory family of $I_{\mathrm{hard}}$ & Yes & Yes & Yes \\
\bottomrule
\end{tabular}
\par\vspace{3pt}{\footnotesize Holm-adjusted p-values below 0.05 support an interaction after family-wise error control.}
\end{table}
\FloatBarrier

\subsection{RQ4: Label-Free Deployment Bridges and Negative Results}

Having established oracle structure, we test whether label-free strategies can realize part of it in practice. We report three negative or inconclusive deployment families explicitly, including non-significant gains and cross-dataset inconsistencies.

\subsubsection{Score-based filtering and soft weighting on $S_1$}

Table 14 reports the label-free deployment probes on $S_1$ (8 seeds, 500-epoch joint training, pool-agreement checkpoint selection). Reference levels are Base (train-only) $77.03\%$, $79.61\%$, $66.69\%$ and Original DiPat $79.65\%$, $81.76\%$, $70.04\%$. Removing the $10\%$ of nodes with highest learning-probe destruction score (probe removal 10\%) changes accuracy relative to Original DiPat by $+0.01$ ($[-0.33,+0.36]$), $-0.25$ ($[-0.75,+0.25]$), and $+0.25$ pp ($[-0.30,+0.80]$). Against the matched random removal baseline at the same budget (Table 14 Panel C), the differences are $-0.00$ ($[-0.24,+0.24]$), $-0.16$ ($[-0.51,+0.18]$), and $+0.46$ pp ($[-0.09,+1.02]$)—every confidence interval crosses zero. Removing $5\%$ or $20\%$ by probe score likewise fails to produce a consistent positive effect ($20\%$ removal is slightly negative on Cora at $-0.65$ pp with CI $[-1.30,-0.00]$ relative to DiPat).

Soft weighting based on probe ranks ($\beta=0.75$) changes accuracy relative to DiPat by $+0.28$, $-0.31$, and $+0.01$ pp, and relative to permuted weights by $+0.37$ ($[-0.14,+0.89]$), $-0.31$ ($[-0.74,+0.11]$), and $-0.15$ pp ($[-0.53,+0.23]$)—again statistically indistinguishable from random weight permutation on every dataset. By contrast, oracle cwrong removal beats random removal by wide margins even at the $10\%$ budget ($+1.46$, $+1.66$, $+0.94$ pp vs.\ random, CIs all above $+0.35$) and $20\%$ budget ($+3.14$, $+2.26$, $+1.03$ pp vs.\ DiPat).

Some static non-oracle heuristics achieve isolated dataset-specific gains relative to random removal: combined static-score removal on CiteSeer ($+0.74$, CI $[+0.19,+1.28]$ vs.\ random; $+0.52$ vs.\ DiPat) and gradient-norm removal on Cora ($+0.99$, CI $[+0.55,+1.43]$ vs.\ random; $+0.90$ vs.\ DiPat). Neither generalizes across the other datasets with confidence intervals clear of zero, and confidence-only removal never beats random removal significantly. Thus the deployment bottleneck is real: oracle removal of cwrong is worth $1$–$3$ pp, yet our current label-free probe and static scores do not identify the valuable removal set better than chance.

\FloatBarrier
\begin{table}[H]
\centering
\small
\setlength{\tabcolsep}{4pt}
\caption{Label-free deployment filtering and soft-weighting probes on $S_1$ ($n=8$ seeds 700--707). Models train from scratch for 500 epochs on $L\cup S_1$ with pseudo-label $A$ on $S_1$. Removal conditions discard the stated fraction of $S_1$; soft-weight conditions map probe-score ranks to weights $w_i \propto 1-\beta r_i$ with $\beta=0.75$, normalized so pseudo-label weight mass equals $|S_1|$. Checkpoints are selected by agreement with $A$ on the training pool (no validation ground truth). Panel B contrasts each condition with Original DiPat; Panel C with budget-matched random removal (or randomly permuted weights).}
\label{tab:deployment_probes}
\begin{tabular}{>{\raggedright\arraybackslash}p{5.4cm} >{\centering\arraybackslash}p{3.2cm} >{\centering\arraybackslash}p{3.2cm} >{\centering\arraybackslash}p{3.2cm}}
\toprule
Metric / condition & PubMed & Cora & CiteSeer \\
\midrule
\multicolumn{4}{@{}l}{\emph{Panel A: reference accuracy levels (\%, mean $\pm$ SD)}} \\*
Base (train-only) & 77.03 $\pm$ 0.41 & 79.61 $\pm$ 0.85 & 66.69 $\pm$ 1.60 \\
Original DiPat (unmodified $S_1$) & 79.65 $\pm$ 0.50 & 81.76 $\pm$ 0.89 & 70.04 $\pm$ 1.52 \\
\multicolumn{4}{@{}l}{\emph{Panel B: paired $\Delta$ accuracy vs.\ Original DiPat (pp [95\% CI])}} \\*
Random removal 10\% & +0.01 [-0.16, +0.19] & -0.09 [-0.44, +0.27] & -0.21 [-0.57, +0.14] \\
Confidence removal 10\% & +0.18 [-0.40, +0.75] & +0.36 [-0.09, +0.81] & -0.01 [-0.50, +0.48] \\
Combined static-score removal 10\% & -0.16 [-0.51, +0.18] & +0.19 [-0.14, +0.51] & +0.52 [+0.06, +0.99] \\
Gradient-norm removal 10\% & -0.21 [-1.00, +0.58] & +0.90 [+0.44, +1.36] & +0.33 [-0.20, +0.85] \\
Learning-probe removal 5\% & -0.12 [-0.44, +0.19] & -0.23 [-0.74, +0.29] & +0.21 [-0.26, +0.68] \\
Learning-probe removal 10\% & +0.01 [-0.33, +0.36] & -0.25 [-0.75, +0.25] & +0.25 [-0.30, +0.80] \\
Learning-probe removal 20\% & -0.07 [-0.49, +0.34] & -0.65 [-1.30, -0.00] & -0.14 [-0.87, +0.60] \\
Oracle $\mathrm{cwrong}$ removal 10\% & +1.48 [+0.99, +1.96] & +1.57 [+1.10, +2.05] & +0.72 [+0.22, +1.23] \\
Oracle $\mathrm{cwrong}$ removal 20\% & \best{+3.14 [+2.81, +3.46]} & \best{+2.26 [+1.79, +2.74]} & \best{+1.03 [+0.67, +1.38]} \\
Probe soft weights ($\beta=0.75$) & +0.28 [-0.09, +0.64] & -0.31 [-0.80, +0.17] & +0.01 [-0.56, +0.59] \\
Permuted probe weights & -0.10 [-0.54, +0.34] & -0.00 [-0.21, +0.21] & +0.16 [-0.09, +0.41] \\
\multicolumn{4}{@{}l}{\emph{Panel C: paired $\Delta$ accuracy vs.\ matched random baseline (pp [95\% CI])}} \\*
Confidence removal minus random 10\% & +0.16 [-0.44, +0.76] & +0.45 [-0.03, +0.93] & +0.20 [-0.26, +0.66] \\
Combined removal minus random 10\% & -0.17 [-0.43, +0.08] & +0.28 [-0.13, +0.68] & +0.74 [+0.19, +1.28] \\
Gradient removal minus random 10\% & -0.23 [-0.95, +0.50] & +0.99 [+0.55, +1.43] & +0.54 [-0.23, +1.30] \\
Probe removal 10\% minus random 10\% & -0.00 [-0.24, +0.24] & -0.16 [-0.51, +0.18] & +0.46 [-0.09, +1.02] \\
Oracle removal 10\% minus random 10\% & +1.46 [+1.10, +1.82] & +1.66 [+1.33, +2.00] & +0.94 [+0.35, +1.52] \\
Probe soft weights minus permuted weights & +0.37 [-0.14, +0.89] & -0.31 [-0.74, +0.11] & -0.15 [-0.53, +0.23] \\
\bottomrule
\end{tabular}
\par\vspace{3pt}{\footnotesize Bold marks the numerically largest mean among comparable intervention rows of that panel for a dataset; bold does not itself imply statistical significance (95\% confidence intervals are shown relative to the stated reference). Accuracy-change entries are paired mean differences in percentage points (pp) with 95\% Student-t confidence intervals across seeds.}
\end{table}
\FloatBarrier

\subsubsection{Dual Mixed on Top-2 unanimous nodes}

Dual Mixed applies symmetric target mixing without oracle truth by restricting $0.5A+0.5B$ supervision to $S_{12}$ (nodes where all six branch Top-1 labels and all six branch Top-2 labels agree). Table 15 and Figure~\ref{fig:fig6_deployment_and_flips}a present the two-seed pilot ($700$–$701$).

The mean paired change relative to Original DiPat is negative on every dataset: $-6.70 \pm 1.98$ pp on PubMed (per-seed $-8.10$, $-5.30$), $-2.00 \pm 1.56$ pp on Cora ($-0.90$, $-3.10$), and $-1.50 \pm 2.83$ pp on CiteSeer ($-3.50$, $+0.50$). Because $n=2$, Student-t $95\%$ intervals have one degree of freedom and are extremely wide ($[-24.49, 11.09]$, $[-15.98, 11.98]$, $[-26.91, 23.91]$), so none excludes zero. We therefore describe Dual Mixed as strong negative evidence in magnitude with low statistical power, not as a statistically confirmed effect at $\alpha=0.05$ under a paired $t$ test.

The post-training dynamics on $S_{12}$ help explain why accuracy degrades (Table 15 Panel D). Original DiPat concentrates belief on $A$ within $S_{12}$: mean $p_A$ rises to $0.912$, $0.977$, and $0.995$, and mean $|m|$ reaches $3.344$, $6.227$, and $7.602$. Dual Mixed flattens these margins to mean $|m|$ of $0.402$, $1.375$, and $0.764$, with $p_A$ dropping to $0.527$, $0.692$, and $0.583$ and $p_B$ rising to $0.376$, $0.226$, and $0.342$. Crucially, $S_{12}$ is not dominated by cwrong: Panel C shows that $73.84\%$, $79.21\%$, and $84.53\%$ of $S_{12}$ nodes are cright, and only $13.20\%$, $14.85\%$, and $18.02\%$ are cwrong-hit. On PubMed, $S_{12}$ covers $88.65\%$ of $S_1$. Pushing a pair toward balance on a pool that is four-fifths correct consensus labels therefore erases correct margins on a large majority of supervised nodes—exactly the mechanism predicted by the group-matched scan for applying near-zero margins to $\mathrm{cright}$ (Section 5.4), where cright nodes prefer large positive $\delta$. Cross-entropy moves in mixed directions across datasets (mean change DM minus Orig: $+0.1877$, $-0.0186$, $-0.2856$ nats), confirming that even proxy-loss movement does not align with accuracy when decision margins of the correct majority are compressed.

\FloatBarrier
\begin{table}[H]
\centering
\small
\setlength{\tabcolsep}{4pt}
\caption{Dual-consistency Mixed deployment experiment (only $n=2$ seeds, 700--701; exploratory, very low statistical power). $S_{12}$ is the set of candidate nodes where all six sources agree on Top1 and on Top2. Both arms train from scratch for 500 epochs on $L\cup S_1$; Original DiPat applies $NLL(A)$ to all pseudo-label nodes, whereas Dual Mixed applies $0.5\,NLL(A)+0.5\,NLL(B)$ on $S_{12}$. With $n=2$ there is 1 degree of freedom for the $t$-interval, giving very wide intervals; per-seed differences are listed and no blanket significance claim is made.}
\label{tab:dual_mixed}
\begin{tabular}{>{\raggedright\arraybackslash}p{5.4cm} >{\centering\arraybackslash}p{3.2cm} >{\centering\arraybackslash}p{3.2cm} >{\centering\arraybackslash}p{3.2cm}}
\toprule
Metric / condition & PubMed & Cora & CiteSeer \\
\midrule
\multicolumn{4}{@{}l}{\emph{Panel A: test accuracy and paired change}} \\*
Original DiPat test accuracy (\%) & 79.40 $\pm$ 0.28 & 81.30 $\pm$ 0.71 & 69.65 $\pm$ 1.91 \\
Dual Mixed test accuracy (\%) & 72.70 $\pm$ 2.26 & 79.30 $\pm$ 2.26 & 68.15 $\pm$ 0.92 \\
Per-seed $\Delta$ (DM minus Orig, seeds 700 and 701, pp) & -8.10, -5.30 & -0.90, -3.10 & -3.50, +0.50 \\
Mean $\Delta$ $\pm$ SD (pp) & -6.70 $\pm$ 1.98 & -2.00 $\pm$ 1.56 & -1.50 $\pm$ 2.83 \\
95\% CI of mean $\Delta$ (df = 1) & [-24.49, 11.09] & [-15.98, 11.98] & [-26.91, 23.91] \\
\multicolumn{4}{@{}l}{\emph{Panel B: test cross-entropy change (nats)}} \\*
Mean CE change (DM minus Orig) & +0.1877 & -0.0186 & -0.2856 \\
Per-seed CE change (seeds 700, 701) & +0.1862, +0.1891 & -0.0627, +0.0255 & -0.1247, -0.4464 \\
\multicolumn{4}{@{}l}{\emph{Panel C: coverage and composition of $S_{12}$}} \\*
Coverage $|S_{12}|/|S_1|$ (\%) & 88.65 & 25.86 & 25.75 \\
cright share of $S_{12}$ (\%) & 84.53 & 79.21 & 73.84 \\
cwrong-hit share of $S_{12}$ (\%) & 13.20 & 14.85 & 18.02 \\
cwrong-miss share of $S_{12}$ (\%) & 2.27 & 5.94 & 8.14 \\
\multicolumn{4}{@{}l}{\emph{Panel D: behavior on $S_{12}$ after training}} \\*
Original DiPat: mean $p_A$ / $p_B$ on $S_{12}$ & 0.912 / 0.069 & 0.977 / 0.014 & 0.995 / 0.004 \\
Original DiPat: mean $|m|$ on $S_{12}$ & 3.344 & 6.227 & 7.602 \\
Dual Mixed: mean $p_A$ / $p_B$ on $S_{12}$ & 0.527 / 0.376 & 0.692 / 0.226 & 0.583 / 0.342 \\
Dual Mixed: mean $|m|$ on $S_{12}$ & 0.402 & 1.375 & 0.764 \\
Random-initialized student (epoch 0): mean $p_A$ on $S_{12}$ & 0.251 & 0.126 & 0.141 \\
\bottomrule
\end{tabular}
\par\vspace{3pt}{\footnotesize $S_{12}$ composition shares are relative to $|S_{12}|$ (cwrong-hit = cwrong whose common Top-2 equals ground truth). Behavior values are means on $S_{12}$ after training over the 2 seeds.}
\end{table}
\FloatBarrier

\subsubsection{Selective Top-2 margin-2 adjustment and the 12-run offline flip statistics}

The second Top-2-based deployment strategy leaves hard group labels aside and applies a geometric target $\delta=2$ on a label-free candidate set $S$ of nodes with the highest source-aggregated $p_{B_{\mathrm{agg}}}$ (top $10\%$ of $S_1$). Table 16 (seeds $700$–$703$, 4 seeds per dataset) compares it against Original DiPat from identical initial weights.

\begin{figure}[!htbp]
\centering
\includegraphics[width=\textwidth]{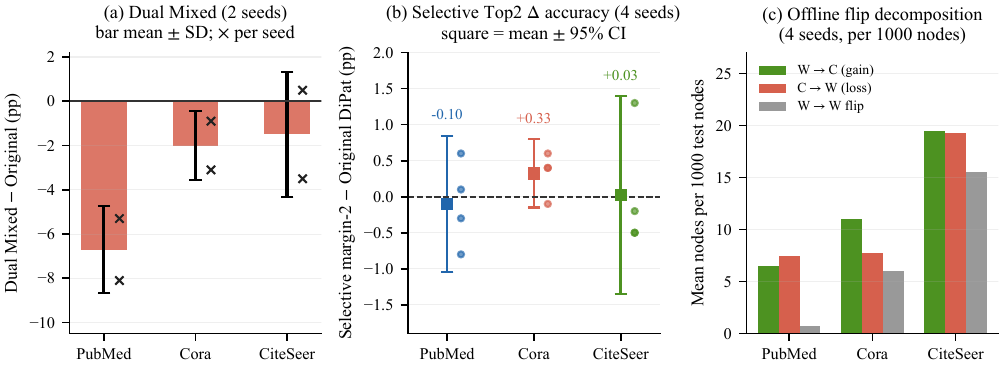}
\caption{Label-free deployment results and offline flip attribution. (a) Dual Mixed minus Original DiPat test accuracy on two seeds (bars show mean $\pm$ SD across two seeds; $\times$ markers show individual seeds). (b) Selective Top-2 margin-2 minus Original DiPat accuracy on four seeds (squares show mean $\pm$ $95\%$ CI, dots show individual seeds). All intervals in (b) cross zero; Dual Mixed intervals in (a), based on $n=2$, are very wide (Table 15). (c) Mean offline flip counts per 1000 test nodes: wrong-to-correct (WC), correct-to-wrong (CW), and wrong-to-wrong with argmax change (WW-Flip). WC and CW largely cancel.}
\label{fig:fig6_deployment_and_flips}
\end{figure}

Panel A shows no significant accuracy gain on any dataset: paired mean changes are $-0.10$ pp (CI $[-1.05,+0.85]$) on PubMed, $+0.33$ pp ($[-0.15,+0.80]$) on Cora, and $+0.03$ pp ($[-1.35,+1.40]$) on CiteSeer. Per-seed differences are small and mixed in sign (Table 16 Panel A and Figure~\ref{fig:fig6_deployment_and_flips}b).

Panel B shows that the intervention did change internal geometry on $S$, but not uniformly in a way that helps argmax accuracy. At the shared initial checkpoint, mean signed margin on $S$ is close to zero ($0.000 \pm 0.004$, $-0.007$, $-0.008$), as expected when $S$ is selected for high $p_B$ (nearly tied with $p_A$). Original DiPat training pushes margins strongly positive ($m=1.713, 4.160, 6.827$, with $29.7\%, 93.5\%, 98.5\%$ of $S$ reaching $m>2$). Selective margin-2 pulls margins back down ($m=1.387, 2.144, 2.058$) and reduces the share with $m>2$ ($11.9\%, 59.1\%, 52.0\%$). On Cora and CiteSeer, the mean residual $|m-2|$ shrinks substantially ($2.211\to0.550$ and $4.853\to0.717$), yet on PubMed it increases slightly from $0.628$ to $0.686$ and final mean $m$ drops further away from $2$ ($1.713\to1.387$) because the margin distribution narrows around a mean below the target. Pair mass $p_A+p_B$ on $S$ is also slightly lower under margin-2 than Original DiPat ($0.969$ vs.\ $0.956$, $0.979$ vs.\ $0.923$, $0.998$ vs.\ $0.935$).

Why does margin reshaping fail to raise net accuracy? Panels C and D decompose predictions and cross-entropy on the 12 paired runs, and Panel E characterizes $S$:

\begin{itemize}
\item Flip cancellation. On average per 1000 test nodes, wrong-to-correct gains (WC) and correct-to-wrong losses (CW) are $6.50$ vs.\ $7.50$ on PubMed, $11.00$ vs.\ $7.75$ on Cora, and $19.50$ vs.\ $19.25$ on CiteSeer. Net accuracy changes amount to $-1.00$, $+3.25$, and $+0.25$ nodes per 1000. Using summed counts across the four seeds per dataset, the pooled flip cancellation rate $2\min(N_{\mathrm{WC}},N_{\mathrm{CW}})/(N_{\mathrm{WC}}+N_{\mathrm{CW}})$ is $92.86\%$, $82.67\%$, and $99.35\%$ (the per-seed mean of that ratio, shown separately in Table 16 to avoid mixing definitions, is $67.09\%$, $79.43\%$, and $84.81\%$). Total test flip rates are small ($1.475\%$, $2.475\%$, $5.425\%$), and most wrong-to-wrong predictions keep their argmax (WW-Same: $196.00$, $168.25$, $265.50$ nodes per 1000).
\item Cross-entropy improves mainly without crossing decision boundaries. Mean test CE reduction (Original minus margin-2) is $+0.00120$ nats on PubMed (CI $[-0.01015,+0.01256]$, crossing zero), $+0.03519$ on Cora ($[+0.00708,+0.06329]$), and $+0.16764$ on CiteSeer ($[+0.01192,+0.32336]$). Decomposing these totals by flip class (Table 16 Panel D) shows that the contribution from WW-Same—nodes that were wrong before and are still wrong with the exact same predicted class—is $+0.0091$, $+0.0451$, and $+0.1694$ nats per test node. That single class accounts for $101.0\%$ of total net CE reduction on CiteSeer and $128.2\%$ on Cora (offsetting small negative net contributions from CC nodes, $-0.0127$ and $-0.0132$ nats, where already-correct predictions lose confidence). Correct-to-wrong and wrong-to-correct CE effects nearly cancel ($+0.0047$ vs.\ $-0.0033$ on Cora; $+0.0156$ vs.\ $-0.0130$ on CiteSeer).
\item Intervention set $S$ is still mostly cright, not the Top-2 mismatch. Panel E shows that $69.25\%$, $54.52\%$, and $59.48\%$ of $S$ are cright, while cwrong nodes whose $B_{\mathrm{agg}}$ equals the true label comprise only $28.95\%$, $33.76\%$, and $26.05\%$. Because $S$ was selected by high $p_{B_{\mathrm{agg}}}$—not by likelihood of being cwrong—it preferentially includes correct-consensus nodes whose $p_B$ is non-trivial. Applying $\mathrm{Margin}_2$ to pull these mostly-cright nodes down from large positive margins toward $2$ again targets the wrong geometry for the cright majority, paralleling the group-matched scan. Importantly, this failure cannot be blamed on Top-2 operator disagreement: on $S$, $B_{\mathrm{agg}}$ and $B_{\mathrm{vote}}$ agree on $99.40\%$, $93.03\%$, and $93.78\%$ of nodes (Panel E), far higher than the $59.69\%$–$60.03\%$ agreement on $S_1$ overall.
\end{itemize}

Together with Dual Mixed, this negative result sharpens our central point. Even when a label-free intervention shifts pairwise margins in the intended direction on part of the pool (reducing Cora and CiteSeer test cross-entropy and residuals $|m-2|$ on $S$), held-out accuracy remains governed by which groups receive the intervention and whether their decision boundaries cross. These negative findings bound the specific deployment rules tested here: reducing proxy cross-entropy or pulling margins toward a fixed target does not by itself yield reliable accuracy gains.

\FloatBarrier
\begingroup
\footnotesize
\setlength{\tabcolsep}{3.5pt}
\begin{longtable}{ >{\raggedright\arraybackslash}p{5.4cm} >{\centering\arraybackslash}p{3.25cm} >{\centering\arraybackslash}p{3.25cm} >{\centering\arraybackslash}p{3.25cm} }
\caption{Selective Top2 margin intervention (label-free deployment, seeds 700--703, $n=4$ per dataset; 12 paired dataset-seed runs in total). $S$ is the subset of $S_1$ with the highest 10\% source-aggregated $p_{B_{\mathrm{agg}}}$ ($|S|=\lfloor 0.1\,|S_1|+0.5\rfloor$). Original DiPat minimizes the mean of $NLL(A)$ over the pool; Margin-2 replaces the loss term on $S$ with $\mathrm{Margin}_{\delta=2}(m)$ (same pool mean, coefficient 1). Panel C's flip classes and Panel D's CE contributions are computed offline from saved test logits (Original DiPat $\rightarrow$ Margin-2), verified to reproduce recorded test accuracy and CE to $<10^{-5}$.}
\label{tab:margin2_flips} \\
\toprule
Metric / condition & PubMed & Cora & CiteSeer \\
\midrule
\endfirsthead
\multicolumn{4}{@{}l}{\footnotesize\emph{(Continued)}} \\
\toprule
Metric / condition & PubMed & Cora & CiteSeer \\
\midrule
\endhead
\bottomrule
\endlastfoot
\multicolumn{4}{@{}l}{\emph{Panel A: test accuracy (\%) and paired gain (pp [95\% CI], $n=4$ seeds)}} \\*
Original DiPat accuracy & 79.68 $\pm$ 0.67 & 81.48 $\pm$ 0.81 & 69.95 $\pm$ 1.88 \\
Selective margin-2 accuracy & 79.57 $\pm$ 0.21 & 81.80 $\pm$ 0.71 & 69.98 $\pm$ 1.17 \\
Paired $\Delta$ accuracy [95\% CI] & -0.10 [-1.05, +0.85] & +0.33 [-0.15, +0.80] & +0.03 [-1.35, +1.40] \\
Per-seed $\Delta$ accuracy (pp) & +0.10, -0.30, -0.80, +0.60 & -0.10, +0.40, +0.40, +0.60 & -0.50, +1.30, -0.20, -0.50 \\
\multicolumn{4}{@{}l}{\emph{Panel B: test CE reduction and margin reshaping on $S$}} \\*
Mean test CE reduction (Orig minus M2, nats) [95\% CI] & +0.00120 [-0.01015, +0.01256] & +0.03519 [+0.00708, +0.06329] & +0.16764 [+0.01192, +0.32336] \\
Initial mean signed margin on $S$ (before training) & 0.000 $\pm$ 0.004 & -0.007 $\pm$ 0.017 & -0.008 $\pm$ 0.022 \\
Final signed margin $m=z_A-z_B$ on $S$: Orig & 1.713 $\pm$ 0.107 & 4.160 $\pm$ 0.195 & 6.827 $\pm$ 0.145 \\
Final signed margin $m=z_A-z_B$ on $S$: M2 & 1.387 $\pm$ 0.064 & 2.144 $\pm$ 0.163 & 2.058 $\pm$ 0.181 \\
Final mean $|m-2|$ residual on $S$: Orig / M2 & 0.628 / 0.686 & 2.211 / 0.550 & 4.853 / 0.717 \\
Share of $S$ with $m>2$ after training: Orig / M2 (\%) & 29.7 / 11.9 & 93.5 / 59.1 & 98.5 / 52.0 \\
Final pair mass $p_A+p_B$ on $S$: Orig / M2 & 0.969 / 0.956 & 0.979 / 0.923 & 0.998 / 0.935 \\
\multicolumn{4}{@{}l}{\emph{Panel C: offline prediction-flip attribution (12 paired runs)}} \\*
Correct to Correct (CC) (nodes per 1000) & 789.25 & 807.00 & 680.25 \\
Correct to Wrong (CW) (nodes per 1000) & 7.50 & 7.75 & 19.25 \\
Wrong to Correct (WC) (nodes per 1000) & 6.50 & 11.00 & 19.50 \\
Wrong to Wrong, same argmax (WW-Same) (nodes per 1000) & 196.00 & 168.25 & 265.50 \\
Wrong to Wrong, new argmax (WW-Flip) (nodes per 1000) & 0.75 & 6.00 & 15.50 \\
Net accuracy change WC minus CW (nodes per 1000) & -1.00 & +3.25 & +0.25 \\
Pooled flip cancellation rate (\%) & 92.86 & 82.67 & 99.35 \\
Per-seed mean flip cancellation rate (\%) & 67.09 & 79.43 & 84.81 \\
Total test flip rate (\% of test nodes) & 1.475 & 2.475 & 5.425 \\
\multicolumn{4}{@{}l}{\emph{Panel D: per-class test CE reduction contributions (nats per test node; sum = total CE reduction)}} \\*
CE contribution from WW-Same & +0.0091 & +0.0451 & +0.1694 \\
CE contribution from WC & +0.0009 & +0.0047 & +0.0156 \\
CE contribution from CW & -0.0010 & -0.0033 & -0.0130 \\
CE contribution from CC & -0.0079 & -0.0127 & -0.0132 \\
CE contribution from WW-Flip & +0.0000 & +0.0014 & +0.0089 \\
Sum of 5 contributions (= total CE reduction) & +0.00120 & +0.03519 & +0.16764 \\
\multicolumn{4}{@{}l}{\emph{Panel E: composition of intervention set $S$ and second-class consistency}} \\*
cright share of $S$ (\%) & 69.25 & 54.52 & 59.48 \\
cwrong with $B_{\mathrm{agg}}$ hitting truth, share of $S$ (\%) & 28.95 & 33.76 & 26.05 \\
cwrong with $B_{\mathrm{agg}}$ missing truth, share of $S$ (\%) & 1.80 & 11.72 & 14.47 \\
Agreement $B_{\mathrm{agg}} = B_{\mathrm{vote}}$ on $S$ (\%) & 99.40 & 93.03 & 93.78 \\
\end{longtable}
\vspace{-2pt}{\footnotesize Bold marks the numerically largest mean among comparable intervention rows of that panel for a dataset; bold does not itself imply statistical significance (95\% confidence intervals are shown relative to the stated reference). Accuracy-change entries are paired mean differences in percentage points (pp) with 95\% Student-t confidence intervals across seeds.\par}
\endgroup
\FloatBarrier

\FloatBarrier

\section{Analysis and Discussion}

\subsection{Why Label Reliability and Supervision Value Diverge}

Our results separate three quantities that are often conflated in pseudo-label filtering. The first is label correctness (whether $A_i=y_i$). The second is information content about alternatives (how strongly the model or ensemble points to $B$ when $A\neq y$). The third is incremental generalization value under a specific optimization procedure. Table 17 summarizes the separation empirically at the group level:

\FloatBarrier
\begin{table}[H]
\centering
\footnotesize
\setlength{\tabcolsep}{4pt}
\caption{Qualitative summary of group-level supervision properties established in Tables 3--4 and 8--13 (see referenced tables for quantitative CIs and operator definitions).}
\label{tab:qualitative_summary}
\begin{tabular}{@{}p{2.4cm}p{2.4cm}p{2.9cm}p{3.9cm}p{3.2cm}@{}}
\toprule
Property & cright & cwrong-Top2 & cwrong-miss (rest of cwrong) & hard \\
\midrule
Top-1 pseudo-label $A$ correct & Yes (by definition) & No & No & Disagrees across sources \\
Alternative $B$ carries signal above chance & Usually already primary & High ($B_{\mathrm{base}}$ or $B_{\mathrm{vote}}$ hits $y$) & Low relative to Top-2 hit group & Mixed \\
Oracle value of adding true label on equal budget & Positive (Table 4) & True $B$ negative on random cwrong (Table 8) & Strongly negative as part of cwrong & Dataset-dependent \\
Preference for near-zero pairwise margin & Strongly negative ($I_{\mathrm{high}}, I_{\mathrm{low}}>0$, Table 13) & Positive relative to far positive margin ($P_+>0$, Table 13) & Not isolated separately in scan & Weak and mixed (Table 12) \\
\bottomrule
\end{tabular}
\end{table}
\FloatBarrier

Correctness alone cannot explain this pattern. For cwrong nodes, replacing pseudo-label $A$ with true label $B$ is a \emph{correction} in label space, yet both pure targets lower test accuracy (Table 8). Conversely, a supervision vector $0.5A+0.5B$ that assigns probability mass to the wrong class $A$ improves accuracy on Cora and CiteSeer and improves over both pure targets on every dataset (Table 9). What distinguishes these interventions is how they reshape the margin distribution across groups of nodes that interact through shared graph convolution weights, not whether an individual target label is truthful.

The failure of label-free removal heuristics (Tables 3 and 14) adds an important selection-theoretic constraint. Even an oracle telling us which nodes are cwrong must still choose which nodes to remove; under a fixed removal budget, an imperfect reliability proxy with AUC $\approx 0.61$–$0.65$ removes mostly cright nodes to reach a modest enrichment of cwrong. Removing cright nodes is not cost-free at the margin, because Original DiPat gains roughly $2.4$–$3.4$ pp over train-only supervision on that pool. Therefore the relevant label-free quantity to predict is not "is $A_i$ wrong?" in isolation, but "does including node $i$ under target $A_i$ improve test generalization relative to a specified counterfactual curriculum?" Our results show the two rankings differ sharply: high $p_B$ or high destruction-probe sensitivity does not rank this counterfactual value reliably across all three citation graphs.

\subsection{Pairwise Margin Geometry and Group Composition Explain Both Positive and Negative Outcomes}

The most compact unifying explanation of our positive and negative experiments combines two factors: margin direction and recipient group composition.

From the exact decomposition $\mathrm{Mixed} = \mathrm{Set} + \mathrm{Balance}$ (Section 4.3), pushing pair mass $s$ toward $1$ without constraining the internal ratio $q_A:q_B$ allows the model to sharpen its existing wrong preference. Pushing the margin $m=\log(p_A/p_B)$ toward $\delta\approx 0$ flattens the local pairwise log-odds, reducing overconfidence on $A$. For a random subset of cwrong nodes, whose initial mean margin is strongly positive ($p_A/p_B$ ratios of roughly $4.4$, $7.6$, and $10.7$ at initialization in Table 10), this local flattening acts as a regularizer against overconfident pseudo-label memorization. That it also beats large positive and large negative $\delta$ on cwrong-Top2 in every seed's interior optimum (Table 12) suggests a boundary-centered margin response for this subgroup.

However, the group-matched scan shows that this is a subgroup-specific margin preference, not a universal graph SSL objective. On cright-high, driving $m$ toward zero produces large accuracy drops ($-15.28$ pp average near-boundary change on PubMed, down to $-30.45$ pp at $\delta=-2$). Dual Mixed directly instantiated what happens when one applies $0.5A+0.5B$ indiscriminately on a Top-2 unanimous pool: that pool is $73.8\%$–$84.5\%$ cright, so Dual Mixed compressed $|m|$ on $S_{12}$ from roughly $3.3$–$7.6$ down to $0.4$–$1.4$ and lost accuracy on every dataset (Table 15). Even though the training cross-entropy on $S_{12}$ was deliberately lowered or redistributed by the symmetric targets, test cross-entropy on PubMed rose by $+0.1877$ nats, and test accuracy fell on all datasets.

Selective Top-2 margin-2 failed for the mirror-image reason (Table 16). Its intervention set $S$ was chosen for high aggregated $p_B$ without requiring consensus disagreement; it consequently contained $55\%$–$69\%$ cright nodes. On $S$, margin-2 pulled positive margins down ($m$ mean reduced from $4.16$ to $2.14$ on Cora and $6.83$ to $2.06$ on CiteSeer), which successfully pushed margins toward the target $2$ and lowered overall test cross-entropy on Cora and CiteSeer, yet did not yield statistically reliable accuracy gains. Composition mismatch—applying a single margin prescription designed for a boundary-ambiguous minority to a pool dominated by the consensus-correct majority—thus explains why "sound for cwrong-Top2 in isolation" failed to transfer to label-free pool-level interventions.

\subsection{Cross-Entropy Improvement Is Not Decision-Boundary Improvement}

A recurring observation across our deployment probes is that test cross-entropy and test accuracy can decouple sharply. Table 16 Panel D makes this decoupling quantifiable at the individual-prediction level. On Cora and CiteSeer, selective margin-2 reduces mean test cross-entropy by $+0.035$ and $+0.168$ nats (both $95\%$ CIs above zero), yet $92.9\%$–$99.4\%$ of net directional flips cancel (pooled cancellation) and over $100\%$ of the net cross-entropy reduction comes from the WW-Same class—nodes that remain misclassified under the exact same wrong label.

This behavior is expected under surrogate-margin optimization \cite{bartlett2006convexity}. In a region where many test nodes have non-zero confidence gaps, reducing large margins on correct predictions (CC and some WW-Same reassignments of secondary probability mass toward $A$) or modestly increasing $p_{\hat{y}}$ on wrongly predicted nodes decreases log-loss without crossing the $m=0$ hyperplane. Pairwise losses such as $\mathrm{Set}$, $\mathrm{Balance}$, and $\mathrm{Margin}_\delta$ only depend on $m$ (for fixed class pair $\{A,B\}$) or $s$; they can redistribute probability within $\{A,B\}$ or away from third classes without changing $\arg\max_{c\in[C]} z_{i,c}$ whenever a third class or an unchanged relative order dominates. We observed earlier (Table 5 Panel B) that on Cora and CiteSeer $B_{\mathrm{vote}}$ and $B_{\mathrm{base}}$ differ on over $40\%$ of $S_1$, meaning a third candidate class frequently competes with $A$ and $B$; on test nodes outside $S$ the same multi-class competition further mediates pairwise margin interventions. Flip counting (WC, CW, WW-Flip) therefore provides an essential companion to aggregate accuracy and loss: it reveals \emph{where} boundaries moved and whether movement crossed boundaries at all.

\subsection{Local Manifold Geometry, Manifold Tearing, and the Synthetic Supervision Target Study}

\begin{figure}[!htbp]
\centering
\includegraphics[width=\textwidth]{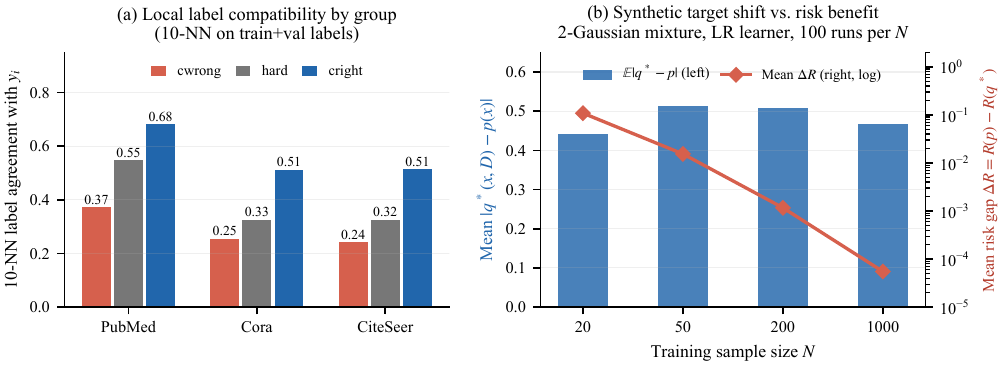}
\caption{Local neighborhood structure and controlled synthetic supervision-target study. (a) Local true-label compatibility: fraction of 10 nearest labeled train/validation neighbors (cosine similarity on L2-normalized features, self excluded) sharing a node's ground-truth label, reported as per-group neighbor-agreement fractions for cwrong, cright, and hard nodes. Cwrong is consistently lowest on all datasets. (b) Synthetic two-Gaussian study with logistic regression: mean deviation of the oracle optimal target $q^*(x,D)$ from the true posterior $p(x)$ (left axis, bars) and the mean excess risk of $p$ relative to $q^*$, $\Delta R = R(p) - R(q^*)$ (right axis, logarithmic scale). While $|q^*-p|$ stays large ($\approx 0.44$–$0.51$), the excess risk of $p$ collapses rapidly as training sample size $N$ grows.}
\label{fig:fig7_local_structure_and_synthetic}
\end{figure}

Interpretive framework. One geometric picture motivated by our observations is manifold tearing around class decision regions. In this view, nodes whose neighborhood support is low or whose local label environment disagrees with the dominant consensus sit at or across a locally folded or torn feature-manifold boundary: small parameter perturbations or concentrated hard supervision on one side of the boundary can propagate through shared GCN weights and disturb decision margins of nearby nodes on the other side. Two experimental observations give this picture concrete motivation without proving it:

\begin{enumerate}
\item Cwrong nodes exhibit much lower local true-label compatibility ($24\%$–$37\%$ same-label 10-NN agreement in feature space, Table 4 Panel D, Figure~\ref{fig:fig7_local_structure_and_synthetic}a) than cright ($51\%$–$68\%$), yet supplying their true labels still harms generalization on average (Table 4). Their label is locally non-representative of surrounding feature geometry.
\item Large geometric margin changes applied on fixed small cwrong subsets or Top-2 subsets cause test losses or accuracy changes far exceeding those seen under soft target-preserving initialization targets (soft targets, Table 8), and cross-entropy gains remain trapped in WW-Same predictions rather than crossing boundaries (Table 16).
\end{enumerate}

Alternative explanations fit the same observations and must be kept open. High loss curvature and simple shared-parameter interference on small continuation budgets can produce negative addition and head-only losses without any non-smooth manifold structure. Memorization of atypical features \cite{arpit2017memorization,toneva2019forgetting} and mis-labeled cluster outliers can explain the positive effect of target smoothing. Multi-class boundary crowding (where a third class $C_{\mathrm{third}}$ rather than $B$ captures probability mass, consistent with the large degradation under $0.5A+0.5C$ and the large WW-Same share) can explain both margin compression and flip cancellation. We do not claim to have proven manifold tearing; it is a hypothesis-generating interpretive framework whose discriminating tests remain open (Section 7).

\FloatBarrier

Controlled evidence that the optimal target need not equal the posterior. To examine the logical independence of label posterior fidelity and optimal supervision target without GNN confounders, we ran a synthetic two-Gaussian classification study using logistic regression (L2 regularization $10^{-4}$ on weights, unpenalized intercept, convex optimization in float64, $N\in\{20,50,200,1000\}$ with $100$ training samples per size, master seed 20261229). For each training realization and a fixed query point $x$ on a grid of nine $x_1$ locations (and a $21$-point $q\in[0,1]$ grid), we computed the exact Bayes posterior $p(x)$ and the target $q^*(x,D)$ minimizing expected cross-entropy population risk via Gauss–Hermite numerical quadrature (no test-set draws and no model-training evaluation set). Oracle targets were then compared against three reference points: the posterior target $p$, the best single global target $q_{\mathrm{global}}^*$ averaged over the $100$ training sets, and a baseline learner trained only on standard one-hot labels of the sample ($\mathrm{base}$).

Two results are informative together (Figure~\ref{fig:fig7_local_structure_and_synthetic}b):

\begin{itemize}
\item The oracle optimal target is far from the posterior pointwise, and does not converge to it with more samples: mean absolute deviation $\mathbb{E}|q^*-p|$ is $0.441$, $0.515$, $0.509$, and $0.467$ for $N=20, 50, 200, 1000$, and $q^*$ hits an extreme boundary value ($0$ or $1$) in $58.1\%$, $70.1\%$, $86.1\%$, and $93.7\%$ of query-location instances. Furthermore, $q^*$'s deviation correlates negatively with the baseline learner's current prediction error relative to the posterior ($e_{\mathrm{base}} = f_{\mathrm{base}}(x) - p(x)$ vs.\ $e_{\mathrm{target}} = q^* - p(x)$, Pearson correlations roughly $-0.52$ to $-0.86$ across $x_1$ positions and $N$, opposite-sign rates of $88\%$–$99\%$).
\item Yet the risk benefit of this deviation shrinks quickly with $N$: the population risk gap $\Delta R = R(p) - R(q^*)$ falls from $0.1088$ at $N=20$ ($0.0154$ at $N=50$, $0.00117$ at $N=200$, $5.51\times 10^{-5}$ at $N=1000$), with a median excess risk of only $0.0137$ even at $N=20$. At $N=20$, supervising toward $p$ also reduces risk relative to the one-hot-supervised baseline on average ($R(\mathrm{base})-R(p)=+0.111$), while $q^*$ roughly doubles that risk gain on average ($+0.220$).
\end{itemize}

The interpretation of the synthetic study is narrow and precise. Because the population cross-entropy curve along the one-dimensional target axis $q$ is smooth and locally flat near its minimum, many targets far from $p(x)$ yield almost identical expected cross-entropy risk—especially once the sample is moderately large. Within that near-flat valley, the optimal point $q^*$ depends on the learner's current bias $f_{\mathrm{base}}(x)$ and on the local Hessian/geometry of the logit function, compensating learner-specific error rather than reproducing $p(x)$. This provides clean conceptual support for the paper's distinction between \emph{posterior reliability} and \emph{supervision target optimality}. It does not by itself explain why hard labels hurt on real citation graphs (where the flat valley and convex logistic regression dynamics do not hold for non-convex GCN training), nor does it demonstrate manifold tearing.

\section{Limitations}

We group the open limitations by whether they restrict the empirical scope, the deployment conclusions, or the interpretive claims.

\begin{enumerate}
\item Large gap between oracle diagnosis and label-free deployment. Every positive mechanistic result relies on ground-truth labels to identify cwrong or to define target $B$. None of the tested label-free deployment bridges—support-gate removal (Table 3), probe-score removal or soft weighting (Table 14), Dual Mixed (Table 15), or selective Top-2 margin-2 (Table 16)—produced a consistent, statistically confirmed improvement over Original DiPat across datasets. Selective margin-2 mean accuracy deltas are statistically indistinguishable from zero on all three datasets, and probe-based selection is statistically indistinguishable from random selection.
\item Heterogeneous evaluation protocols and ground-truth contact in checkpoint selection. Not all experiments share a training and checkpoint-selection protocol. The group-addition oracle (Table 4) uses both ground-truth labels to select the experimental groups and ground-truth agreement on $L\cup U_{\mathrm{val}}$ for model selection; its baseline is a from-scratch supervised run. By contrast, the continuation probes (Tables 8--13) select groups using labels or source predictions (oracle subsets) but train from a train-only supervised checkpoint and evaluate at the final epoch without reading validation or test labels. Deployment protocols (support-gate removal, probe-based filtering and soft weighting, Dual Mixed, and margin-2) select student checkpoints by pseudo-label agreement on $L\cup S_1$ without touching validation or test labels. However, the DiPat source model itself follows the original DiPat checkpoint-selection rule based on pattern-label accuracy on $L\cup U_{\mathrm{val}}$ (Section 4.1). Consequently, absolute test accuracies are comparable \emph{only within} a protocol family (Table 2), and source-model checkpoint selection is not fully label-free in validation truth. Absolute gains reported in one family (e.g., $+2.91$ pp oracle removal in Table 3) must not be added to or compared directly with baseline levels of another family.
\item Small seed budgets for Top-2 deployment pilots. Dual Mixed was run with $n=2$ seeds (degrees of freedom $=1$ in Student-t intervals). Its large mean drops are supported descriptively by mechanistic post-training margin measurements and by independent evidence on cright margin preference, but its $t$-intervals span zero and cannot establish conventional statistical significance. Selective margin-2 and the offline flip statistics rest on $4$ seeds ($12$ paired dataset–seed runs in the flip analysis); cross-dataset pooling of $12$ runs must not be mistaken for $n=12$ independent replicates of a single population, since four pairs belong to each dataset distribution.
\item Second-class operator ambiguity and $S_{12}$ purity. $B_{\mathrm{vote}}$, $B_{\mathrm{agg}}$, and $B_{\mathrm{base}}$ coincide on most PubMed nodes but disagree on more than $40\%$ of Cora and CiteSeer $S_1$ nodes (Table 5). Results for cwrong-Top2, its $P_+$ preference, and margin-2's intervention set therefore depend on the chosen definition of $B$. Furthermore, $S_{12}$ (six-way Top-1/Top-2 agreement) is not a purer pool on Cora and CiteSeer (Table 1), so Top-2 unanimity is not a reliable consensus-quality gate.
\item Scope of target and margin probes. Label smoothing and mixture proportions were tested on a small fixed grid ($\alpha\in\{0.25,0.5,0.75\}$; focal mass $0.5$; $\lambda=0.5$ for reduced weight). The random third class $C$ in Table 9 was drawn only once per candidate per seed, leaving variance over repeated $C$ draws unestimated. Margin scans use a fixed set of eleven $\delta$ values and report tie-averaged per-seed optima from discrete grid points; they characterize local pairwise response around $\theta_0$, not global curriculum policies or dynamic margin schedules.
\item Restricted architecture and dataset family. All graph experiments use one citation-graph family (Planetoid public splits: 20 labeled nodes per class, $500$ validation and $1000$ test nodes, candidate pool restricted to $U_{\mathrm{val}}$), a single two-layer GCN architecture with narrow hidden width ($86$ for DiPat sources, $32$ for students), and fixed DiPat hyperparameters ($K=6$, specific quotas and temperature-free probability averaging). Whether cwrong's negative true-label addition and the positive near-boundary preference of cwrong-Top2 replicate on larger node-classification benchmarks, heterophilous graphs, other GNN backbones (such as GAT \cite{velickovic2018gat}), or larger label budgets remains untested.
\item Offline flip attribution and CE decomposition are descriptive of one deployment rule. The five-class flip decomposition and five-class cross-entropy contribution analysis are exact accounting identities for the selective margin-2 runs (Table 16). They explain why \emph{that specific rule} fails to cross decision boundaries productively, and should not be read as proving that no Top-2-based margin rule or different target $\delta$ could ever help.
\item Unproven manifold tearing mechanism. Local label incompatibility (Table 4 Panel D), loss decomposition, and group-specific margin response motivate, but do not prove, a non-smooth manifold tearing mechanism. Distinguishing manifold tearing from high local loss curvature, cluster outlier status, or simple multi-class interference requires targeted geometric and counterfactual interventions (e.g., controlled boundary deformation without changing local label densities) that have not yet been conducted. Likewise, the synthetic Gaussian-logistic study establishes the general principle that optimal supervision targets can diverge from posteriors to compensate learner bias, not that GCNs on citation graphs share that flat-valley geometry.
\end{enumerate}

\section{Conclusion}

This paper studied a question that sits at the boundary between pseudo-label reliability and optimization dynamics: why can difficult samples whose consensus pseudo-labels are wrong carry real supervision value, and why can supplying their true labels nonetheless fail or even hurt?

Using six-branch consensus predictions from DiPat and three standard citation graphs, we separated consensus-wrong nodes into those whose alternative class is itself confirmed by a second-class operator and those whose alternative is unconfirmed, and we conducted paired oracle and label-free probes. Four conclusions are supported by the experiments within the stated protocols:

\begin{enumerate}
\item Reliability does not equate to supervision value in either direction. Wrong-consensus nodes contain strong alternative-class information—their vote-based second choice hits the true label at $53.7\%$–$81.2\%$ on average, far above chance—yet adding these nodes with their \emph{true} labels under an equal budget degrades test accuracy by $-1.5$ to $-5.9$ pp relative to supervised baselines across all three datasets. Conversely, an informative label-free removal heuristic that enriches cwrong in its removals still loses to random removal on two datasets because most nodes it removes are consensus-correct. Meanwhile, high Top-2 unanimity ($S_{12}$) is not a purity guarantee on Cora and CiteSeer.
\item The supervision target's pairwise geometry matters more than its literal correctness. On fixed wrong-consensus subsets, hard one-hot targets—whether the consensus wrong label $A$ or the true label $B$—hurt in every seed, whereas $0.5A+0.5B$ reverses the sign on average and outperforms pure targets, smoothing, down-weighting, and mixtures involving an unrelated third class by large, statistically clear paired margins. Exact decomposition into $\mathrm{Set}$ and $\mathrm{Balance}$ shows that the transferable core is primarily adjusting the pairwise log-odds ratio toward balance ($\mathrm{Balance} = \mathrm{Margin}_0$), not simply increasing pair probability mass $p_A+p_B$.
\item Margin preferences are strongly group-dependent. Target-margin scans on equal-budget node groups show that cwrong nodes with a confirmed alternative prefer near-boundary margins ($|\delta|\le 1$ in all tested seeds), whereas high- and low-confidence cright nodes prefer large positive margins and suffer severe degradation near $\delta=0$. Interactions between cwrong-Top2 and cright-high or cright-low are highly significant after Holm correction on all datasets. Difficult disagreement nodes (hard) respond more weakly, with a significant cwrong-Top2 contrast on PubMed and CiteSeer but not on Cora.
\item Label-free bridges remain unsolved, and their negative results are informative. Score-based filtering and soft weighting do not beat matched random controls consistently; Dual Mixed on Top-2 unanimous nodes reduces accuracy on all datasets in a two-seed pilot by compressing margins of a pool that is $74\%$–$85\%$ cright; and selective Top-2 margin-2 adjustment yields statistically indistinguishable accuracy changes across four seeds despite reducing test cross-entropy on two datasets. Offline flip and cross-entropy decomposition show that most cross-entropy gain occurs without changing the predicted class (WW-Same), while directional argument-max flips cancel at $83\%$–$99\%$ pooled rates.
\end{enumerate}

Taken together, the evidence supports viewing pseudo-label filtering and soft-target design as group-conditional decision-boundary interventions rather than as a sorting problem in label-correctness space. Closing the gap between the demonstrated oracle structure and label-free deployment requires new label-free indicators of \emph{supervision-response type}—estimating which nodes can tolerate margin flattening and which must have their margins preserved—rather than better estimates of label correctness alone. Future work should test these group-conditional mechanisms under larger sample budgets, broader graph benchmarks, and targeted measurements of boundary deformation.

\section*{Reproducibility and Data Availability}

All experiments reported in this paper reuse previously completed training runs and offline analyses. Every table and figure is generated programmatically from saved run summaries, per-seed logs, and cached predictions, and all quantitative values can be traced to their original run configurations and seed sets. An accompanying experiment index and per-seed result archive document the exact run directories, configurations, seed lists, and ground-truth access rules underlying each table and figure. Public datasets (PubMed, Cora, and CiteSeer) are used through the standard Planetoid splits \cite{yang2016planetoid,fey2019pyg}. All bibliographic records were verified against publisher or arXiv metadata.

\appendix
\renewcommand{\thetable}{A\arabic{table}}
\setcounter{table}{0}
\section{Complete Curves and Per-Seed Values}

Table A1 reports the complete 11-point margin response relative to None for all four groups in the group-matched scan, and Table A2 lists the complete per-seed paired accuracy differences underlying the main statistical comparisons.

\FloatBarrier
\begingroup
\footnotesize
\setlength{\tabcolsep}{3.5pt}
\begin{longtable}{ >{\raggedright\arraybackslash}p{5.4cm} >{\centering\arraybackslash}p{3.25cm} >{\centering\arraybackslash}p{3.25cm} >{\centering\arraybackslash}p{3.25cm} }
\caption{Complete paired $\Delta$ accuracy relative to None for all four groups and all eleven target margins $\delta$ in the group-matched margin scan ($n=8$ seeds, pp [95\% CI]). Responses relative to $\delta=0$ (as plotted in Figure 6) equal the corresponding row here minus the $\delta=0$ row of the same group and dataset.}
\label{tab:group_margin_full} \\
\toprule
Metric / condition & PubMed & Cora & CiteSeer \\
\midrule
\endfirsthead
\multicolumn{4}{@{}l}{\footnotesize\emph{(Continued)}} \\
\toprule
Metric / condition & PubMed & Cora & CiteSeer \\
\midrule
\endhead
\bottomrule
\endlastfoot
\multicolumn{4}{@{}l}{\emph{Group: cwrong-Top2}} \\*
$\delta=-6$ — cwrong-Top2 & -8.83 [-10.51, -7.14] & -1.31 [-2.36, -0.27] & -2.08 [-3.13, -1.02] \\
$\delta=-4$ — cwrong-Top2 & -5.78 [-7.22, -4.33] & -0.35 [-1.22, +0.52] & -0.68 [-1.45, +0.10] \\
$\delta=-2$ — cwrong-Top2 & -1.59 [-2.25, -0.92] & +0.54 [-0.23, +1.31] & +0.59 [-0.03, +1.21] \\
$\delta=-1$ — cwrong-Top2 & +0.31 [-0.17, +0.80] & +1.05 [+0.29, +1.81] & +1.69 [+1.03, +2.35] \\
$\delta=-0.5$ — cwrong-Top2 & +0.53 [+0.20, +0.85] & +0.82 [-0.04, +1.69] & +1.62 [+1.13, +2.12] \\
$\delta=0$ — cwrong-Top2 & +1.19 [+0.64, +1.73] & +0.64 [-0.08, +1.35] & +1.39 [+0.66, +2.11] \\
$\delta=0.5$ — cwrong-Top2 & +1.16 [+0.56, +1.77] & +0.07 [-0.79, +0.94] & +0.37 [-0.39, +1.14] \\
$\delta=1$ — cwrong-Top2 & +0.49 [-0.51, +1.48] & -0.40 [-1.28, +0.48] & -0.56 [-1.40, +0.27] \\
$\delta=2$ — cwrong-Top2 & -2.09 [-3.34, -0.84] & -1.16 [-2.18, -0.15] & -1.10 [-1.96, -0.24] \\
$\delta=4$ — cwrong-Top2 & -6.49 [-8.48, -4.49] & -2.56 [-3.60, -1.52] & -2.68 [-3.57, -1.78] \\
$\delta=6$ — cwrong-Top2 & -8.85 [-11.00, -6.70] & -4.13 [-5.32, -2.93] & -4.38 [-5.65, -3.10] \\
\multicolumn{4}{@{}l}{\emph{Group: cright-high}} \\*
$\delta=-6$ — cright-high & -42.79 [-44.15, -41.43] & -13.36 [-15.33, -11.40] & -17.35 [-19.57, -15.13] \\
$\delta=-4$ — cright-high & -38.59 [-39.90, -37.27] & -10.51 [-12.34, -8.69] & -14.23 [-16.21, -12.24] \\
$\delta=-2$ — cright-high & -30.45 [-32.80, -28.10] & -7.24 [-8.86, -5.61] & -10.14 [-11.78, -8.50] \\
$\delta=-1$ — cright-high & -23.85 [-26.29, -21.41] & -5.70 [-7.16, -4.24] & -7.25 [-8.67, -5.83] \\
$\delta=-0.5$ — cright-high & -19.37 [-22.09, -16.66] & -4.71 [-6.10, -3.33] & -5.74 [-6.85, -4.63] \\
$\delta=0$ — cright-high & -15.20 [-17.52, -12.88] & -3.50 [-4.58, -2.42] & -3.64 [-4.59, -2.69] \\
$\delta=0.5$ — cright-high & -11.26 [-13.30, -9.22] & -2.54 [-3.50, -1.57] & -2.38 [-2.91, -1.84] \\
$\delta=1$ — cright-high & -8.02 [-9.45, -6.60] & -1.66 [-2.47, -0.85] & -1.48 [-2.36, -0.59] \\
$\delta=2$ — cright-high & -3.71 [-4.38, -3.04] & -0.39 [-0.94, +0.16] & -0.72 [-1.40, -0.05] \\
$\delta=4$ — cright-high & -0.75 [-1.25, -0.25] & -0.00 [-0.60, +0.60] & +0.50 [-0.13, +1.13] \\
$\delta=6$ — cright-high & +0.23 [-0.23, +0.68] & -0.24 [-0.89, +0.41] & +0.41 [-0.43, +1.25] \\
\multicolumn{4}{@{}l}{\emph{Group: cright-low}} \\*
$\delta=-6$ — cright-low & -34.39 [-36.40, -32.37] & -11.61 [-15.02, -8.20] & -14.85 [-17.09, -12.61] \\
$\delta=-4$ — cright-low & -28.92 [-31.05, -26.80] & -9.29 [-12.18, -6.40] & -10.40 [-12.05, -8.75] \\
$\delta=-2$ — cright-low & -19.76 [-21.85, -17.67] & -6.16 [-8.39, -3.94] & -6.70 [-8.32, -5.08] \\
$\delta=-1$ — cright-low & -12.52 [-14.55, -10.50] & -4.31 [-6.30, -2.33] & -4.51 [-5.74, -3.28] \\
$\delta=-0.5$ — cright-low & -8.80 [-10.28, -7.32] & -3.21 [-4.69, -1.73] & -3.05 [-4.28, -1.82] \\
$\delta=0$ — cright-low & -5.13 [-6.05, -4.20] & -2.45 [-3.69, -1.21] & -1.72 [-2.57, -0.88] \\
$\delta=0.5$ — cright-low & -2.54 [-3.14, -1.94] & -1.58 [-2.67, -0.48] & -0.39 [-1.07, +0.29] \\
$\delta=1$ — cright-low & -0.99 [-1.33, -0.65] & -1.15 [-2.27, -0.03] & -0.04 [-0.77, +0.69] \\
$\delta=2$ — cright-low & +1.15 [+0.50, +1.80] & -0.60 [-1.46, +0.26] & +0.47 [-0.14, +1.09] \\
$\delta=4$ — cright-low & +2.09 [+1.30, +2.88] & -0.38 [-0.99, +0.24] & +1.11 [+0.46, +1.76] \\
$\delta=6$ — cright-low & +1.55 [+0.62, +2.48] & -1.23 [-2.08, -0.37] & +0.94 [-0.22, +2.09] \\
\multicolumn{4}{@{}l}{\emph{Group: hard}} \\*
$\delta=-6$ — hard & -12.39 [-14.70, -10.07] & -3.01 [-4.30, -1.72] & -3.76 [-4.71, -2.81] \\
$\delta=-4$ — hard & -9.72 [-11.95, -7.50] & -1.95 [-3.11, -0.79] & -2.76 [-3.68, -1.85] \\
$\delta=-2$ — hard & -4.99 [-6.48, -3.49] & -0.70 [-2.00, +0.60] & -1.76 [-2.33, -1.20] \\
$\delta=-1$ — hard & -2.35 [-3.65, -1.05] & -0.49 [-1.61, +0.63] & -0.91 [-1.39, -0.43] \\
$\delta=-0.5$ — hard & -1.15 [-2.19, -0.11] & -0.14 [-1.15, +0.88] & -0.99 [-1.60, -0.38] \\
$\delta=0$ — hard & -0.26 [-0.80, +0.28] & -0.01 [-0.98, +0.95] & -0.63 [-1.15, -0.10] \\
$\delta=0.5$ — hard & -0.24 [-0.63, +0.16] & +0.04 [-1.07, +1.14] & -0.24 [-1.16, +0.68] \\
$\delta=1$ — hard & -0.35 [-0.94, +0.24] & -0.58 [-1.66, +0.51] & -0.20 [-1.05, +0.65] \\
$\delta=2$ — hard & -0.72 [-1.90, +0.45] & -1.40 [-2.48, -0.32] & -0.66 [-1.66, +0.34] \\
$\delta=4$ — hard & -3.21 [-5.36, -1.07] & -2.60 [-3.70, -1.50] & -2.39 [-4.19, -0.58] \\
$\delta=6$ — hard & -5.26 [-7.40, -3.12] & -4.04 [-5.37, -2.70] & -3.32 [-4.73, -1.92] \\
\end{longtable}
\vspace{-2pt}{\footnotesize Accuracy-change entries are paired mean differences in percentage points (pp) with 95\% Student-t confidence intervals across seeds.\par}
\endgroup
\FloatBarrier

\FloatBarrier
\begingroup
\footnotesize
\setlength{\tabcolsep}{3.5pt}
\begin{longtable}{ >{\raggedright\arraybackslash}p{5.4cm} >{\centering\arraybackslash}p{3.25cm} >{\centering\arraybackslash}p{3.25cm} >{\centering\arraybackslash}p{3.25cm} }
\caption{Per-seed paired differences for headline contrasts (in seed order 700, 701, ..., 707, except where two or four seeds are stated). Values are in percentage points and allow independent recomputation of every reported mean and interval.}
\label{tab:per_seed_appendix} \\
\toprule
Metric / condition & PubMed & Cora & CiteSeer \\
\midrule
\endfirsthead
\multicolumn{4}{@{}l}{\footnotesize\emph{(Continued)}} \\
\toprule
Metric / condition & PubMed & Cora & CiteSeer \\
\midrule
\endhead
\bottomrule
\endlastfoot
\multicolumn{4}{@{}l}{\emph{Oracle removal minus Original DiPat (removal protocol)}} \\*
seed 700 & +3.00 & +1.80 & +0.50 \\
seed 701 & +2.80 & +3.20 & +0.80 \\
seed 702 & +2.90 & +2.40 & +1.60 \\
seed 703 & +2.30 & +1.50 & +0.80 \\
seed 704 & +2.70 & +2.10 & +2.30 \\
seed 705 & +2.70 & +2.00 & +0.50 \\
seed 706 & +3.40 & +2.40 & +1.30 \\
seed 707 & +3.50 & +1.20 & +1.00 \\
\multicolumn{4}{@{}l}{\emph{Support removal minus Original DiPat (removal protocol)}} \\*
seed 700 & -1.40 & -0.40 & -0.50 \\
seed 701 & -0.80 & +0.50 & +0.70 \\
seed 702 & -1.30 & +0.80 & -0.90 \\
seed 703 & +0.30 & -0.70 & +0.30 \\
seed 704 & -1.10 & -0.70 & -0.10 \\
seed 705 & -0.50 & +0.30 & -0.50 \\
seed 706 & -0.90 & 0.00 & +0.20 \\
seed 707 & -0.70 & -0.40 & +0.70 \\
\multicolumn{4}{@{}l}{\emph{Add cwrong minus baseline (group-addition oracle)}} \\*
seed 700 & -7.60 & -1.70 & -1.80 \\
seed 701 & -8.70 & -2.30 & -5.00 \\
seed 702 & -9.90 & +0.70 & -3.40 \\
seed 703 & -3.60 & +1.20 & -2.30 \\
seed 704 & -0.30 & -3.30 & -3.90 \\
seed 705 & -2.40 & -1.80 & -1.80 \\
seed 706 & -7.80 & -1.30 & +0.70 \\
seed 707 & -6.90 & -3.30 & -4.40 \\
\multicolumn{4}{@{}l}{\emph{True B minus None (target replacement)}} \\*
seed 700 & -5.30 & -1.50 & -3.70 \\
seed 701 & -6.40 & -2.70 & -1.60 \\
seed 702 & -4.70 & -5.70 & -3.60 \\
seed 703 & -5.00 & -1.80 & -2.60 \\
seed 704 & -7.70 & -3.60 & -4.90 \\
seed 705 & -3.70 & -2.80 & -4.40 \\
seed 706 & -3.60 & -2.30 & -5.50 \\
seed 707 & -5.50 & -1.60 & -6.60 \\
\multicolumn{4}{@{}l}{\emph{Mix 0.5 minus None (target replacement)}} \\*
seed 700 & +0.90 & +2.10 & +3.00 \\
seed 701 & -0.80 & +1.60 & +1.90 \\
seed 702 & +1.20 & +0.80 & +2.50 \\
seed 703 & +0.90 & +2.60 & +1.10 \\
seed 704 & +0.90 & +1.10 & +0.70 \\
seed 705 & +1.00 & +1.30 & +2.10 \\
seed 706 & -0.90 & -0.70 & +0.40 \\
seed 707 & +0.30 & +0.90 & 0.00 \\
\multicolumn{4}{@{}l}{\emph{Balance minus Set (loss decomposition)}} \\*
seed 700 & +1.60 & +2.60 & -0.10 \\
seed 701 & +0.70 & +3.00 & +1.70 \\
seed 702 & +1.60 & +1.50 & +2.20 \\
seed 703 & +1.60 & +3.90 & -0.10 \\
seed 704 & +2.80 & +2.40 & +0.80 \\
seed 705 & +2.80 & +1.60 & -1.90 \\
seed 706 & +1.50 & +1.50 & -0.40 \\
seed 707 & +0.90 & +3.60 & -0.20 \\
\multicolumn{4}{@{}l}{\emph{Learning-probe removal 10\% minus DiPat (deployment)}} \\*
seed 700 & +0.50 & -0.10 & +0.40 \\
seed 701 & -0.50 & +0.90 & +0.20 \\
seed 702 & -0.20 & -0.50 & 0.00 \\
seed 703 & +0.60 & -0.40 & -0.20 \\
seed 704 & -0.50 & -1.20 & +1.60 \\
seed 705 & 0.00 & -0.50 & +0.50 \\
seed 706 & 0.00 & +0.10 & -0.70 \\
seed 707 & +0.20 & -0.30 & +0.20 \\
\multicolumn{4}{@{}l}{\emph{Dual Mixed minus DiPat}} \\*
seed 700 & -8.10 & -0.90 & -3.50 \\
seed 701 & -5.30 & -3.10 & +0.50 \\
\multicolumn{4}{@{}l}{\emph{Selective margin-2 minus DiPat}} \\*
seed 700 & +0.10 & -0.10 & -0.50 \\
seed 701 & -0.30 & +0.40 & +1.30 \\
seed 702 & -0.80 & +0.40 & -0.20 \\
seed 703 & +0.60 & +0.60 & -0.50 \\
\end{longtable}
\vspace{-2pt}{\footnotesize Values rounded to two decimals; unrounded values are in the companion per\_seed\_results.csv file.\par}
\endgroup
\FloatBarrier

\end{document}